\documentclass[10pt,twocolumn,letterpaper]{article}

\usepackage[pagenumbers]{cvpr}      %

\usepackage{cuted} %

\usepackage{currfile} %

\usepackage{caption} %

\usepackage{booktabs} %
\usepackage{multirow} %
\usepackage{array}
\usepackage{colortbl} %
\usepackage[most]{tcolorbox} %
\usepackage{xcolor}

\definecolor{insightblue}{HTML}{315F9B}
\NewTColorBox{takeaway}{O{Key Takeaway} O{}}{
    enhanced,
    colback=insightblue!4,
    colframe=insightblue,
    boxrule=0pt,
    leftrule=2pt,
    arc=0pt,
    left=8pt,
    right=8pt,
    top=5pt,
    bottom=5pt,
    before skip=7pt,
    after skip=7pt,
    fonttitle=\upshape\sffamily\bfseries\footnotesize,
    fontupper=\small\upshape,
    halign=flush left,
    coltitle=insightblue,
    title={\MakeUppercase{#1}},
    attach title to upper={\enspace},
    #2
}

\newcommand{\best}[1]{\cellcolor{orange!40}#1}   %
\newcommand{\change}[1]{\cellcolor{red!30}#1}  %

\usepackage{url}
\usepackage{ragged2e}

\usepackage[utf8]{inputenc} %
\usepackage[T1]{fontenc}    %
\usepackage{amsfonts}       %
\usepackage{nicefrac}       %
\usepackage{microtype}      %

\definecolor{lightgray}{gray}{0.9}
\usepackage{color, soul}
\usepackage{amsmath}
\usepackage{empheq}
\usepackage{moresize}

\usepackage{amssymb}  %
\usepackage{pifont}   %

\usepackage{algorithm}
\usepackage{algpseudocode}

\usepackage{listings}
\usepackage{pythonhighlight}

\usepackage{makecell}
\usepackage{fontawesome5}

\usepackage{siunitx}    %

\usepackage{threeparttable} %

\usepackage{tabularx}

\newcommand\freefootnote[1]{%
  \let\svthefootnote\thefootnote%
  \let\thefootnote\relax%
  \footnotetext{\textsuperscript{*}#1}%
  \let\thefootnote\svthefootnote%
}

\definecolor{lightgray}{gray}{0.9}
\definecolor{lightblue}{rgb}{0.93,0.95,1.0}
\definecolor{darkgreen}{rgb}{0.0,0.6,0.0}
\definecolor{darkblue}{rgb}{0.0,0.0,0.5}
\definecolor{pinegreen}{rgb}{0.0, 0.47, 0.44}
\definecolor{deepmagenta}{rgb}{0.8, 0.0, 0.8}
\definecolor{amber}{rgb}{1.0, 0.49, 0.0}
\definecolor{Gray}{gray}{0.9}

\usepackage{soul} %

\definecolor{uscgold}{HTML}{d9ae02}      %
\definecolor{carnegiered}{HTML}{C41230}  %
\definecolor{berkeleyblue}{HTML}{003057} %

\newcommand{\ignorebig}[1]{}

\newlength\savewidth

\definecolor{citecolor}{RGB}{34,139,34}
\definecolor{lightred}{RGB}{241,140,142}
\definecolor{amber(sae/ece)}{rgb}{1.0, 0.49, 0.0}
\definecolor{battleshipgrey}{rgb}{0.52, 0.52, 0.51}
\definecolor{cadmiumorange}{rgb}{0.93, 0.53, 0.18}
\definecolor{applegreen}{rgb}{0.55, 0.71, 0.0}
\definecolor{cadmiumgreen}{rgb}{0.0, 0.42, 0.24}
\definecolor{forestgreen}{rgb}{0.13, 0.55, 0.13}
\definecolor{red}{rgb}{0.89, 0.0, 0.13}

\newsavebox{\teaserbox}

\usepackage{multicol}
\usepackage{fvextra} %
\lstdefinestyle{auditprompt}{basicstyle=\ttfamily\footnotesize,breaklines=true,columns=fullflexible,keepspaces=true,showstringspaces=false,frame=single,rulecolor=\color{gray},xleftmargin=3pt,xrightmargin=3pt}
\newenvironment{auditmanual}[1]{%
  \par\addvspace{10pt}\noindent{\large\bfseries #1}\par\nopagebreak\smallskip
}{\par\addvspace{5pt}}

\newtcolorbox{auditdocument}{enhanced,breakable,colback=white,colframe=black!35,
colbacktitle=black!5,coltitle=black,fonttitle=\bfseries,
title={VideoQA Audit Manual},title after break={VideoQA Audit Manual (continued)},
boxrule=0.5pt,arc=0pt,left=9pt,right=9pt,top=7pt,bottom=7pt,
before skip=8pt,after skip=8pt}

\newenvironment{suppinlinetable}{\par\addvspace{4pt}\noindent\begin{minipage}{\linewidth}\captionsetup{type=table}}{\end{minipage}\par\addvspace{4pt}}

\usepackage[normalem]{ulem}
\definecolor{reviewGreen}{HTML}{007447}
\definecolor{reviewRed}{HTML}{B72C38}

\usepackage{fancyhdr}
\makeatletter
\renewcommand\paragraph{\@startsection{paragraph}{4}{\z@}%
  {2.25ex \@plus1ex \@minus.2ex}{-1em}%
  {\normalfont\normalsize\bfseries}}
\makeatother
\fancypagestyle{arxiv}{%
  \fancyhf{}%
  \fancyhead[L]{\small\rmfamily\textcolor{black}{Auditing VideoQA Benchmarks}}%
  \fancyfoot[C]{\thepage}%
}

\definecolor{cvprblue}{rgb}{0.21,0.49,0.74}
\usepackage[pagebackref,breaklinks,colorlinks,allcolors=cvprblue]{hyperref}
\usepackage[capitalize]{cleveref} %

\def\confName{CVPR}
\def\confYear{2027}

\title{Auditing VideoQA Benchmarks}
\author{Hao-Tang Tsui\textsuperscript{1} \quad Zhiqiu Lin\textsuperscript{1} \quad Isaac Li\textsuperscript{1}\\
Jean de Dieu Nyandwi\textsuperscript{1} \quad Siyuan Cen\textsuperscript{1} \quad Abrar Anwar\textsuperscript{2}\\
Rodolfo Corona\textsuperscript{3} \quad Kewen Wu\textsuperscript{1} \quad Chancharik Mitra\textsuperscript{4} \quad Deva Ramanan\textsuperscript{1}\\
\textsuperscript{1}Carnegie Mellon University\quad\textsuperscript{2}NVIDIA\\
\textsuperscript{3}Harvard University\quad\textsuperscript{4}Massachusetts Institute of Technology\\
{\tt\small \{henrytsu\}@andrew.cmu.edu}
}

\begin{document}
\pagestyle{arxiv}
\makeatletter
\twocolumn[{%
\vspace*{-10pt}
\begin{tcolorbox}[
  enhanced, colback=insightblue!8!white, colframe=insightblue!8!white,
  boxrule=0pt, arc=5pt, outer arc=5pt,
  left=16pt, right=16pt, top=16pt, bottom=16pt,
  before skip=0pt, after skip=16pt,
  fontupper=\normalfont\normalsize]
  {\raggedright\fontsize{22}{26}\selectfont\bfseries\@title\par}
  \vspace{12pt}
  {\raggedright\fontsize{11}{14}\selectfont
    Hao-Tang Tsui\textsuperscript{1}\quad Zhiqiu Lin\textsuperscript{1}\quad Isaac Li\textsuperscript{1}\\
    Jean de Dieu Nyandwi\textsuperscript{1}\quad Siyuan Cen\textsuperscript{1}\quad Abrar Anwar\textsuperscript{2}\\
    Rodolfo Corona\textsuperscript{3}\quad Kewen Wu\textsuperscript{1}\quad Chancharik Mitra\textsuperscript{4,*}\quad Deva Ramanan\textsuperscript{1,*}\par}
  \vspace{7pt}
  {\small
  \textsuperscript{1}Carnegie Mellon University\quad
  \textsuperscript{2}NVIDIA\quad
  \textsuperscript{3}Harvard University\\
  \textsuperscript{4}Massachusetts Institute of Technology\par}
  {\small \textsuperscript{*}Shared advising.\par}
  \vspace{5pt}
  {\small
  \href{https://henrytsui000.github.io/AuditVideoQA/}{\faGlobe\enspace Project}%
  \quad\textcolor{black!35}{\textbar}\quad
  \href{https://github.com/linzhiqiu/label_pizza}{\faDesktop\enspace Platform}\par}
  \vspace{10pt}
  {\color{black!15}\hrule height 0.4pt}
  \vspace{10pt}
  \renewenvironment{abstract}{%
    {\large\bfseries Abstract\par}\vspace{5pt}%
    \normalfont\normalsize\setlength{\parindent}{0pt}%
  }{\par}
  
\begin{abstract}
Video question answering (VideoQA) benchmarks are widely used to compare large vision-language models (VLMs).
Model rankings receive close attention, but the quality of the benchmark itself receives less scrutiny.
Ideally, benchmarks should consist of visual question-answer samples that have clear, correct answers and address the task of video understanding.
When these conditions fail, benchmark scores may misrepresent model capabilities.
We turn to Grice's four maxims of cooperative communication to devise guidelines for assessing the validity of video-question-options-answer tuples.
These guidelines examine answer correctness and the evidence required to answer, identifying incorrect answer labels (\textbf{Quality}), multiple correct answers (\textbf{Manner}), no correct answer (\textbf{Relation}), and answers that can be obtained without video understanding (\textbf{Quantity}).
Using our annotation platform, six annotators audit samples from widely-used VideoQA benchmarks.
Each sample receives two independent annotations, followed by reviewer adjudication and a final review.
We find that 20\% to over 50\% of benchmark samples fail at least one check.
We re-evaluate leading VLMs on the verified subsets and find that the leaderboard rankings can change.
We further post-train a VLM (VidCheck) on our audited annotations, raising automatic detection of problematic samples from chance to $0.77 -0.91$ AUROC across checks.
We release VideoQA-Verified, a collection of evaluation subsets from seven benchmarks. We also release our annotations, audit protocol, trained model, and open-source annota                                                                                                                                                                                                                                                                                                                                                                                                                                                                                                                                                                                                                                                                                                                                                                                                              tion platform to enable future VideoQA benchmark audits.
\end{abstract}

\end{tcolorbox}
\section{Introduction}
\label{sec:intro}
}]
\makeatother
\thispagestyle{plain}
\noindent Large vision-language models (VLMs) support applications ranging from multimodal assistants~\cite{liu2023visual} to robotic systems~\cite{zitkovich2023rt2} and agents that interact with visual environments~\cite{xie2024osworld}.
Evaluating their ability to understand events and actions is therefore increasingly important.
Video question answering (VideoQA) has become a standard instrument for measuring video understanding in VLMs~\cite{xiao2021nextqa,mangalam2023egoschema,fu2024videomme}.
VLM releases, from small open models to large frontier systems, routinely report accuracy on these benchmarks as evidence of progress~\cite{Bai2025Qwen25VLTR,li2024llava,geminiteam2024gemini15}.
The benchmarks have accordingly taken on the role of ground truth: a model that scores higher is understood to see more.

\begin{figure*}[!t]
    \captionsetup{skip=-2pt}
    \centering
    \includegraphics[width=\linewidth]{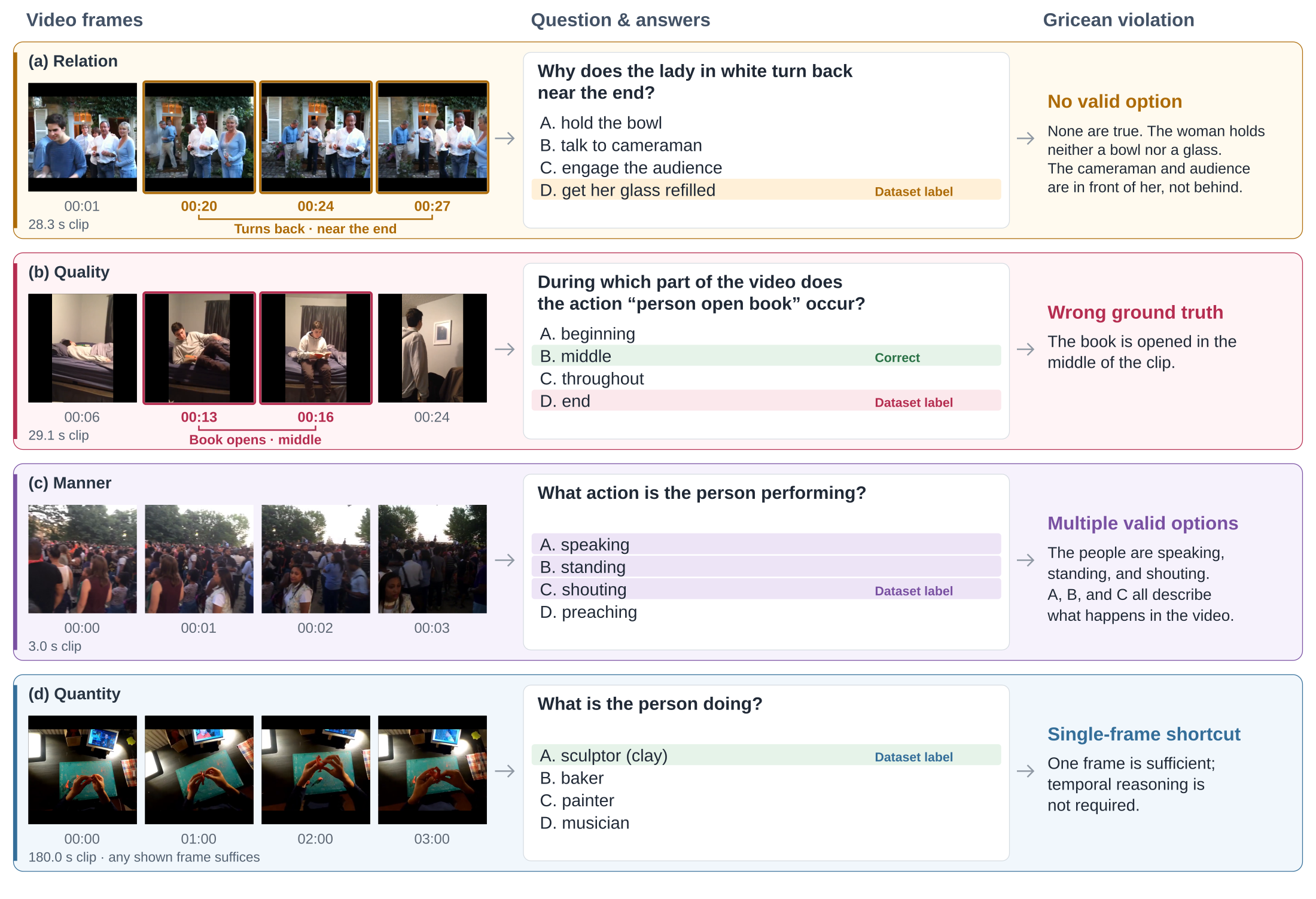}
    \caption{\textbf{VideoQA scores can reward shortcuts and penalize valid answers.}
    Examples show (a) no correct option (\emph{Relation}), (b) an incorrect reference label (\emph{Quality}), (c) multiple correct options (\emph{Manner}), and (d) a question answerable from a single frame (\emph{Quantity}).}
    \label{fig:examples}
\end{figure*}

This role rests on assumptions that benchmark scores alone cannot verify.
Benchmark accuracy is only meaningful if the questions are answerable, the labeled answers are correct, and answering requires the intended video evidence.
Prior work has shown that some VideoQA questions can be answered from a single frame or from textual cues alone~\cite{buch2022revisiting,cores2024tvbench,lim2026videooasis}.
Ambiguous questions, missing correct options, and incorrect labels introduce further problems.
The gap matters because the differences used to rank models are often small: leading models in our evaluation are frequently separated by less than one accuracy point, while problematic samples account for a substantial fraction of each audited set.
Whether these samples alter model comparisons therefore requires direct examination.

This raises a question the field has not asked systematically: what makes a VideoQA sample valid in the first place?
Before asking whether benchmarks measure physical understanding or causal reasoning~\cite{salaudeen2025measurement}, we address a shared prerequisite: the validity of their individual samples.
A VideoQA sample communicates a task through its video, question, answer options, and labeled answer.
Our audit checks whether this task is answerable, correctly labeled, and supported by the intended evidence, including whether answering requires video, a single image, or only the question text.
We translate Grice's four maxims of cooperative communication, \emph{Quality, Manner, Relation, and Quantity}, into operational criteria for verifying these samples~\cite{grice1975logic}.
We adapt the maxims to identify incorrect answer labels (\emph{Quality}), multiple correct answers (\emph{Manner}), no correct answer (\emph{Relation}), and answers obtainable without the intended video evidence (\emph{Quantity}), illustrated in \cref{fig:examples}.
We organize these criteria into a fixed decision procedure for verifying each tuple (\cref{fig:taxonomy}).
This provides a systematic approach to benchmark auditing grounded in cooperative communication, which we evaluate for VideoQA.

We audit seven widely used VideoQA benchmarks using these criteria.
At least $20\%$ of audited samples in every benchmark have problems with answer validity or evidence requirements, with the proportion exceeding $50\%$ in two benchmarks.
These problems change the conclusions drawn from model evaluation.
Re-evaluating the same VLM predictions on verified subsets changes the top-scoring model on four of the six benchmarks.
Further analysis shows shortcut-solvable samples narrow performance gaps, while flawed answer keys withhold credit from valid responses.
Benchmark quality therefore affects both the capabilities that scores appear to measure and the models that comparisons favor.

Auditing by hand does not scale to a field that ships a new benchmark every few months.
Yet the untuned model we evaluate does not reliably identify these issues through zero-shot prompting.
Strong question-answering performance does not necessarily translate into reliable auditing.
We therefore build two systems.
Our annotation platform supports annotator training, independent judgments, and supporting justifications.
Reviewers adjudicate these judgments, and meta-reviewers verify the resulting labels.
The platform records each decision so that annotations can be traced and reviewed.
We release this multi-level workflow so others can repeat the audit as new benchmarks appear.
\emph{VidCheck} learns from these verified annotations to predict violations by maxim, so that a benchmark can be screened before release rather than audited after years of use.
\vspace{4pt}

We make three contributions:

\vspace{4pt}

\begin{itemize}
\item We operationalize Grice's principles as a VideoQA audit protocol and release VideoQA-Verified along with our annotation platform.
\item We audit seven widely used benchmarks and show how sample defects alter rankings, obscure performance differences, and deny credit to valid answers.
\item We train \emph{VidCheck} on verified annotations to identify criterion-specific violations, enabling automatic screening of VideoQA samples.
\end{itemize}

\section{Related Work}
\label{sec:related}

\subsection{Video Understanding Benchmarks}

Video question answering provides a direct test of whether vision-language models can connect natural-language questions with visual evidence and reason about events over time.
Early benchmarks such as MovieQA and TGIF-QA established tasks for story comprehension and spatiotemporal reasoning~\cite{tapaswi2016movieqa,jang2017tgifqa}.
Recent VideoQA benchmarks pursue several complementary directions.
NExT-QA and TempCompass emphasize causal or temporal reasoning, while EgoSchema targets understanding over extended egocentric video~\cite{xiao2021nextqa,liu2024tempcompass,mangalam2023egoschema}.
Perception Test and MVBench cover diverse perceptual and reasoning skills~\cite{patraucean2023perception,li2024mvbench}.
Video-MME evaluates models across video domains and durations, including long videos~\cite{fu2024videomme}.
LongVideoBench, MLVU, and LVBench place a dedicated emphasis on long-context video understanding~\cite{wu2024longvideobench,zhou2025mlvu,wang2025lvbench}.

\subsection{Benchmark Quality and Evaluation Reliability}

Benchmark quality affects the conclusions drawn from model evaluation.
Audits of image, text, and audio benchmarks show that annotation errors can alter model comparisons~\cite{northcutt2021pervasive,gema2025mmlu}.
In image VQA, related studies examine false-premise questions, ambiguous referents, and flawed answer options~\cite{ray2016relevance,chen2025focusambiguity,zhou2025human}.
Video-language studies expose a further concern: questions may be answerable without the intended visual or temporal evidence~\cite{buch2022revisiting,cores2024tvbench,zohar2025apollo}.
MMVU incorporates expert checks during benchmark construction~\cite{zhao2025mmvu}.
Video-Oasis focuses on automated screening for visual and temporal shortcuts in VideoQA benchmarks~\cite{lim2026videooasis}.
We systematically audit sample validity across seven widely used VideoQA benchmarks.

\subsection{Automated Data Quality Assessment}

Automated data quality assessment uses model predictions to identify samples that warrant review.
Confident Learning estimates label noise from predicted probabilities, while Klie et al. systematically evaluate annotation-error detection methods across NLP tasks~\cite{northcutt2021confident,klie2023annotation}.
In multimodal evaluation, VQAScore uses answer probabilities to measure visual--text alignment, and VideoJudge trains VLMs to assess video model responses~\cite{lin2024vqascore,waheed2026videojudge}.
VidCheck follows this question-answering formulation and learns from verified human annotations to predict problematic VideoQA samples.

\section{Audit Criteria}
\label{sec:taxonomy}

\begin{figure}[!t]
  \centering
  \includegraphics[width=\linewidth]{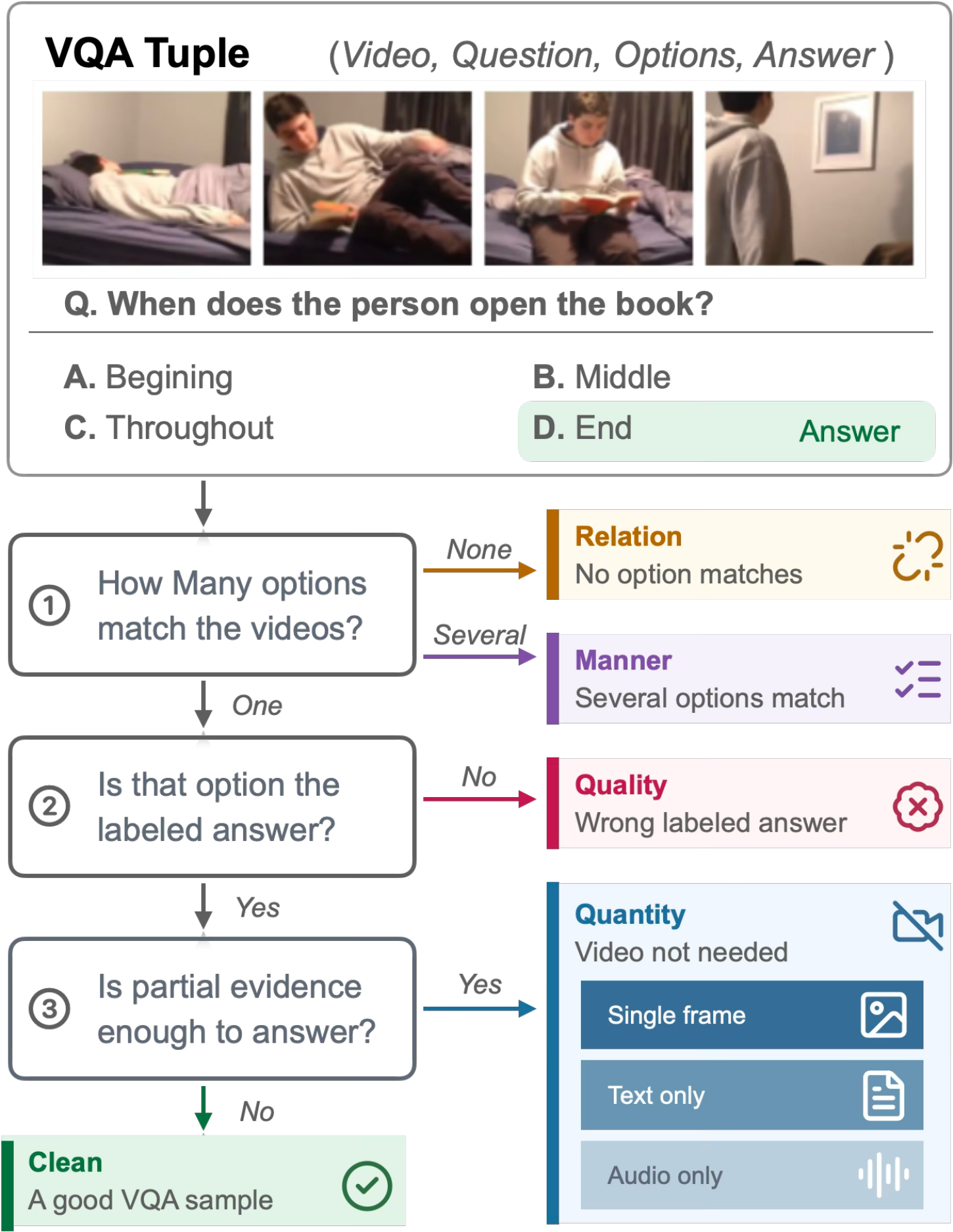}
  \caption{\textbf{The decision procedure.}
  Annotators apply the Gricean checks to assign a sample-level validity label.}
  \label{fig:taxonomy}

\end{figure}

\begin{figure*}[!t]
  \centering
  \begin{minipage}[b]{0.37\linewidth}
    \centering
    \includegraphics[width=\linewidth]{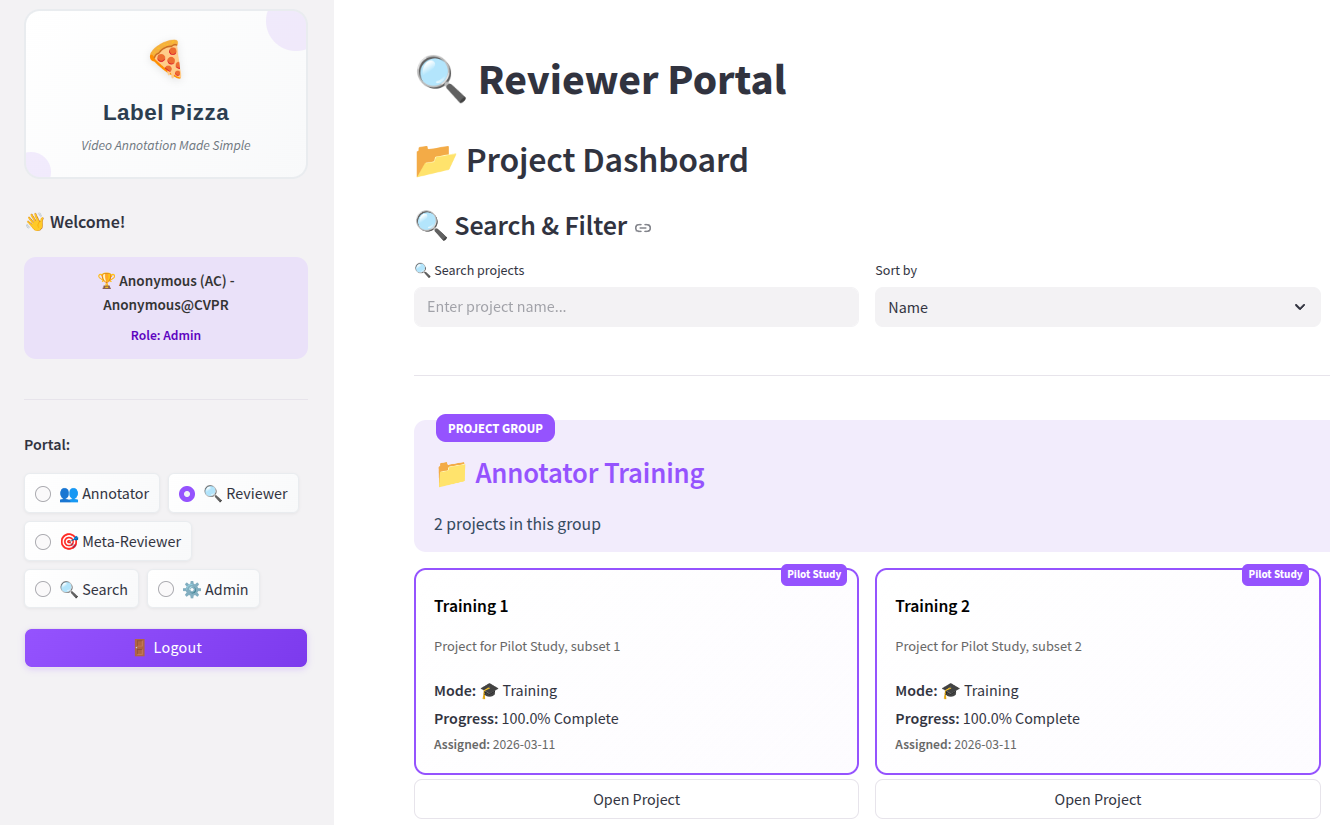}\\[2pt]
    {\small (a) Login portal}
  \end{minipage}\hfill
  \begin{minipage}[b]{0.6\linewidth}
    \centering
    \includegraphics[width=\linewidth]{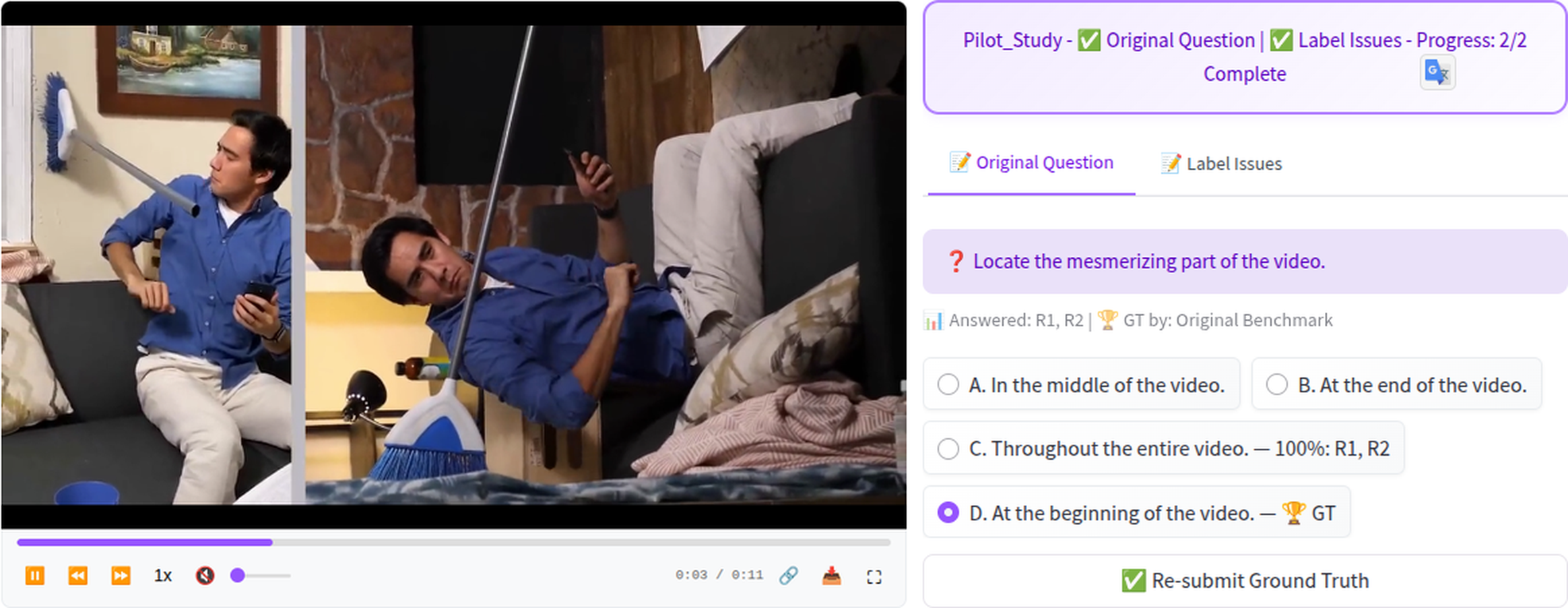}\\[2pt]
    {\small (b) Labeling page}
  \end{minipage}
  \caption{\textbf{Our annotation platform.}
  (a) Role-specific workspaces for annotators, reviewers, and meta-reviewers.
  (b) Reviewers compare annotations with the benchmark label and submit the final label.
  Further details appear in the supplementary material.}
  \label{fig:platform}
\end{figure*}

\subsection{From Grice's Maxims to VideoQA Criteria}

We ground our VQA audit criteria in the work of philosopher H. P. Grice, who proposed a set of maxims to explain how people cooperate in conversation~\cite[pp.~45--46]{grice1975logic}.
Grice's maxims describe how the amount of information (\emph{Quantity}), its truth and evidential support (\emph{Quality}), its relevance (\emph{Relation}), and its expression (\emph{Manner}) serve the shared purpose of a conversation.
Grice's maxims have also been used to study VLM sensitivity to modified image questions~\cite{shah2025sensitivity}.
We view a benchmark sample is an utterance from the benchmark author to the model, so it should meet the same standard.
The video provides the evidence, the question and options specify what the model must determine, and the labeled answer defines the expected response.
We evaluate these as a video--question--options--answer tuple.
The maxims guide a systematic examination of how these components work together to communicate an answerable task.
We translate them into explicit checks on the question and options, the reference answer, and the evidence required to answer.
Below, we define the conditions which a sample fails each check.

\paragraph{Manner: the sample points to more than one thing.}
\emph{``Avoid ambiguity.''}
Manner concerns how information is expressed and requires speakers to avoid \textit{ambiguous} formulations.
In VideoQA, a sample should define a task with one unambiguous answer.
A violation occurs when (1) multiple options correctly answer the question, or (2) when the question does not uniquely identify the referent it refers to.

\paragraph{Relation: the sample points to nothing.}
\emph{``Be relevant.''}
Relation requires a contribution to be \textit{relevant} to the purpose of the conversation.
In VideoQA, the question and answer options should correspond to the content of the video.
A violation occurs when none of the options correctly answers the question given the video, or when the question refers to an entity or event that does not appear.

\paragraph{Quality: the sample asserts something false.}
\emph{``Try to make your contribution one that is true.''}
Quality requires contributions to be \textit{truthful} and supported by adequate evidence.
In VideoQA, the labeled answer must be correct, and the video must provide usable evidence for verifying it.
A violation occurs when the question has one correct option but the label selects another, or when a defective video prevents the answer from being verified.

\paragraph{Quantity: the sample needs less than the video.}
\emph{``Make your contribution as informative as is required.''}
Quantity concerns whether the information provided \textit{matches the purpose} of the exchange.
We adapt this principle to ask whether answering a VideoQA question requires the evidence needed to assess video understanding.
A sample can have a correct answer yet fail to test the intended use of video evidence.
Prior work has examined visual and temporal shortcuts in VideoQA benchmarks~\cite{buch2022revisiting,lim2026videooasis}.
Evidence dependence is one requirement for sample validity; answerability, unambiguity, and reference correctness must also hold.
We distinguish three violations by the required evidence.
Locating a key frame can require understanding the video.
We therefore flag a \emph{single-frame} violation only when more than three quarters of the video's frames independently suffice to answer the question.
This threshold targets widespread single-frame answerability while allowing the evidence to be absent during transitions or brief occlusions.
A \emph{text-only} violation occurs when the question and options alone determine the answer, without video.
An \emph{audio-only} violation occurs when the answer depends on information available only in the audio track and cannot be determined from the visual content.

\subsection{Annotation Procedure}
\label{sec:protocol_label}

The decision procedure in \cref{fig:taxonomy} translates the criteria into an ordered sequence of annotation decisions.
Annotators first check Relation and Manner to establish whether the question has a unique, unambiguous answer supported by the video.
Then, they check Quality to verify the label and the usability of the video evidence.
Only samples that pass these checks are assessed for Quantity.
This order separates problems with the question and answer from problems with the evidence needed to answer it.
Annotators record their judgments and supporting justifications for subsequent review.

\section{Audit Protocol}
\label{sec:protocol}

\begin{figure*}[!t]
  \centering
  \includegraphics[width=\textwidth,trim=0 2bp 0 22bp,clip]{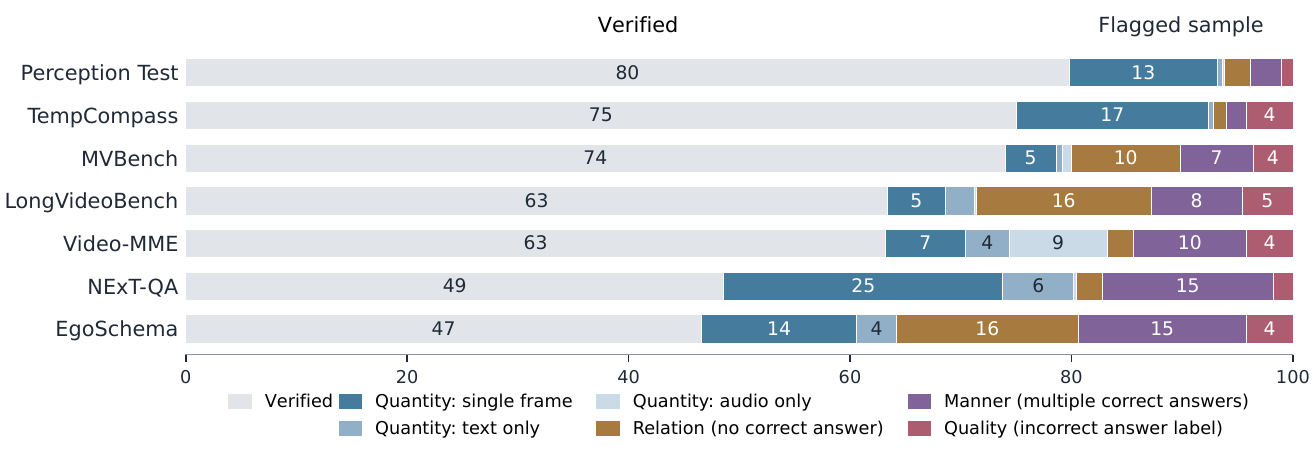}
  \captionsetup{skip=3pt}
  \caption{\textbf{Validity issues vary across benchmarks.}
  Bars partition samples by audit outcome: Quantity dominates in TempCompass, while answer defects dominate in MVBench.
  Labels show rounded percentages; exact proportions appear in \cref{tab:supp_maxims,tab:supp_lvb_audit}.}
  \label{fig:violation_rates}
\end{figure*}

Our audit protocol gives annotators a shared process for applying the criteria in \cref{sec:taxonomy}.
It combines sample selection, criterion-based training, structured annotation, and independent verification.
We first describe how we select samples from each benchmark and train annotators to follow the labeling procedure (\cref{sec:audit_design}).
We then introduce our annotation platform (\cref{sec:platform,fig:platform}).
Finally, reviewers and meta-reviewers verify the annotations and resolve disagreements before labels are finalized.

\subsection{Audit Design}
\label{sec:audit_design}

\paragraph{Benchmark selection and sampling.}
\label{sec:protocol_eval}
We audit seven established VideoQA benchmarks used in evaluations of leading VLMs, including Molmo2, Qwen2.5-VL, and Gemini~\cite{clark2026molmo2,Bai2025Qwen25VLTR,geminiteam2024gemini15,geminiteam2025gemini25}.
These benchmarks span egocentric video, temporal reasoning, perception, long video, and general video understanding (\cref{fig:violation_rates}).
Their use in model comparisons motivates examining whether their samples provide a valid basis for evaluation.
We audit $500$ samples per benchmark, consistent with Klie et al.~\cite{klie-etal-2024-analyzing}'s recommendation for estimating annotation error rates through manual inspection.
For benchmarks with predefined question categories, we allocate samples equally across categories and sample uniformly at random within each category.
Otherwise, we sample uniformly at random from the evaluation split.

\paragraph{Annotator training.}
Six researchers with experience in benchmark development and vision-language models conducted the audit.
All were proficient in English and trained to apply our audit criteria.
Before annotation, they studied the criteria and examples of each violation.
They then completed practice rounds on the annotation platform, receiving feedback against reference labels after each submission.
Annotators began the audit after reaching at least $90\%$ agreement with reference labels on a held-out assessment.

\subsection{Annotation and Verification}
\label{sec:platform}

We develop a configurable video annotation platform that integrates annotator training, structured labeling, and multi-tier verification (\cref{fig:platform}).
Task-specific annotation schemes define the questions, response options, and validation rules.
The platform records individual judgments, justifications, and review decisions, preserving how each final label was determined.
For this study, we configure the platform to implement our VideoQA audit criteria.

\paragraph{From criteria to annotation.}
The interface presents each criterion as a separate question, making the basis for each validity judgment explicit (\cref{fig:platform}).
Annotators first answer the original VideoQA question without seeing the dataset label.
They then open the audit tab, where the dataset label is revealed for comparison.
This sequence encourages an independent assessment before exposure to the original label.
Annotators record their judgments and supporting justifications, while validation rules check that submissions contain the required information.
Reviewers use the same interface with additional access to annotators' judgments and justifications.
The video player supports variable playback speeds and segment looping to help users inspect the relevant evidence.
We use the same annotation scheme across benchmarks while displaying each sample's own question and options.
Once all samples in a project have finalized audit labels, the platform automatically makes the project available for annotator training.

\paragraph{Multi-tier verification.}
Every label then passes through three tiers, each operated by a separate portal (\cref{fig:platform}a).
In the first tier, two annotators label each sample independently, without seeing each other's answers.
In the second tier, one of three reviewers sees both labels, their free-response justifications, and the original benchmark answer side by side (\cref{fig:platform}b).
When the annotators disagree, the reviewer discusses the sample with them and commits the final label; when they agree, the reviewer can confirm the consensus in bulk through a weighted vote over annotators and options.
At the third tier, two meta-reviewers audit the reviewers' decisions and override any label they judge incorrect.
Crucially, the platform stores the reviewer's original label alongside any override, so we can measure the accuracy of every annotator and every reviewer against the final label.
Before adjudication, annotators agreed on $92\%$ of sample labels.
Meta-review revised $2\%$ of the reviewed labels.

\section{Audit Findings}
\label{sec:audit}

\begin{figure*}[!t]
  \centering
  \includegraphics[width=\textwidth,trim=0 7bp 0 0,clip]{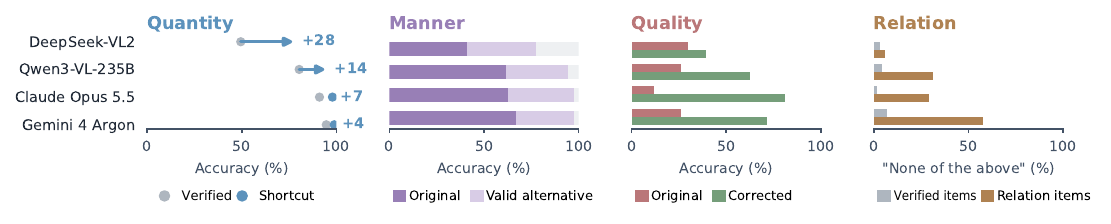}
  \caption{\textbf{Models score higher on shortcut-solvable questions, yet lose credit for valid answers.}
  Quantity shortcuts narrow performance gaps.
  Accepting valid alternatives (Manner) and correcting reference labels (Quality) recover credit for correct responses.
  Adding ``none of the above'' reveals models' ability to reject invalid options (Relation).}
  \label{fig:scoring_effects}
\end{figure*}

\subsection{Benchmark Quality}
\label{sec:benchmark_quality}

\paragraph{Validity issues across benchmarks.}
A benchmark score is useful only if its questions provide valid tests of the intended capability.
Our audit reveals a substantial gap between this requirement and the samples used to evaluate video understanding.
Across all audited benchmarks, at least $20\%$ of samples have problems with answer validity or the evidence required to answer, with this proportion exceeding $50\%$ in two benchmarks (\cref{fig:violation_rates}).
These problems affect whether a question has a unique correct answer, whether its label is correct, and whether answering requires the intended video evidence.
Together, these findings show that sample validity requires scrutiny of both the question and answer and the evidence needed to answer it.

\begin{takeaway}[Key Takeaway][top=2pt,bottom=2pt,before skip=10pt,after skip=3pt]
From $20\%$ to over $50\%$ of audited samples have answer defects or shortcuts, weakening the link between benchmark scores and intended capabilities.
\end{takeaway}

\paragraph{Violation patterns across benchmarks.}
Construction choices help interpret the observed failures.
EgoSchema generates questions from narrations and then applies human curation, while MVBench converts existing annotations into multiple-choice questions~\cite{mangalam2023egoschema,li2024mvbench}.
In both, Relation and Manner violations outweigh Quality violations, showing why label correction alone cannot repair the samples.
Perception Test uses script-based questions and has fewer answer-validity issues~\cite{patraucean2023perception}.
However, shared question structures can also repeat the same defect across many samples.
This motivates checking recurring question families in Perception Test and TempCompass, alongside individual samples.

NExT-QA helped shift VideoQA toward causal and temporal reasoning, while later benchmarks such as TempCompass introduced explicit controls against static cues~\cite{xiao2021nextqa,liu2024tempcompass}.
Our audit nevertheless finds single-frame violations in both.
Reviewing a full video can confirm an answer without revealing that one frame already suffices.
Benchmark quality requires both valid answers and evidence requirements that match the capability being evaluated.
These properties must be verified for individual samples, rather than assumed from the benchmark's construction process or task categories.

\begin{table*}[!t]
  \centering
  \setlength{\tabcolsep}{1.4pt}
  \caption{\textbf{Cleaning changes which model ranks first and widens performance gaps.}
  Accuracy (\%) on audited sets and verified subsets after removing flagged samples.
  \colorbox{orange!40}{Orange} marks group winners; \colorbox{red!30}{red} marks winners that change after cleaning.
  Bottom rows compare gap changes (pp) under flagged and random removal.
  This supports a systematic effect of sample validity on measured performance gaps.}
  \label{tab:vlm}
  \footnotesize
  \begin{tabular}{lc*{14}{c}}
    \toprule
    \multirow{2}{*}{Model} & \multirow{2}{*}{Params}
    & \multicolumn{2}{c}{EgoSchema}
    & \multicolumn{2}{c}{NExT-QA}
    & \multicolumn{2}{c}{Video-MME}
    & \multicolumn{2}{c}{TempCompass}
    & \multicolumn{2}{c}{Percep.\ Test}
    & \multicolumn{2}{c}{MVBench}
    & \multicolumn{2}{c}{Average} \\
    \cmidrule(lr){3-4}
    \cmidrule(lr){5-6}
    \cmidrule(lr){7-8}
    \cmidrule(lr){9-10}
    \cmidrule(lr){11-12}
    \cmidrule(lr){13-14}
    \cmidrule(lr){15-16}
    & & Audited & Verified & Audited & Verified
    & Audited & Verified & Audited & Verified
    & Audited & Verified & Audited & Verified
    & Audited & Verified \\
    \midrule

    \multicolumn{16}{l}{\emph{Open-weight, $\le$20B}} \\

    LLaVA-Video-7B & 7B
    & 62.8 & 63.0 & 86.2 & 85.3
    & 63.2 & 67.6 & 69.0 & 68.0
    & 62.6 & 60.8 & 61.6 & 63.0
    & 67.6 & 67.9 \\

    Molmo2-8B & 8B
    & 58.4 & 56.6 & 91.4 & \change{91.8}
    & 64.0 & 68.2 & \change{73.2} & 72.0
    & 78.4 & 76.5 & 70.8 & \change{75.4}
    & 72.7 & 73.4 \\

    Qwen3-VL-8B & 8B
    & 72.8 & 77.9 & 85.0 & 84.5
    & 69.8 & 75.8 & 72.0 & \change{72.5}
    & 70.6 & 69.0 & 64.2 & 66.5
    & 72.4 & 74.4 \\

    PLM-8B & 8B
    & 76.6 & \change{80.4}
    & \change{92.2} & 91.4
    & 57.2 & 60.9 & 68.8 & 66.7
    & \best{78.8} & \best{77.5}
    & \change{73.2} & 74.6
    & 74.5 & 75.3 \\

    GLM-4.6V-Flash & 9B
    & 72.0 & 76.6 & 87.6 & 89.8
    & \best{74.6} & \best{78.2}
    & 72.4 & 71.2 & 75.4 & 74.5
    & 71.6 & 74.6
    & \best{75.6} & \best{77.5} \\

    Kimi-VL-A3B & 16B
    & \change{77.0} & 79.6 & 87.8 & 87.3
    & 67.4 & 72.4 & 70.6 & 68.8
    & 76.4 & 74.5 & 61.2 & 61.6
    & 73.4 & 74.0 \\

    \midrule
    \multicolumn{16}{l}{\emph{Open-weight, $>$20B}} \\

    DeepSeek-VL2 & 27B
    & 50.0 & 47.7 & 72.4 & 66.9
    & 48.4 & 45.2 & 55.6 & 52.0
    & 41.2 & 39.0 & 47.8 & 49.2
    & 52.6 & 50.0 \\

    Qwen3.8-27B & 27B
    & \change{81.8} & 83.8
    & 84.8 & 86.1
    & 81.0 & \change{87.9}
    & 76.0 & 77.3
    & \best{82.2} & \best{84.5}
    & 76.6 & \change{84.1}
    & 80.4 & \change{84.0} \\

    Gemma-4-31B-it & 31B
    & 68.8 & 75.7 & 83.2 & 82.9
    & 74.2 & 79.1 & 81.4 & 81.3
    & 65.8 & 65.5 & 62.8 & 65.1
    & 72.7 & 74.9 \\

    GLM-4.6V & 106B
    & 79.0 & 83.4
    & \change{89.0} & 89.0
    & 77.0 & 82.4 & 80.2 & 80.0
    & 78.2 & 79.0 & 71.4 & 74.6
    & 79.1 & 81.4 \\

    Qwen3.5-122B & 122B
    & 76.0 & 81.3
    & \change{89.0} & 91.8
    & 77.2 & 82.1 & 75.6 & 75.2
    & 67.0 & 66.3 & 72.8 & 77.3
    & 76.3 & 79.0 \\

    MiniMax-M3.1-Flash & 220B
    & 78.8 & 79.6 & 87.6 & 89.0
    & \change{81.2} & 83.6
    & \best{83.6} & \best{86.4}
    & 78.4 & 81.5
    & \change{77.8} & 83.0
    & \change{81.2} & 83.8 \\

    Qwen3-VL-235B & 235B
    & 80.8 & \change{87.7}
    & 88.2 & \change{93.9}
    & 73.4 & 77.9 & 78.2 & 80.0
    & 77.4 & 76.5 & 70.6 & 74.3
    & 78.1 & 81.7 \\

    DeepSeek-V4-Flash & 305B
    & 72.2 & 75.3 & 81.8 & 80.0
    & 69.8 & 75.2 & 72.6 & 72.0
    & 57.4 & 56.0 & 62.4 & 64.3
    & 69.4 & 70.5 \\

    \midrule
    \multicolumn{16}{l}{\emph{Proprietary}} \\

    Gemini 3.8 Flash &
    & 80.4 & 88.1 & 86.0 & 86.1
    & 89.0 & 93.9 & 91.2 & 93.3
    & 84.6 & 86.8 & 76.6 & 84.3
    & 84.6 & 88.8 \\

    Gemini 4 Argon &
    & 85.2 & 90.6
    & \change{92.4} & 95.1
    & 92.2 & \change{97.6}
    & \change{94.4} & 96.5
    & \best{94.4} & \best{96.0}
    & 79.2 & 87.8
    & \change{89.6} & 93.9 \\

    Claude Opus 5.5 &
    & 84.4 & 91.1 & 89.6 & 93.5
    & 86.0 & 93.6 & 91.0 & 94.9
    & 86.8 & 89.3 & 79.8 & 87.0
    & 86.3 & 91.6 \\

    Claude Fable 5.1 &
    & \best{88.0} & \best{93.6}
    & 90.4 & 93.5
    & \change{93.0} & 96.1
    & 90.2 & 93.1 & 82.6 & 83.5
    & 74.8 & 79.7
    & 86.5 & 89.9 \\

    GPT-6.1 Sol &
    & 83.8 & 91.5 & 91.4 & 95.1
    & 87.8 & 93.3 & 91.2 & 95.2
    & 88.0 & 90.8
    & \change{83.8} & 91.4
    & 87.7 & 92.9 \\

    GPT-6 Astra &
    & 83.2 & 91.1
    & 92.0 & \change{95.5}
    & 88.8 & 95.8
    & 93.2 & \change{97.3}
    & 89.4 & 92.8
    & 83.6 & \change{92.2}
    & 88.4 & \change{94.1} \\

    \midrule
    \multicolumn{16}{l}{\emph{Change in highest-to-lowest accuracy gap (pp)}} \\

    \multicolumn{2}{l}{Flagged removal}
    & \multicolumn{2}{c}{+8.0}
    & \multicolumn{2}{c}{+8.6}
    & \multicolumn{2}{c}{+7.8}
    & \multicolumn{2}{c}{+6.5}
    & \multicolumn{2}{c}{+3.8}
    & \multicolumn{2}{c}{+7.0}
    & \multicolumn{2}{c}{--} \\

    \multicolumn{2}{l}{Random removal (mean)}
    & \multicolumn{2}{c}{0.0}
    & \multicolumn{2}{c}{+0.8}
    & \multicolumn{2}{c}{0.0}
    & \multicolumn{2}{c}{0.0}
    & \multicolumn{2}{c}{0.0}
    & \multicolumn{2}{c}{0.0}
    & \multicolumn{2}{c}{--} \\
    \bottomrule
  \end{tabular}
\end{table*}

\subsection{Impact on Model Evaluation}
\label{sec:impact}

\paragraph{Evaluation setup.}
We report accuracy on both the audited set and the verified subset, which contains only samples that satisfy all audit criteria.
Together, the verified subsets from all seven benchmarks form VideoQA-Verified.
All models receive the same prompt requesting a single answer-option letter.
Models that support raw video receive the original file.
For other models, we sample frames uniformly at up to $1$ fps, including the first and last frames, subject to each model's frame limit.
Models that support audio also receive the audio track. Note that we do not re-evaluate models on LongVideoBench as most models can process a maximum of 256 frames, which is too sparse for hour-long video question answering. Full inference settings are provided in the supplementary material.

\paragraph{Changes in model rankings and accuracy.}
Model rankings are used to judge progress, but their meaning depends on the validity of the samples and answer keys used to compute them.
Re-evaluating the same predictions on the verified subsets changes the top-scoring model on four of the six benchmarks (\cref{tab:vlm}).
Leading models are often separated by narrow accuracy margins, making the samples that determine those margins consequential.
Once flagged samples are excluded, several of these close comparisons reverse, changing which model ranks first.
Removing flagged samples also widens the highest-to-lowest accuracy gap on every benchmark (\cref{tab:vlm}, bottom rows).
These increases exceed those from matched-size random removal over $5{,}000$ trials per benchmark (all $p < 10^{-3}$).
Sample validity is therefore part of the evidence needed to establish a model's advantage.

Different sample defects distort model comparisons in different directions (\cref{fig:scoring_effects}).
On shortcut-solvable samples, the illustrated models obtain higher scores and exhibit smaller performance gaps than on verified samples (\emph{Quantity}).
These samples make models with different performance on the intended task appear more similar.
Answer defects withhold credit from correct responses.
Accepting valid alternative answers reveals performance hidden by a single reference label (\emph{Manner}), while correcting erroneous labels recovers credit for answers the models already got right (\emph{Quality}).
With an added ``none of the above'' option, models reject invalid options more often on Relation samples than on verified samples.
Forced-choice scoring otherwise hides this ability to recognize questions with no valid answer.
Benchmark quality therefore affects both the apparent strength of individual models and the differences used to rank them.

\begin{takeaway}[Key Takeaway]
Removing flagged samples changes the top-scoring model on most benchmarks.
Flawed samples systematically obscure differences in model capability.
\end{takeaway}

\providecommand{\std}[1]{\,{\scriptsize$\pm$#1}}

\section{VidCheck: Learning to Audit}
\label{sec:vidcheck}

The audit in \cref{sec:protocol} gives us samples with verified audit labels, but repeating it for every new benchmark would require the same trained annotators and review tiers each time.
We therefore distill the audit into \emph{VidCheck}, a VLM that predicts which maxim, if any, a sample violates, with no human in the loop.
Our key insight is that each Gricean check is already a yes-or-no question about a (video, question, answer) tuple.
Detection therefore reduces to visual question answering and inherits a simple scoring rule from VQAScore~\cite{lin2024vqascore}. 

\subsection{Training Data}
\label{sec:vidcheck_data}

We train and evaluate VidCheck on the audited samples of \cref{fig:violation_rates}: $500$ samples from each of six benchmarks, drawn from $2{,}391$ distinct video clips.
For each sample, we take the final label committed on the platform and convert it into one binary target per check: $y_k = 1$ if the sample violates check $k$, and $y_k = 0$ otherwise.
We score five of the six checks (Relation, Manner, Quality, Text-only, and Single-frame).
And we leave out the audio-only check, as only a few benchmarks have audio input.

Two properties of the taxonomy shape these targets.
First, Relation, Manner, and Quality are mutually exclusive by construction, and the exported labels contain no sample that violates more than one of them.
Second, the minimal-evidence question is undefined when a question has no valid answer or more than one.
We therefore mask both Quantity checks for the $433$ samples that violate Relation or Manner, rather than counting them as negatives.
We also label text-only samples as Single-frame positives, since their answers remain available regardless of the frame shown.

To evaluate rare violations, we use five-fold cross-validation grouped by video clip, ensuring that no clip appears in both training and test sets.
Folds are stratified by benchmark, violation labels, and Quantity masking.
Within each training fold, we reserve $10\%$ of clips for validation.

\begin{table*}[!t]
  \centering
  \setlength{\tabcolsep}{5pt}
  \captionsetup{position=top,skip=3pt}
  \caption{\textbf{Finetuning on verified labels makes auditing learnable.}
  AUROC ($\times 100$; chance $= 50$), reported as mean $\pm$ standard deviation over five folds grouped by video clip.
  Individual checks use balanced test sets; ``Any violation'' uses the natural sample distribution.}
  \label{tab:vidcheck_main}
  \begin{tabular}{llcccccc}
    \toprule
    & & \multicolumn{3}{c}{Answerability} & \multicolumn{2}{c}{Quantity} & \\
    \cmidrule(lr){3-5}\cmidrule(lr){6-7}
    Model & Prompt & Relation & Manner & Quality & Text-only & Single-frame & Any violation \\
    \midrule
    \multicolumn{8}{l}{\emph{Zero-shot}} \\
    Qwen3.5-9B & short       & 37.4\std{9.1} & 54.1\std{4.6} & 45.8\std{4.5} & 51.6\std{3.1}  & 59.3\std{2.4} & 47.6\std{2.2} \\
    Qwen3.5-9B & no examples & 44.5\std{4.5} & 58.2\std{5.2} & 45.7\std{7.9} & 58.0\std{16.5} & 59.1\std{4.4} & 51.2\std{1.4} \\
    Qwen3.5-9B & full        & 41.7\std{3.6} & 55.9\std{4.0} & 45.8\std{8.2} & 57.0\std{16.5} & 59.3\std{3.7} & 51.9\std{2.1} \\
    GPT-6-Astra & full & 72.1\std{6.7} & 74.4\std{4.0} & 73.5\std{6.1} & 83.3\std{4.3} & \textbf{89.5}\std{2.6} & 71.4\std{3.4} \\
    \midrule
    \multicolumn{8}{l}{\emph{Finetuned}} \\
    VidCheck-9B (ours) & full & \textbf{82.1}\std{5.0} & \textbf{77.4}\std{4.2} & \textbf{78.0}\std{7.8} & \textbf{91.2}\std{7.3} & 88.3\std{1.6} & \textbf{75.2}\std{3.2} \\
    \bottomrule
  \end{tabular}
\end{table*}

\subsection{Detecting Violations}
\label{sec:vidcheck_detect}

\paragraph{Checks as yes-or-no questions.}
Let $x = (v, q, \mathcal{O}, a)$ denote a sample comprising a video, question, answer options, and labeled answer.
For each check $k$, a template $T_k$ adapts the annotation guidelines into a yes-or-no question with a criterion definition and an example.
The Quality prompt distinguishes incorrect labels from missing or multiple valid options.
Only Quality receives the labeled answer.

\paragraph{Scoring.}
Following VQAScore~\cite{lin2024vqascore}, we read the score of each check directly from the model's next-token distribution rather than from generated text:
\begin{equation}
  s_k(x) = \frac{p_\theta\big(\text{Yes} \mid v,\ T_k(x)\big)}{p_\theta\big(\text{Yes} \mid v,\ T_k(x)\big) + p_\theta\big(\text{No} \mid v,\ T_k(x)\big)},
  \label{eq:score}
\end{equation}
Each check requires a single forward pass without generating free-form text.
We define the sample-level score as $s(x) = \max_k s_k(x)$, while retaining individual scores to identify the predicted violation type.
Token-level implementation details are provided in the supplementary material.

\paragraph{Training.}
We finetune Qwen3.5-9B~\cite{qwen35} with LoRA~\cite{hu2022lora}, using cross-entropy on the verified Yes/No answer token.
The vision encoder and projector remain frozen.
To reduce class imbalance, we retain all positives and sample at most three negatives per positive for each check.
We cap each clip's contribution to prevent frequently sampled clips from dominating training.
This prevents clips with many questions from dominating optimization and encourages learning across diverse video contexts.
We shuffle answer options while preserving their labels and vary the sampled frames across epochs.
We select checkpoints by mean AUROC on the inner validation set.
Full hyperparameters and computational costs are provided in the supplementary material.

\paragraph{Evaluation.}
We evaluate each check on all test positives and an equal number of sampled negatives per fold, including samples with other violation types. Sample-level detection uses the full test folds at their natural distribution. We report AUROC and average precision; additional metrics and threshold selection are detailed in the supplementary material. We compare the untuned backbone under \emph{full}, \emph{no examples}, and question-only prompts, alongside GPT-6-Astra using the full template.

\subsection{Results}
\label{sec:vidcheck_results}

\paragraph{Auditing is a challenging zero-shot skill.}
\Cref{tab:vidcheck_main} shows that the untuned Qwen3.5-9B cannot audit these questions.
Every check stays within $10$ points of chance, and Relation and Quality fall below it ($37$ to $46$ AUROC), which means the model assigns higher violation scores to well-formed questions than to flawed ones.
Prompt wording does not help either: the full template, the version without its example, and the bare check question all land within a few points of one another.
The definitions our annotators needed are therefore not enough on their own for a model of this size. However, we find that a stronger closed-source model like GPT-6-Astra is able to use the definitions and perform better.

\paragraph{Finetuning makes the task learnable.}

VidCheck-9B achieves $77$ to $91$ AUROC across five checks, improving over the untuned backbone by $21$ (Manner) to $40$ (Relation) points. Performance is strongest on Quantity violations, while answer-validity checks remain more challenging. Nevertheless, the gains on Relation, Manner, and Quality show that fine-tuning also improves detection of more complex answer defects. The sample-level flag reaches $75$ AUROC and $62$ average precision, despite accumulating false positives across checks. Overall, our approach outperforms the zero-shot baselines, including the strong closed-source GPT-6-Astra, although the margin is smaller against the latter.

\paragraph{Gains hold across benchmarks and error types.}

We provide per-benchmark results in the supplementary material.
Single-frame and Manner improve on all six benchmarks, with TempCompass Single-frame rising from $44$ to $94$.
Quality improves wherever sufficient positives are available, and Relation improves on all but one benchmark, including a gain from $33$ to $87$ on MVBench.
The main exception is NExT-QA Relation, where VidCheck remains near chance ($53$ AUROC) on $12$ positives.
Perception Test has too few answerability violations to evaluate three of its cells.

\vspace{-5pt}
\section{Conclusion}
\label{sec:conclusion}

We operationalize Grice's maxims as a systematic audit of VideoQA sample validity.
Across seven widely used benchmarks, answer defects and evidence shortcuts affect model comparisons by obscuring performance differences and withholding credit from valid responses.
VidCheck learns to identify these issues from verified annotations, enabling automatic screening of potentially problematic samples.
Our study focuses on individual multiple-choice samples judged in isolation, and the audit relies on trained annotators.
Extending the framework to other question formats and modalities, while improving the scalability and coverage of automated auditing, could support broader benchmark quality assessment.
Ultimately, judging model progress requires checking both sample validity and whether correct answers demonstrate the intended capabilities.

\section*{Acknowledgments}
This material is based upon work supported by the National
Science Foundation Graduate Research Fellowship Program
under Grant No(s) (NSF grant number: DGE2140739). Any
opinions, findings, and conclusions or recommendations expressed in this material are those of the author(s) and do
not necessarily reflect the views of the National Science
Foundation.

{
    \small
    \nocite{*} %
    \bibliographystyle{ieeenat_fullname}
    \bibliography{main}
}
\clearpage
\twocolumn
\onecolumn
\begin{center}{\large\bfseries Auditing VideoQA Benchmarks}\par\smallskip{\large Supplementary Material}\end{center}
\makeatletter
\setlength{\@fptop}{0pt}
\setlength{\@fpsep}{12pt}
\setlength{\@fpbot}{0pt plus 1fil}
\setlength{\@dblfptop}{0pt}
\setlength{\@dblfpsep}{12pt}
\setlength{\@dblfpbot}{0pt plus 1fil}
\makeatother
\appendix
\setcounter{figure}{0}
\setcounter{table}{0}
\renewcommand{\theHfigure}{supp.\arabic{figure}}
\renewcommand{\theHtable}{supp.\arabic{table}}
\renewcommand{\thefigure}{S\arabic{figure}}
\renewcommand{\thetable}{S\arabic{table}}
\begin{multicols}{2}
\begingroup\small
\noindent\textbf{Supplementary overview.}
\begin{itemize}
\setlength{\itemsep}{1pt}
\setlength{\parsep}{0pt}
\setlength{\topsep}{2pt}
\item \Cref{sec:supp_a_results} presents the LongVideoBench audit and additional model re-evaluation analyses.
\item \Cref{sec:supp_b_vidcheck_results} covers VidCheck generalization, detailed results, and ablations.
\item \Cref{sec:supp_c_details} provides model re-evaluation and VidCheck implementation details.
\item \Cref{sec:supp_d_guidelines} consolidates the audit manual, annotator training, and verification procedures.
\item \Cref{sec:supp_visual_examples} illustrates the four audit criteria with verified benchmark samples.
\item \Cref{sec:supp_f_platform} describes the annotation platform and shows its interface.
\end{itemize}
\endgroup
\section{Additional Audit and Re-evaluation Results}
\label{sec:supp_a_results}

\subsection{Audit Statistics Across Benchmarks}
Different benchmark designs place different demands on questions and answers, and our audit reveals distinct profiles of answer defects and evidence shortcuts.
\Cref{tab:supp_maxims} provides the detailed distributions underlying the main-paper figure.
Each percentage uses all 500 audited samples from that benchmark as its denominator.
Quantity subcategories partition the Quantity total.

\subsection{Additional Audit of LongVideoBench}
\label{sec:supp_longvideobench}
We extend the main-paper audit to LongVideoBench~\cite{wu2024longvideobench} to examine sample validity in long-video evaluation.
We audit 500 questions from its official validation split, which provides public answer labels.
We stratify by the dataset-provided duration groups and question categories, allocating samples in proportion to each stratum's representation in the validation set.
We then sample randomly within each stratum using a fixed seed.
The duration groups follow the official dataset labels, and the sampled set preserves the validation split's proportion of subtitle-referring questions.
Our LongVideoBench audit shows that long-video evaluation also faces answer-validity problems (\cref{tab:supp_lvb_audit}).
Answer defects account for most flagged samples, and subtitle-referring questions are flagged more often than other questions.
Longer video context therefore does not remove the need to verify individual questions and answers.
We report the human audit separately from model re-evaluation because long-video inference requires a dedicated input protocol.
For a one-hour video, our 256-frame cap would space frames roughly 14 seconds apart, substantially reducing temporal coverage relative to the main-paper setting.
\end{multicols}
\begin{suppinlinetable}
\centering\footnotesize
\setlength{\tabcolsep}{4pt}
\caption{\textbf{Audit outcomes across benchmarks.}
Percentages show audit-label distributions within each benchmark.
Both answer defects and evidence shortcuts contribute to flagged samples, with their prevalence varying across benchmarks.}
\label{tab:supp_maxims}
\begin{tabular}{lrrrrrrrrr}
\toprule
Benchmark & Verified & Flagged & Relation & Manner & Quality & \multicolumn{4}{c}{Quantity} \\
\cmidrule(lr){7-10}
& & & & & & All & Single-frame & Text-only & Audio-only \\
\midrule
EgoSchema~\cite{mangalam2023egoschema} & 46.6 & 53.4 & 16.4 & 15.2 & 4.2 & 17.6 & 14.0 & 3.6 & 0.0 \\
NExT-QA~\cite{xiao2021nextqa} & 48.6 & 51.4 & 2.4 & 15.4 & 1.8 & 31.8 & 25.2 & 6.4 & 0.2 \\
Video-MME~\cite{fu2024videomme} & 63.2 & 36.8 & 2.4 & 10.2 & 4.2 & 20.0 & 7.2 & 4.0 & 8.8 \\
TempCompass~\cite{liu2024tempcompass} & 75.0 & 25.0 & 1.2 & 1.8 & 4.2 & 17.8 & 17.4 & 0.4 & 0.0 \\
Perception Test~\cite{patraucean2023perception} & 79.8 & 20.2 & 2.4 & 2.8 & 1.0 & 14.0 & 13.4 & 0.4 & 0.2 \\
MVBench~\cite{li2024mvbench} & 74.0 & 26.0 & 9.8 & 6.6 & 3.6 & 6.0 & 4.6 & 0.6 & 0.8 \\
\midrule
Total & 64.5 & 35.5 & 5.8 & 8.7 & 3.2 & 17.9 & 13.6 & 2.6 & 1.7 \\
\bottomrule
\end{tabular}
\end{suppinlinetable}

\begin{suppinlinetable}
\centering
\footnotesize
\setlength{\tabcolsep}{4pt}
\caption{\textbf{Audit outcomes on LongVideoBench.}
Category proportions (\%) are reported by video duration and question type; $n$ denotes samples.
Answer defects remain prevalent in long-video evaluation, and subtitle-referring questions are flagged more often.}
\label{tab:supp_lvb_audit}
\begin{tabular}{lrrrrrrrrrr}
\toprule
Group & $n$ & Verified & Flagged & Relation & Manner & Quality & \multicolumn{4}{c}{Quantity} \\
\cmidrule(lr){8-11}
& & & & & & & All & Single-frame & Text-only & Audio-only \\
\midrule
\textbf{All samples} & 500 & 63.4 & \textbf{36.6} & 15.8 & 8.2 & 4.6 & 8.0 & 5.2 & 2.6 & 0.2 \\
\midrule
\multicolumn{11}{l}{\textit{Duration group}} \\
15 s & 72 & 52.8 & 47.2 & 19.4 & 8.3 & 2.8 & 16.7 & 12.5 & 4.2 & 0 \\
1 min & 64 & 53.1 & 46.9 & 17.2 & 9.4 & 4.7 & 15.6 & 7.8 & 7.8 & 0 \\
10 min & 153 & 71.2 & 28.8 & 13.1 & 6.5 & 4.6 & 4.6 & 3.3 & 0.7 & 0.7 \\
1 h & 211 & 64.5 & 35.5 & 16.1 & 9.0 & 5.2 & 5.2 & 3.3 & 1.9 & 0 \\
\midrule
\multicolumn{11}{l}{\textit{Question type}} \\
Subtitle-referring & 200 & 56.0 & 44.0 & 22.5 & 6.0 & 5.5 & 10.0 & 7.0 & 3.0 & 0 \\
Other questions & 300 & 68.3 & 31.7 & 11.3 & 9.7 & 4.0 & 6.7 & 4.0 & 2.3 & 0.3 \\
\bottomrule
\end{tabular}
\end{suppinlinetable}

\clearpage
\begin{multicols}{2}
\subsection{Additional Evaluation Statistics}

\paragraph{Criterion-specific scoring effects.}
\Cref{tab:supp_criterion_effects} compares shortcut and verified accuracy, then measures the credit recovered by accepting valid alternatives or correcting reference labels.
Models score higher on shortcut samples, while rescoring Manner and Quality samples reveals valid responses that the original keys reject.
For Quality, the comparison uses samples with a confirmed corrected answer.
Proprietary models recover more credit from corrected Quality labels than the open-weight models in this comparison.
In \cref{tab:supp_effect_relation}, adding ``None of the above'' leads models to reject Relation samples more often than verified controls.
These results distinguish failures to answer from failures of the answer key, and show that models can recognize some questions with no valid option.
\end{multicols}
\begin{suppinlinetable}
\centering\small
\setlength{\tabcolsep}{3pt}
\caption{\textbf{Effects of shortcuts and answer defects on model scores.}
Quantity compares shortcut and verified accuracy; Manner accepts all valid options; Quality corrects erroneous reference labels.
Models score higher on shortcuts and recover credit when valid answers are recognized.
Accuracy is reported in percent; $\Delta$ is shortcut minus verified accuracy for Quantity and corrected minus original accuracy for Manner and Quality (pp).}
\label{tab:supp_criterion_effects}
\label{tab:supp_effect_quantity}
\label{tab:supp_effect_manner}
\label{tab:supp_effect_quality}
\label{tab:supp_only_models}
\begin{tabular}{lrrr@{\hspace{10pt}}rrr@{\hspace{10pt}}rrr}
\toprule
& \multicolumn{3}{c}{\textbf{Quantity}} & \multicolumn{3}{c}{\textbf{Manner}} & \multicolumn{3}{c}{\textbf{Quality}} \\
\cmidrule(lr){2-4}\cmidrule(lr){5-7}\cmidrule(lr){8-10}
Model & Verified & Shortcut & $\Delta$ & Original & Corrected & $\Delta$ & Original & Corrected & $\Delta$ \\
\midrule
\multicolumn{10}{l}{\emph{Open-weight, $\leq 20$B}} \\
LLaVA-Video-7B & 67.1 & 86.0 & \cellcolor{green!12}+18.9 & 51.8 & 88.5 & \cellcolor{green!12}+36.7 & 34.1 & 53.8 & \cellcolor{green!12}+19.8 \\
Molmo2-8B & 73.6 & 88.3 & \cellcolor{green!12}+14.7 & 60.1 & 88.1 & \cellcolor{green!12}+28.0 & 35.2 & 48.4 & \cellcolor{green!12}+13.2 \\
Qwen3-VL-8B & 73.3 & 93.1 & \cellcolor{green!12}+19.8 & 55.5 & 90.0 & \cellcolor{green!12}+34.5 & 23.1 & 61.5 & \cellcolor{green!12}+38.5 \\
PLM-8B & 74.2 & 90.1 & \cellcolor{green!12}+15.9 & 67.1 & 89.2 & \cellcolor{green!12}+22.1 & 30.8 & 53.8 & \cellcolor{green!12}+23.1 \\
GLM-4.6V-Flash & 76.7 & 93.5 & \cellcolor{green!12}+16.9 & 57.7 & 88.8 & \cellcolor{green!12}+31.1 & 29.7 & 60.4 & \cellcolor{green!12}+30.8 \\
Kimi-VL-A3B & 72.8 & 91.0 & \cellcolor{green!12}+18.2 & 63.9 & 90.0 & \cellcolor{green!12}+26.1 & 33.0 & 54.9 & \cellcolor{green!12}+22.0 \\
\midrule
\multicolumn{10}{l}{\emph{Open-weight, $>20$B}} \\
DeepSeek-VL2 & 49.0 & 77.4 & \cellcolor{green!12}+28.4 & 41.0 & 76.2 & \cellcolor{green!12}+35.2 & 29.7 & 39.6 & \cellcolor{green!12}+9.9 \\
Qwen3.8-27B & 83.7 & 92.4 & \cellcolor{green!12}+8.6 & 56.2 & 94.2 & \cellcolor{green!12}+38.0 & 22.0 & 69.2 & \cellcolor{green!12}+47.3 \\
Gemma-4-31B & 74.1 & 93.5 & \cellcolor{green!12}+19.4 & 47.4 & 91.5 & \cellcolor{green!12}+44.1 & 27.5 & 63.7 & \cellcolor{green!12}+36.3 \\
GLM-4.6V & 80.7 & 95.2 & \cellcolor{green!12}+14.5 & 61.2 & 93.5 & \cellcolor{green!12}+32.3 & 28.6 & 59.3 & \cellcolor{green!12}+30.8 \\
Qwen3.5-122B & 77.7 & 94.2 & \cellcolor{green!12}+16.5 & 60.5 & 91.9 & \cellcolor{green!12}+31.4 & 30.8 & 62.6 & \cellcolor{green!12}+31.9 \\
MiniMax-M3.1-Flash & 83.8 & 95.9 & \cellcolor{green!12}+12.1 & 58.0 & 88.8 & \cellcolor{green!12}+30.8 & 19.8 & 70.3 & \cellcolor{green!12}+50.5 \\
Qwen3-VL-235B & 80.5 & 93.7 & \cellcolor{green!12}+13.2 & 61.2 & 93.1 & \cellcolor{green!12}+31.9 & 26.4 & 62.6 & \cellcolor{green!12}+36.3 \\
DeepSeek-V4-Flash & 69.2 & 90.3 & \cellcolor{green!12}+21.1 & 53.6 & 91.9 & \cellcolor{green!12}+38.3 & 25.3 & 60.4 & \cellcolor{green!12}+35.2 \\
\midrule
\multicolumn{10}{l}{\emph{Proprietary}} \\
Gemini 3.8 Flash & 88.8 & 97.2 & \cellcolor{green!12}+8.4 & 64.6 & 96.9 & \cellcolor{green!12}+32.3 & 19.8 & 75.8 & \cellcolor{green!12}+56.0 \\
Gemini 4 Argon & 94.0 & 98.7 & \cellcolor{green!12}+4.7 & 67.5 & 97.7 & \cellcolor{green!12}+30.2 & 26.4 & 71.4 & \cellcolor{green!12}+45.1 \\
Claude Opus 5.5 & 91.4 & 97.9 & \cellcolor{green!12}+6.5 & 64.2 & 96.9 & \cellcolor{green!12}+32.7 & \textbf{12.1} & \textbf{81.3} & \cellcolor{green!12}\textbf{+69.2} \\
Claude Fable 5.1 & 89.2 & 98.9 & \cellcolor{green!12}+9.7 & 65.4 & 96.9 & \cellcolor{green!12}+31.5 & 23.1 & 68.1 & \cellcolor{green!12}+45.1 \\
GPT-6.1 Sol & 92.8 & 97.2 & \cellcolor{green!12}+4.4 & 67.7 & 97.7 & \cellcolor{green!12}+30.0 & 16.5 & 75.8 & \cellcolor{green!12}+59.3 \\
GPT-6 Astra & 94.2 & 98.1 & \cellcolor{green!12}+3.9 & 64.2 & 97.7 & \cellcolor{green!12}+33.5 & 15.4 & 79.1 & \cellcolor{green!12}+63.7 \\
\bottomrule
\end{tabular}
\end{suppinlinetable}

\begin{suppinlinetable}
\centering\small
\setlength{\tabcolsep}{8pt}
\caption{\textbf{Recognizing questions without a valid answer.}
Models select an added ``None of the above'' option more often on Relation samples than on verified controls, although rejection remains incomplete.
Values are selection rates (\%).}
\label{tab:supp_effect_relation}
\begin{tabular}{lrrrr}
\toprule
Sample group & DeepSeek-VL2 & Qwen3-VL-235B & Claude Opus 5.5 & Gemini 4 Argon \\
\midrule
Verified control & 3.5 & 4.1 & 1.8 & 7.1 \\
Relation & 5.9 & 31.2 & 29.4 & 57.6 \\
\bottomrule
\end{tabular}
\end{suppinlinetable}

\clearpage
\begin{multicols}{2}
\paragraph{Group-level subset comparisons.}
\Cref{tab:supp_only_groups} compares accuracy on each audit category with all-items accuracy, averaging equally over models within each group.
Single-frame samples yield higher scores for both open-weight and proprietary models across benchmarks, whereas Relation, Manner, and Quality samples yield lower scores.
These opposing patterns show why flagged samples cannot be treated as a uniformly difficult subset.

\paragraph{Category-specific removal.}
\Cref{tab:supp_removal_models} measures the change in accuracy after removing each category separately.
Removing Quantity samples lowers scores, whereas removing Relation, Manner, or Quality samples raises them for every listed model.
An aggregate accuracy change can therefore conceal opposing effects of shortcuts and answer defects.
\end{multicols}
\begin{suppinlinetable}
\centering\small\renewcommand{\arraystretch}{0.9}
\setlength{\tabcolsep}{3pt}
\caption{\textbf{Accuracy differences across audit categories.}
Values compare category-specific accuracy with all-items accuracy, averaged equally over models within each group.
Single-frame samples yield higher scores, while answer-defect samples yield lower scores.
Green and red indicate positive and negative differences (pp).}
\label{tab:supp_only_groups}
\begin{tabular}{llrrrrrrr}
\toprule
Benchmark & Group & Quantity & Single-frame & Text-only & Audio-only & Relation & Manner & Quality \\
\midrule
\multirow{2}{*}{EgoSchema} & Open-weight & \cellcolor{green!12}+24.3 & \cellcolor{green!12}+24.7 & \cellcolor{green!12}+22.7 & -- & \cellcolor{red!12}-15.4 & \cellcolor{red!12}-20.8 & \cellcolor{red!12}-33.1 \\
 & Proprietary & \cellcolor{green!12}+13.9 & \cellcolor{green!12}+14.4 & \cellcolor{green!12}+12.1 & -- & \cellcolor{red!12}-9.8 & \cellcolor{red!12}-17.8 & \cellcolor{red!12}-52.5 \\
\midrule
\multirow{2}{*}{NExT-QA} & Open-weight & \cellcolor{green!12}+10.7 & \cellcolor{green!12}+10.5 & \cellcolor{green!12}+11.3 & \cellcolor{green!12}+14.2 & \cellcolor{red!12}-13.7 & \cellcolor{red!12}-11.8 & \cellcolor{red!12}-54.0 \\
 & Proprietary & \cellcolor{green!12}+8.2 & \cellcolor{green!12}+8.0 & \cellcolor{green!12}+8.9 & \cellcolor{green!12}+9.5 & \cellcolor{red!12}-16.3 & \cellcolor{red!12}-16.5 & \cellcolor{red!12}-70.2 \\
\midrule
\multirow{2}{*}{Video-MME} & Open-weight & \cellcolor{green!12}+9.7 & \cellcolor{green!12}+27.9 & \cellcolor{green!12}+17.7 & \cellcolor{red!12}-8.9 & \cellcolor{red!12}-28.4 & \cellcolor{red!12}-23.2 & \cellcolor{red!12}-35.7 \\
 & Proprietary & \cellcolor{green!12}+7.3 & \cellcolor{green!12}+10.7 & \cellcolor{green!12}+10.0 & \cellcolor{green!12}+3.3 & \cellcolor{red!12}-31.9 & \cellcolor{red!12}-20.4 & \cellcolor{red!12}-61.5 \\
\midrule
\multirow{2}{*}{TempCompass} & Open-weight & \cellcolor{green!12}+17.5 & \cellcolor{green!12}+18.3 & \cellcolor{red!12}-13.6 & -- & \cellcolor{red!12}-20.7 & \cellcolor{red!12}-24.3 & \cellcolor{red!12}-42.0 \\
 & Proprietary & \cellcolor{green!12}+7.6 & \cellcolor{green!12}+7.8 & \cellcolor{red!12}-0.2 & -- & \cellcolor{red!12}-14.1 & \cellcolor{red!12}-23.3 & \cellcolor{red!12}-76.8 \\
\midrule
\multirow{2}{*}{Perception Test} & Open-weight & \cellcolor{green!12}+16.3 & \cellcolor{green!12}+16.7 & \cellcolor{green!12}+27.4 & \cellcolor{red!12}-33.3 & \cellcolor{red!12}-6.5 & \cellcolor{red!12}-18.0 & \cellcolor{red!12}-36.2 \\
 & Proprietary & \cellcolor{green!12}+8.5 & \cellcolor{green!12}+9.3 & \cellcolor{green!12}+12.3 & \cellcolor{red!12}-54.4 & \cellcolor{red!12}-15.5 & \cellcolor{red!12}-52.0 & \cellcolor{red!12}-41.0 \\
\midrule
\multirow{2}{*}{MVBench} & Open-weight & \cellcolor{green!12}+22.3 & \cellcolor{green!12}+23.7 & \cellcolor{green!12}+34.0 & \cellcolor{green!12}+5.4 & \cellcolor{red!12}-6.0 & \cellcolor{red!12}-25.8 & \cellcolor{red!12}-52.5 \\
 & Proprietary & \cellcolor{green!12}+18.8 & \cellcolor{green!12}+18.3 & \cellcolor{green!12}+20.5 & \cellcolor{green!12}+20.5 & \cellcolor{red!12}-20.3 & \cellcolor{red!12}-35.6 & \cellcolor{red!12}-71.2 \\
\bottomrule\end{tabular}\end{suppinlinetable}

\begin{suppinlinetable}
\centering
\small\renewcommand{\arraystretch}{0.9}
\setlength{\tabcolsep}{3pt}
\caption{\textbf{Accuracy changes after category-specific removal.}
Removing Quantity samples lowers scores, whereas removing answer-defect samples raises them.
All-items accuracy is reported in percent; green and red indicate positive and negative changes (pp).}
\label{tab:supp_removal_models}
\begin{tabular}{lrrrrrrrr}
\toprule
& All & \multicolumn{4}{c}{Remove Quantity} & Remove & Remove & Remove \\
\cmidrule(lr){3-6}
Model & items (\%) & All & Single-frame & Text-only & Audio-only & Relation & Manner & Quality \\
\midrule
\multicolumn{9}{l}{\textit{Open-weight}} \\
Qwen3.8-27B & 80.4 & \cellcolor{red!12}-2.6 & \cellcolor{red!12}-2.3 & \cellcolor{red!12}-0.3 & \cellcolor{green!12}+0.2 & \cellcolor{green!12}+1.3 & \cellcolor{green!12}+2.2 & \cellcolor{green!12}+1.9 \\
Qwen3-VL-235B & 78.1 & \cellcolor{red!12}\textbf{-3.4} & \cellcolor{red!12}-2.9 & \cellcolor{red!12}-0.6 & \cellcolor{green!12}+0.2 & \cellcolor{green!12}+0.9 & \cellcolor{green!12}+1.6 & \cellcolor{green!12}+1.7 \\
MiniMax-M3.1-Flash & 81.2 & \cellcolor{red!12}\textbf{-3.2} & \cellcolor{red!12}-2.7 & \cellcolor{red!12}-0.5 & \cellcolor{green!12}+0.2 & \cellcolor{green!12}+1.3 & \cellcolor{green!12}+2.2 & \cellcolor{green!12}+1.8 \\
GLM-4.6V & 79.1 & \cellcolor{red!12}\textbf{-3.5} & \cellcolor{red!12}-2.9 & \cellcolor{red!12}-0.6 & \cellcolor{green!12}+0.1 & \cellcolor{green!12}+0.9 & \cellcolor{green!12}+2.0 & \cellcolor{green!12}+1.5 \\
Qwen3.5-122B & 76.3 & \cellcolor{red!12}\textbf{-3.9} & \cellcolor{red!12}\textbf{-3.3} & \cellcolor{red!12}-0.5 & \cellcolor{green!12}+0.1 & \cellcolor{green!12}+1.1 & \cellcolor{green!12}+1.8 & \cellcolor{green!12}+1.4 \\
PLM-8B & 74.5 & \cellcolor{red!12}\textbf{-3.4} & \cellcolor{red!12}\textbf{-3.3} & \cellcolor{red!12}-0.3 & \cellcolor{green!12}+0.3 & \cellcolor{green!12}+0.3 & \cellcolor{green!12}+0.8 & \cellcolor{green!12}+1.4 \\
Kimi-VL-A3B & 73.4 & \cellcolor{red!12}\textbf{-3.9} & \cellcolor{red!12}\textbf{-3.4} & \cellcolor{red!12}-0.5 & \cellcolor{green!12}+0.1 & \cellcolor{green!12}+1.0 & \cellcolor{green!12}+1.0 & \cellcolor{green!12}+1.3 \\
Molmo2-8B & 72.7 & \cellcolor{red!12}\textbf{-3.4} & \cellcolor{red!12}\textbf{-3.1} & \cellcolor{red!12}-0.4 & \cellcolor{green!12}+0.3 & \cellcolor{green!12}+1.0 & \cellcolor{green!12}+1.2 & \cellcolor{green!12}+1.2 \\
Gemma-4-31B & 72.7 & \cellcolor{red!12}\textbf{-4.5} & \cellcolor{red!12}\textbf{-3.6} & \cellcolor{red!12}-0.6 & 0.0 & \cellcolor{green!12}+1.1 & \cellcolor{green!12}+2.4 & \cellcolor{green!12}+1.5 \\
GLM-4.6V-Flash & 75.6 & \cellcolor{red!12}\textbf{-3.9} & \cellcolor{red!12}\textbf{-3.5} & \cellcolor{red!12}-0.5 & \cellcolor{green!12}+0.3 & \cellcolor{green!12}+1.1 & \cellcolor{green!12}+2.1 & \cellcolor{green!12}+1.4 \\
Qwen3-VL-8B & 72.4 & \cellcolor{red!12}\textbf{-4.5} & \cellcolor{red!12}\textbf{-3.8} & \cellcolor{red!12}-0.6 & \cellcolor{green!12}+0.2 & \cellcolor{green!12}+0.9 & \cellcolor{green!12}+1.8 & \cellcolor{green!12}+1.5 \\
DeepSeek-V4-Flash & 69.4 & \cellcolor{red!12}\textbf{-4.5} & \cellcolor{red!12}\textbf{-3.7} & \cellcolor{red!12}-0.7 & \cellcolor{green!12}+0.1 & \cellcolor{green!12}+0.6 & \cellcolor{green!12}+1.5 & \cellcolor{green!12}+1.4 \\
LLaVA-Video-7B & 67.6 & \cellcolor{red!12}\textbf{-4.0} & \cellcolor{red!12}\textbf{-3.5} & \cellcolor{red!12}-0.5 & \cellcolor{green!12}+0.3 & \cellcolor{green!12}+0.8 & \cellcolor{green!12}+1.5 & \cellcolor{green!12}+1.1 \\
DeepSeek-VL2 & 52.6 & \cellcolor{red!12}\textbf{-5.4} & \cellcolor{red!12}\textbf{-4.2} & \cellcolor{red!12}-0.8 & 0.0 & \cellcolor{green!12}+0.8 & \cellcolor{green!12}+1.1 & \cellcolor{green!12}+0.7 \\
\midrule
\multicolumn{9}{l}{\textit{Proprietary}} \\
Gemini 4 Argon & 89.6 & \cellcolor{red!12}-2.0 & \cellcolor{red!12}-1.5 & \cellcolor{red!12}-0.2 & \cellcolor{red!12}-0.1 & \cellcolor{green!12}+1.2 & \cellcolor{green!12}+2.0 & \cellcolor{green!12}+2.0 \\
GPT-6 Astra & 88.4 & \cellcolor{red!12}-2.1 & \cellcolor{red!12}-1.6 & \cellcolor{red!12}-0.3 & 0.0 & \cellcolor{green!12}+1.3 & \cellcolor{green!12}+2.4 & \cellcolor{green!12}+2.3 \\
GPT-6.1 Sol & 87.7 & \cellcolor{red!12}-2.1 & \cellcolor{red!12}-1.7 & \cellcolor{red!12}-0.3 & 0.0 & \cellcolor{green!12}+1.4 & \cellcolor{green!12}+2.0 & \cellcolor{green!12}+2.3 \\
Claude Opus 5.5 & 86.3 & \cellcolor{red!12}-2.5 & \cellcolor{red!12}-2.0 & \cellcolor{red!12}-0.3 & 0.0 & \cellcolor{green!12}+1.0 & \cellcolor{green!12}+2.2 & \cellcolor{green!12}+2.3 \\
Claude Fable 5.1 & 86.5 & \cellcolor{red!12}-2.7 & \cellcolor{red!12}-2.2 & \cellcolor{red!12}-0.4 & 0.0 & \cellcolor{green!12}+0.7 & \cellcolor{green!12}+2.2 & \cellcolor{green!12}+2.0 \\
Gemini 3.8 Flash & 84.6 & \cellcolor{red!12}-2.7 & \cellcolor{red!12}-1.9 & \cellcolor{red!12}-0.3 & \cellcolor{red!12}-0.2 & \cellcolor{green!12}+1.2 & \cellcolor{green!12}+1.8 & \cellcolor{green!12}+2.0 \\
\bottomrule
\end{tabular}
\end{suppinlinetable}

\begin{multicols}{2}

\subsection{Performance-gap Control}
We test whether removing flagged samples widens model score differences beyond the effect of removing the same number of random samples.

\paragraph{Resampling design.}
For each benchmark, we compare removing flagged samples with 5,000 random removals of the same number of samples.
Each trial samples without replacement and evaluates every model on the same retained subset.
The control uses models with predictions for every audited sample and keeps their predictions fixed.

\paragraph{Performance-gap analysis.}
We define the performance gap as the highest minus the lowest model accuracy on a subset.
The highest- and lowest-scoring models are selected separately for each subset.
We compare the observed change in this gap with its random-removal distribution.
The one-sided empirical probability uses the fraction of random trials with an equal or larger change, with a plus-one correction.

The comparison in main-paper Table~1 supports a systematic effect of sample validity on performance gaps beyond that expected from reducing the evaluation set alone.

\subsection{Benchmark Sampling and Released Subsets}

\paragraph{Sampling design.}
We audit 500 samples from each of the six main benchmarks.
For benchmarks with predefined question categories, we allocate samples equally across categories and sample uniformly at random within each category.
Otherwise, we sample uniformly at random from the evaluation split.
Equal allocation gives each question category comparable coverage in the audit.
The reported proportions describe these audited samples.

\paragraph{Subset composition and release format.}
The verified subsets retain samples that pass all audit criteria, so their category composition reflects which samples survive the audit.
We will release benchmark sample identifiers, verified audit labels, and verified subset membership alongside the annotation platform.
These identifiers allow users to reconstruct the subsets from the original benchmark releases.
We will distribute the audit metadata rather than the source videos; users should obtain videos from the original providers under their applicable licenses.

\end{multicols}

\clearpage
\twocolumn
\makeatletter
\setlength{\@dblfptop}{0pt plus 1fil}
\makeatother
\providecommand{\std}[1]{\,{\scriptsize$\pm$#1}}

\section{Additional VidCheck Results}
\label{sec:supp_b_vidcheck_results}
\label{sec:supp_vidcheck}

This section extends the detection results of Table~2 of the main paper.
All numbers come from the same $5$-fold cross-validation, grouped by video clip, and are reported $\times 100$.
Implementation details are in \cref{sec:supp_d_vidcheck}.

\subsection{Full Detection Metrics}
\label{sec:supp_vidcheck_full}

\begin{table*}[!t]
  \centering
  \small
  \setlength{\tabcolsep}{3pt}
  \caption{\textbf{VidCheck-9B, all metrics} ($\times 100$).
  Per-check metrics use balanced test sets; mean $\pm$ std over five folds.
  TPR and TNR are pooled over folds, with Wilson $95\%$ intervals.
  \emph{Any violation} is evaluated at the natural distribution, where chance-level AP is $35.5$.}
  \label{tab:supp_vc_full}
  \resizebox{\linewidth}{!}{%
  \begin{tabular}{lcccccc}
    \toprule
    Check & AUROC & AP & Bal.\ acc. & F1 & TPR [95\% CI] & TNR [95\% CI] \\
    \midrule
    Relation      & 82.1\std{5.0} & 81.2\std{6.3} & 71.2\std{4.4} & 71.7\std{6.4}  & 75 [68, 81] & 68 [61, 75] \\
    Manner        & 77.4\std{4.2} & 77.8\std{5.9} & 68.9\std{4.4} & 66.3\std{6.1}  & 62 [56, 68] & 76 [71, 81] \\
    Quality       & 78.0\std{7.8} & 77.2\std{4.2} & 69.4\std{5.8} & 65.3\std{10.6} & 61 [51, 70] & 77 [67, 84] \\
    Text-only     & 91.2\std{7.3} & 91.9\std{7.2} & 78.7\std{6.5} & 78.7\std{7.5}  & 81 [70, 88] & 77 [66, 85] \\
    Single-frame  & 88.3\std{1.6} & 88.5\std{1.3} & 77.4\std{2.8} & 76.5\std{4.7}  & 75 [71, 79] & 80 [76, 83] \\
    \midrule
    Any violation & 75.2\std{3.2} & 62.2\std{4.7} & 67.6\std{3.1} & 57.8\std{3.4}  & -- & -- \\
    \bottomrule
  \end{tabular}}
\end{table*}

\Cref{tab:supp_vc_full} reports every metric for VidCheck-9B, with thresholds chosen per fold on inner validation.
The Answerability checks trade recall against specificity differently: Relation favors recall (TPR $75$, TNR $68$), while Manner and Quality favor specificity (TNR $76$ to $77$).
The sample-level flag reaches $62.2$ average precision against a chance level of $35.5$.

\paragraph{Comparison with GPT-6 Astra.}
VidCheck-9B outperforms GPT-6 Astra on four of the five checks and on the sample-level flag (Table~2 of the main paper).
The largest gains are on Relation ($+10.0$) and Text-only ($+7.9$), followed by Quality ($+4.5$) and Manner ($+3.0$).
GPT-6 Astra leads only on Single-frame ($89.5$ vs.\ $88.3$). We hypothesize that this check, which asks whether visual evidence persists across the clip, benefits most from the frontier model's stronger perception.
A $9$B open model trained on about $2{,}150$ samples with human-verified annotations per fold therefore audits more reliably than a frontier model on most checks, at a small fraction of its inference cost.

\begin{table*}[tp]
  \centering
  \small
  \setlength{\tabcolsep}{3pt}
  \caption{\textbf{Detection performance by benchmark and check} ($\times 100$).
  \textbf{(a)} AUROC of zero-shot Qwen3.5-9B (full prompt) $\to$ VidCheck-9B, pooled over the five test folds on balanced test instances.
  Parentheses give the number of positives.
  \textcolor{gray}{Gray} cells have fewer than $10$ positives and are not reliable; ``--'' marks an unavailable AUROC.
  \textbf{(b)} Empirical precision of VidCheck-9B flags on all eligible out-of-fold samples.
  Prevalence is given in parentheses and is computed over unmasked samples for Quantity checks.}
  \label{tab:supp_per_bench}
  \label{tab:supp_ppv}

  \textbf{(a) AUROC: zero-shot backbone $\to$ VidCheck-9B}\par
  \smallskip
  \begin{tabular}{lcccccc}
    \toprule
    Check & EgoSchema & NExT-QA & Video-MME & TempCompass & Percep.\ Test & MVBench \\
    \midrule
    Relation & 35 $\to$ \textbf{82} (82) & 57 $\to$ 53 (12) & 40 $\to$ \textbf{74} (12) & \textcolor{gray}{43 $\to$ 73 (6)} & 50 $\to$ 68 (12) & 33 $\to$ \textbf{87} (49) \\
    Manner & 53 $\to$ \textbf{70} (76) & 53 $\to$ \textbf{72} (77) & 52 $\to$ \textbf{74} (51) & \textcolor{gray}{55 $\to$ \textbf{76} (9)} & 36 $\to$ \textbf{61} (14) & 58 $\to$ \textbf{79} (33) \\
    Quality & 61 $\to$ \textbf{76} (21) & \textcolor{gray}{33 $\to$ \textbf{84} (9)} & 41 $\to$ \textbf{61} (21) & 52 $\to$ \textbf{77} (21) & \textcolor{gray}{25 $\to$ 36 (5)} & 36 $\to$ \textbf{86} (18) \\
    Text-only & 18 $\to$ 91 (18) & 51 $\to$ \textbf{86} (32) & 42 $\to$ \textbf{86} (20) & \textcolor{gray}{46 $\to$ 79 (2)} & \textcolor{gray}{-- (2)} & \textcolor{gray}{51 $\to$ 71 (3)} \\
    Single-frame & 64 $\to$ \textbf{88} (88) & 61 $\to$ \textbf{84} (158) & 57 $\to$ \textbf{83} (56) & 44 $\to$ \textbf{94} (89) & 61 $\to$ \textbf{84} (69) & 57 $\to$ \textbf{83} (26) \\
    \bottomrule
  \end{tabular}

  \medskip
  \textbf{(b) Precision at natural prevalence}\par
  \smallskip
  \begin{tabular}{lcccccc}
    \toprule
    Check & EgoSchema & NExT-QA & Video-MME & TempCompass & Percep.\ Test & MVBench \\
    \midrule
    Relation & 33 (16.4) & 6 (2.4) & 6 (2.4) & 4 (1.2) & 8 (2.4) & 22 (9.8) \\
    Manner & 33 (15.2) & 33 (15.4) & 23 (10.2) & 5 (1.8) & 7 (2.8) & 16 (6.6) \\
    Quality & 12 (4.2) & 6 (1.8) & 12 (4.2) & 12 (4.2) & 2 (1.0) & 10 (3.6) \\
    Text-only & 60 (5.3) & 36 (7.8) & 30 (4.6) & 22 (0.4) & -- (0.4) & 12 (0.7) \\
    Single-frame & 59 (25.7) & 71 (38.4) & 38 (12.8) & 48 (18.4) & 41 (14.6) & 22 (6.2) \\
    \bottomrule
  \end{tabular}
\end{table*}

\subsection{Results by Benchmark and Check}
\label{sec:supp_per_bench}

\paragraph{Breakdown.}
\Cref{tab:supp_per_bench}(a) breaks AUROC down by benchmark, pooled over the five test folds, with the number of positives in each cell.
All $30$ benchmark--check cells contain positives.
Among the $29$ cells with reported AUROC, VidCheck improves over the untuned backbone in $28$; Perception Test Text-only remains unreported.
Gains are consistent for Single-frame and Manner, which have positives on every benchmark, and are largest for Relation and Quality on MVBench ($33 \rightarrow 87$ and $36 \rightarrow 86$).

\paragraph{Failure cases.}
NExT-QA Relation is the only cell with adequate support where VidCheck does not improve ($57 \rightarrow 53$ on $12$ positives).
Many of these questions are terse fragments with short noun-phrase options (\eg, ``where did the boy turn his head to before he attempts to pick up the ball at the start'' with options such as ``face'' and ``railings''), so deciding whether any option fits requires interpreting an underspecified question rather than inspecting the video.
Perception Test has only $5$ Quality positives, so its Quality AUROC should be interpreted cautiously.

\paragraph{Precision at natural prevalence.}
Balanced test sets hide how often a flag is right in a real benchmark, where most samples are valid.
We therefore measure the empirical precision of VidCheck-9B flags on all eligible out-of-fold samples (\cref{tab:supp_ppv}(b)).
For Quantity checks, both precision and prevalence $\pi$ use unmasked samples.
An uninformative flag has precision equal to $\pi$, which is where zero-shot Qwen3.5-9B lies throughout.
In most cells, VidCheck raises precision $2$ to $20$ times above $\pi$, but flags for rare violations remain mostly false positives.

\begin{table}[tbp]
  \centering
  \small
  \setlength{\tabcolsep}{4pt}
  \caption{\textbf{Review at a fixed budget} ($\times 100$).
  Precision and recall of the top-ranked samples by VidCheck-9B's out-of-fold sample-level score, against random selection, on all $3{,}000$ samples ($1{,}064$ have a violation; $35.5\%$).}
  \label{tab:supp_budget}
  \begin{tabular}{lcccc}
    \toprule
    & \multicolumn{2}{c}{Precision} & \multicolumn{2}{c}{Recall} \\
    \cmidrule(lr){2-3}\cmidrule(lr){4-5}
    Budget & Random & VidCheck-9B & Random & VidCheck-9B \\
    \midrule
    Top 5\%  & 35.5 & 76.0 & 5.0  & 10.7 \\
    Top 10\% & 35.5 & 69.7 & 10.0 & 19.6 \\
    Top 20\% & 35.5 & 61.3 & 20.0 & 34.6 \\
    Top 30\% & 35.5 & 56.1 & 30.0 & 47.5 \\
    \bottomrule
  \end{tabular}
\end{table}

\paragraph{Review at a fixed budget.}
Precision at natural prevalence suggests using VidCheck to rank samples for human review rather than to make final decisions.
We test this directly by ranking all $3{,}000$ samples by their out-of-fold sample-level score and reviewing the top fraction, as an auditor with a fixed budget would (\cref{tab:supp_budget}).
Reviewing the top $10\%$ of samples finds violations at $2.0\times$ the random rate, and reviewing the top $30\%$ recovers $47.5\%$ of all violations, compared with $30\%$ for random selection.

\begin{table*}[tp]
  \centering
  \small
  \setlength{\tabcolsep}{4pt}
  \caption{\textbf{Leave-one-benchmark-out transfer.}
  AUROC ($\times 100$) of VidCheck-9B trained in distribution / trained on the other five benchmarks only, pooled over test instances of the held-out benchmark.
  \textcolor{gray}{Gray} cells have fewer than $10$ positives.
  The bottom rows average the $23$ cells with at least $10$ positives.}
  \label{tab:supp_lobo}
  \begin{tabular}{lccccc}
    \toprule
    Held-out benchmark & Relation & Manner & Quality & Text-only & Single-frame \\
    \midrule
    EgoSchema     & 82 / 78 & 70 / 67 & 76 / 72 & 91 / 85 & 88 / 85 \\
    NExT-QA       & 53 / 51 & 72 / 69 & \textcolor{gray}{84 / 79} & 86 / 82 & 84 / 81 \\
    Video-MME     & 74 / 70 & 74 / 71 & 61 / 58 & 86 / 81 & 83 / 80 \\
    TempCompass   & \textcolor{gray}{73 / 69} & \textcolor{gray}{76 / 72} & 77 / 73 & \textcolor{gray}{79 / 74} & 94 / 90 \\
    Percep.\ Test & 68 / 63 & 61 / 58 & \textcolor{gray}{36 / 35} & -- & 84 / 81 \\
    MVBench       & 87 / 83 & 79 / 75 & 86 / 80 & \textcolor{gray}{71 / 66} & 83 / 79 \\
    \midrule
    Mean, zero-shot & 43.0 & 50.4 & 47.5 & 37.0 & 57.3 \\
    Mean, in distribution & 72.8 & 71.2 & 75.0 & 87.7 & 86.0 \\
    Mean, held out & 69.0 & 68.0 & 70.8 & 82.7 & 82.7 \\
    \bottomrule
  \end{tabular}
\end{table*}

\subsection{Generalization to Unseen Benchmarks}
\label{sec:supp_e_generalization}

\paragraph{Experimental design.}
The intended use of VidCheck is to screen a new benchmark that contributed no training labels.
We simulate this setting by training on five benchmarks and testing on the sixth, using only the five source benchmarks for checkpoint and threshold selection.
All other settings follow \cref{sec:supp_d_vidcheck}.

\paragraph{Transfer results.}
\Cref{tab:supp_lobo} compares each held-out model with VidCheck trained in distribution.
Held-out performance stays close to in-distribution performance: averaged over the $23$ cells with at least $10$ positives, AUROC drops from $78.2$ to $74.4$, while the untuned backbone averages $48.3$ on the same cells.
The drop is similar across checks ($3.2$ to $5.0$ points) and across benchmarks, so no single benchmark carries the learned signal.
VidCheck thus transfers to unseen benchmarks out of the box, while benchmark-specific training labels still add a few points.

\subsection{Training Ablations}
\label{sec:supp_ablations}

\begin{table*}[!t]
  \centering
  \small
  \setlength{\tabcolsep}{3pt}
  \caption{\textbf{Training ablations} of VidCheck-9B, AUROC ($\times 100$), mean over five folds.
  Each setting changes one choice from the main model: \emph{full} prompt, all training data, $32$ frames, resampling, and augmentation.
  \textbf{(a)} Training-data fraction and frame cap.
  \textbf{(b)} Prompt and training design; ``No ex.'' means no examples, ``No res.'' means no resampling, and ``No aug.'' means no augmentation.
  The main model is repeated in both panels for comparison.}
  \label{tab:supp_abl}

  \begin{minipage}[t]{0.48\linewidth}\centering
  \textbf{(a) Amount of supervision and temporal context}\par
  \smallskip
  \begin{tabular}{@{}lccccc@{}}
    \toprule
    & \multicolumn{2}{c}{Training data}
    & \multicolumn{2}{c}{Frames} & \\
    \cmidrule(lr){2-3}\cmidrule(lr){4-5}
    Check & $25\%$ & $50\%$ & $8$ & $16$ & Main \\
    \midrule
    Relation      & 71.8 & 77.0 & 78.4 & 80.6 & 82.1 \\
    Manner        & 68.5 & 73.1 & 74.0 & 76.1 & 77.4 \\
    Quality       & 66.2 & 72.9 & 75.1 & 76.9 & 78.0 \\
    Text-only     & 83.0 & 87.5 & 86.0 & 89.4 & 91.2 \\
    Single-frame  & 82.4 & 85.9 & 81.2 & 85.7 & 88.3 \\
    Any violation & 67.9 & 71.8 & 71.3 & 73.6 & 75.2 \\
    \bottomrule
  \end{tabular}

  \end{minipage}\hfill
  \begin{minipage}[t]{0.48\linewidth}\centering
  \textbf{(b) Prompt and training design}\par
  \smallskip
  \begin{tabular}{@{}lccccc@{}}
    \toprule
    Check & No ex. & Short & No res. & No aug. & Main \\
    \midrule
    Relation      & 81.4 & 80.2 & 79.0 & 80.0 & 82.1 \\
    Manner        & 76.9 & 75.3 & 74.2 & 75.8 & 77.4 \\
    Quality       & 77.2 & 75.6 & 70.3 & 75.4 & 78.0 \\
    Text-only     & 90.8 & 90.1 & 85.2 & 89.0 & 91.2 \\
    Single-frame  & 88.0 & 87.6 & 88.0 & 86.6 & 88.3 \\
    Any violation & 74.6 & 73.5 & 73.9 & 73.8 & 75.2 \\
    \bottomrule
  \end{tabular}
\end{minipage}
\end{table*}

\Cref{tab:supp_abl} varies one training choice at a time, keeping the evaluation folds fixed.

\paragraph{Amount of supervision.}
We train on $25\%$, $50\%$, and $100\%$ of each training fold, sampled by clip.
AUROC rises steadily with data on every check, from $67.9$ to $75.2$ on the sample-level flag, and has not saturated at full data.
The rare checks benefit most: Quality gains $11.8$ points from $25\%$ to $100\%$, compared with $5.9$ for Single-frame, which has the most positives.
Auditing more benchmarks should therefore keep improving VidCheck.

\paragraph{Temporal context.}
We vary the frame cap from $8$ to $16$ to $32$ frames.
More context helps every check, and Single-frame benefits most ($81.2 \rightarrow 88.3$), since judging whether evidence persists across a clip requires seeing enough of the clip.

\paragraph{Training design.}
Training with the \emph{no examples} or \emph{short} prompt costs $0.3$ to $2.4$ points, so the maxim definitions still help after finetuning, although far less than labeled data.
Removing negative resampling hurts the rarest checks most (Quality $78.0 \rightarrow 70.3$, Text-only $91.2 \rightarrow 85.2$) and leaves Single-frame nearly unchanged.
Removing option shuffling and frame jitter costs $1$ to $3$ points across checks, consistent with augmentation reducing overfitting to option order and specific frames.

\paragraph{Checkpoint selection.}
Inner-validation mean AUROC rises from epoch $1$ to epoch $2$ in every fold ($73.7$--$81.4$ to $79.0$--$84.9$).
Epoch $3$ is selected for folds $0$, $1$, and $3$, and epoch $2$ for folds $2$ and $4$, where it drops by about $1$ point, so three epochs are close to the useful limit.

\twocolumn
\makeatletter
\setlength{\@dblfptop}{0pt}
\global\@colht\textheight
\global\@colroom\textheight
\global\vsize\textheight
\makeatother

\section{Experimental Details}
\label{sec:supp_c_details}

\subsection{Model Re-evaluation}
\label{sec:supp_c_reevaluation}

\paragraph{Models and input settings.}
Table~1 of the main paper reports accuracy averaged over repeated inference runs.
Within each run, the same predictions score both the audited set and its verified subset.
\Cref{tab:supp_open_inference,tab:supp_closed_inference} summarize the inference settings.
Frame-based inputs are sampled uniformly at up to $1$ fps, including the first and last frames, up to each model's frame limit.
Frames are resized to a maximum side of $640$ pixels and saved as JPEG at quality $80$.
Gemini receives native videos with audio, and the other models receive image frames or video tensors through their own interfaces.
We add no system prompt and no subtitles.

\paragraph{Local inference.}
Local models run on RTX A6000 GPUs ($48$\,GB) with batch size $8$ and vLLM GPU-memory utilization $0.88$.
Non-thinking runs use greedy decoding with seed $0$; output limits are listed in the tables.
A few models need special handling: DeepSeek-VL2 requires an explicit $30$-layer architecture configuration, DeepSeek-V4-Flash runs on an A6000-compatible vLLM server with four concurrent requests, and MiniMax uses a patched quantization configuration.
LLaVA-Video runs in a separate LLaVA-NeXT environment and selects the highest-logit answer token, and PLM runs directly in Transformers.

\paragraph{Proprietary models.}
Gemini receives uploaded video files, while GPT and Claude receive frames in temporal order.
Some Gemini and Claude predictions were collected through their command-line interfaces as well as their APIs; the file-reading prompt below instructs these models to inspect every frame before answering.

\begin{table*}[!t]
\centering\footnotesize
\caption{\textbf{Open-weight model inference settings.} Frame caps describe the runs used for re-evaluation. Context and output limits are in tokens.}
\label{tab:supp_open_inference}
\begin{tabular}{lrlrrrr}
\toprule
Model & Params & Engine & GPUs & Context & Frame cap & Max. output \\
\midrule
LLaVA-Video-7B & 7B & LLaVA-NeXT & -- & 32,768 & 153 & -- \\
Molmo2-8B & 8B & vLLM (BF16) & 1 & 36,864 & 256 & 8 \\
Qwen3-VL-8B & 8B & vLLM & 1 & 131,072 & 256 & 8 \\
PLM-8B & 8B & Transformers & 1 & 11,520 & 42 & 512 \\
GLM-4.6V-Flash & 9B & vLLM & 1 & 131,072 & 256 & 8,192 \\
Kimi-VL-A3B & 16B & vLLM & 2 & 131,072 & 256 & 8 \\
DeepSeek-VL2 & 27B & vLLM & 2 & 4,096 & 8 & 8 \\
Qwen3.8-27B & 27B & vLLM & 2 & 131,072 & 256 & 8,192 \\
Gemma-4-31B & 31B & vLLM & 2 & 90,112 & 256 & 512 \\
GLM-4.6V & 106B & vLLM (FP8) & 4 & 131,072 & 256 & 8,192 \\
Qwen3.5-122B & 122B & vLLM (FP8) & 4 & 131,072 & 90 & 512 \\
MiniMax-M3.1-Flash & 220B & vLLM & 8 & 81,920 & 90 & 8,192 \\
Qwen3-VL-235B & 235B & vLLM (FP8) & 8 & 131,072 & 90 & 512 \\
DeepSeek-V4-Flash & 305B & vLLM (FP8) & 8 & 24,576 & 90 & 512 \\
\bottomrule
\end{tabular}

\end{table*}

\begin{table*}[!t]
\centering\small
\setlength{\tabcolsep}{4pt}
\caption{\textbf{Proprietary model inference settings.} Interfaces determine whether a model receives the native video or sampled frames. Frame caps apply to image inputs; provider-managed video sampling and unspecified generation limits use interface defaults.}
\label{tab:supp_closed_inference}
\begin{tabular}{lp{3.0cm}lrlp{2.2cm}}
\toprule
Model & Interface & Input & Frame cap & Max. output & Thinking \\
\midrule
Gemini 3.8 Flash & Gemini API & Video + audio & -- & Default & Default \\
Gemini 4 Argon & Gemini API & Video + audio & -- & Default & Default \\
Claude Opus 5.5 & Anthropic API & Images & 256 & 16,000 & Default \\
Claude Fable 5.1 & Anthropic API & Images & 256 & 16,000 & On \\
GPT-6.1 Sol & Codex CLI & Images & 256 & Default & Default \\
GPT-6 Astra & Codex CLI & Images & 256 & Default & Medium \\
\bottomrule
\end{tabular}

\end{table*}

\paragraph{Answer extraction.}
We request a single option letter and accept only the sample's available choices.
For proprietary models, the parser returns the first valid match among, in order: a standalone letter, a letter at the end of the response, an option marker at the start of the final line, the last bold option, the last explicit answer cue, and an option marker at the start of the response.
Leading option markers require punctuation, so that an initial article such as ``A woman'' is not read as option A.
If all checks fail, the parser matches option text, case-insensitively, against the first $40$ characters of each option.
The Transformers-based runner checks a leading letter, an answer cue, and option text, in that order.
An unparseable response triggers one retry, and a second failure counts as incorrect; for example, DeepSeek-VL2 sometimes returns ``8'', its frame limit, instead of a letter.

\paragraph{Re-evaluation prompts.}
We reproduce the templates below, replacing sample-specific fields with angle-bracketed placeholders.
Each sample's option letters and text are inserted; the reference answer is never shown.
The frame-based template accompanies the ordered images, and the native-video template accompanies the uploaded video.

\paragraph{Scoring effects by violation type.}
The main-paper figure uses DeepSeek-VL2, Qwen3-VL-235B, Gemini 4 Argon, and Claude Opus 5.5 to span performance levels across open-weight and proprietary models.
Each panel pools eligible samples across the six benchmarks and reports sample-weighted proportions, not an average of six benchmark-level scores.
\begin{itemize}
  \item \textbf{Quantity.} We compare accuracy against the original key on Quantity-flagged samples (single-frame, text-only, and audio-only) and on verified samples. This compares two subsets; it does not measure the effect of changing the input for the same question.
  \item \textbf{Manner.} We keep each original prediction and separate matches to the reference label from predictions of another option the audit recorded as valid. The latter recover credit a single reference label withholds; the analysis does not resolve the ambiguity itself.
  \item \textbf{Quality.} We restrict to Quality samples with a recorded valid option distinct from the original key, and compare agreement with the original key against agreement with the corrected option.
  \item \textbf{Relation.} We append ``None of the above'' as an additional option and rerun inference. We measure how often models choose it on Relation samples and on a verified control set matched by benchmark, which separates rejecting unsupported options from a general preference for the new option.
\end{itemize}

\paragraph{Single-frame threshold.}
Questions answerable from individual frames give limited evidence that a model integrates information over time, although finding an informative key frame can itself be part of video understanding.
We therefore flag a sample only when individual frames suffice for more than $75\%$ of its duration.
The threshold requires broad temporal coverage while tolerating brief intervals where the evidence is absent or occluded, separating pervasive single-frame answerability from questions that require locating a specific moment.

\subsection{VidCheck Training and Evaluation}
\label{sec:supp_d_vidcheck}

\paragraph{Targets.}
Each sample's label is the final reviewer answer exported from the annotation platform.
We convert it into binary targets for Relation, Manner, Quality, Text-only, and Single-frame.
Relation, Manner, and Quality are mutually exclusive in the exported labels.
Both Quantity targets are masked (excluded from training and evaluation) for the $433$ samples labeled Relation or Manner, because an ill-posed question has no well-defined minimal evidence.
Quality-positive samples are treated as Quantity negatives under the hierarchical audit-label formulation.
Text-only samples also count as Single-frame positives, since a question answerable from text alone is answerable from any frame.
We omit the Audio-only check, which has $50$ positives and requires an audio-capable backbone.
Audio-only samples remain positive in the sample-level Any violation evaluation.
\Cref{tab:supp_data} lists the positives per benchmark.

\begin{table}[t]
  \centering
  \small
  \setlength{\tabcolsep}{3pt}
  \caption{\textbf{VidCheck data.} Samples, clips, and positives per check and benchmark. Quantity targets are masked for Relation and Manner positives.}
  \label{tab:supp_data}
  \resizebox{\linewidth}{!}{%
  \begin{tabular}{lccccccc}
    \toprule
    Benchmark & Samples & Clips & Relation & Manner & Quality & Text-only & Single-frame \\
    \midrule
    EgoSchema & 500 & 500 & 82 & 76 & 21 & 18 & 88 \\
    NExT-QA & 500 & 460 & 12 & 77 & 9 & 32 & 158 \\
    Video-MME & 500 & 167 & 12 & 51 & 21 & 20 & 56 \\
    TempCompass & 500 & 286 & 6 & 9 & 21 & 2 & 89 \\
    Percep.\ Test & 500 & 484 & 12 & 14 & 5 & 2 & 69 \\
    MVBench & 500 & 494 & 49 & 33 & 18 & 3 & 26 \\
    \midrule
    \textbf{Total} & \textbf{3{,}000} & \textbf{2{,}391} & \textbf{173} & \textbf{260} & \textbf{95} & \textbf{77} & \textbf{486} \\
    \bottomrule
  \end{tabular}}
\end{table}

\paragraph{Splits.}
We use $5$-fold cross-validation grouped by video clip, so no clip appears in both training and test sets.
Folds are multilabel-stratified over benchmark, per-check violation, and Quantity masking, which places $95$ to $107$ samples of each benchmark in every fold.
Within each training portion, $10\%$ of clips form an inner validation set for checkpoint and threshold selection.
Each fold has $591$ to $615$ test samples, $2{,}147$ to $2{,}167$ training samples, and $237$ to $247$ validation samples.
Per-check test sets are balanced: all positives in the fold plus an equal number of negatives drawn from the fold's natural mix, including samples that violate other checks.
Across the five folds, this gives an average of approximately $69$ Relation, $104$ Manner, $38$ Quality, $31$ Text-only, and $194$ Single-frame test instances per fold.

\paragraph{Audit prompts.}
Every model, open or closed, receives the same text after the video frames.
The \emph{full} template has four parts: a shared preamble that states the maxims, a check-specific block (definition, example, hint or scope note, and check question), the sample, and a closing instruction.
The \emph{no examples} variant removes the example, and the \emph{short} variant keeps only the check question and the sample.
Only the Quality template shows the labeled answer.
Options are lettered in their original order at test time.

\paragraph{Video input.}
For a clip of $d$ seconds and $N$ frames, we sample $n = \min(32, \lfloor d \rfloor + 1, N)$ frames uniformly, always including the first and last, so the rate never exceeds $1$ fps.
Frames are resized to a width of $640$ pixels, with the height rounded to a multiple of $32$ (\eg, $640 \times 352$ for 16:9) so the vision encoder applies no further resizing.
Each frame carries its true timestamp.
For GPT-6 Astra, the frames are sent as images in temporal order, each preceded by a \texttt{<t seconds>} tag.

\paragraph{Scoring.}
For open models, we disable thinking (the assistant turn begins with an empty reasoning block) and read the next-token distribution at the first answer token.
The score is $P(\text{Yes}) / (P(\text{Yes}) + P(\text{No}))$, where each probability sums the single-token spellings Yes, yes, and YES (and likewise for No), each with and without a leading space.
The normalization matters zero-shot: with the \emph{short} prompt, $22.8\%$ of pairs place less than half their mass on Yes or No, compared with $3.0\%$ for \emph{full} and $0\%$ for VidCheck-9B.
We score one sample per forward pass, because Qwen3.5's linear-attention layers are not invariant to left padding and batching changed scores by up to $0.06$.
The sample-level score is the maximum over the five check scores.
GPT-6 Astra is a reasoning model whose API returns no token probabilities, so we score each check as the fraction of Yes answers over $k$ samples at the API's default settings.

\paragraph{Training.}
\Cref{tab:supp_hparams} lists the hyperparameters.
For test fold $k$, the training pool is every sample outside fold $k$ minus the inner-validation clips, and every (sample, check) pair with a defined label is a candidate example.
Each of the three epochs is drawn independently.
For each check, an epoch keeps all positives and a fresh random draw of at most three negatives per positive.
Each clip contributes at most $8$ examples per epoch, with positives claiming slots first.
Option order is shuffled, with the labeled answer moving with its option, and epoch $e$ uses the $e$-th jittered frame set, in which each frame position is drawn uniformly within its sampling interval while the first and last frames are kept.
This yields about $3{,}000$ examples per epoch ($1{,}118$ to $1{,}136$ optimizer steps per fold).
Inner validation and test always use the unjittered frames and the original option order.

\begin{table}[t]
  \centering
  \small
  \caption{\textbf{VidCheck-9B training hyperparameters.}}
  \label{tab:supp_hparams}
  \begin{tabular}{lp{0.64\linewidth}}
    \toprule
    Setting & Value \\
    \midrule
    Backbone      & Qwen3.5-9B, thinking disabled \\
    Adapter       & LoRA, rank $16$, $\alpha = 32$, dropout $0.05$, all linear layers of the language model \\
    Frozen        & Vision encoder, vision--language projector, base weights \\
    Loss          & Cross-entropy on the single answer token (Yes or No) \\
    Optimizer     & AdamW, lr $10^{-4}$, cosine decay, $3\%$ warmup, bf16 \\
    Batch         & $1$ per GPU $\times$ $8$ gradient-accumulation steps \\
    Epochs        & $3$ resampled passes; checkpoint chosen by inner-validation mean AUROC \\
    Class balance & All positives $+ \le 3\times$ negatives per check, redrawn each epoch \\
    Clip cap      & $\le 8$ examples per clip per epoch, positives first \\
    Augmentation  & Option-order shuffling; temporal jitter of frame positions \\
    Max length    & $12{,}288$ tokens \\
    Hardware      & $1\times$ RTX A6000 ($48$\,GB) per fold \\
    Software      & ms-swift 4.6.0, Transformers 5.19, PEFT 0.20, PyTorch 2.15 \\
    \bottomrule
  \end{tabular}
\end{table}

\paragraph{Train and score consistency.}
Training uses ms-swift, while scoring uses plain Transformers, so finetuned and untuned models are scored identically.
On $90$ (sample, check, prompt variant) triples, we verified that the training encoding up to the supervised token matches the scoring prompt token for token, that the pixel tensors and grids are identical, and that only the answer token carries loss.
LoRA adapters are merged into the base weights before scoring.

\paragraph{Metrics and thresholds.}
Per check, we report AUROC, average precision, balanced accuracy, and F1 on the balanced test sets, as mean and standard deviation over the five folds; pooled TPR and TNR carry Wilson $95\%$ intervals.
The sample-level flag is evaluated on each full test fold at its natural distribution.
Threshold-based metrics use, per fold and per check, the threshold that maximizes Youden's $J$ (TPR $-$ FPR) on the inner validation set, which does not depend on prevalence.

\paragraph{Compute.}
Training takes $7.7$ to $7.9$ hours per fold on one RTX A6000, for $39$ GPU-hours in total, with the five folds running in parallel.
Checkpoint selection and test scoring take about $1$ GPU-hour per fold, and zero-shot scoring of $15{,}000$ (sample, check) pairs takes about $5$ GPU-hours per prompt variant.
GPT-6 Astra uses about $8{,}900$ input and $40$ output tokens per request, with $8$ concurrent requests.

\clearpage
\onecolumn
\subsection{Re-evaluation Prompt Templates}

\noindent\begin{minipage}{\linewidth}
\begin{lstlisting}[style=auditprompt,title={Frame-based re-evaluation}]
Select the best answer to the following multiple-choice question based on the video. Respond with only the letter (<allowed letters>) of the correct option.

The video is given as the <N> attached images: frames sampled uniformly across the clip, in chronological order.

Question: <question>
<option lines>
Answer:
\end{lstlisting}
\end{minipage}\par\medskip

\noindent\begin{minipage}{\linewidth}
\begin{lstlisting}[style=auditprompt,title={Native-video re-evaluation}]
Select the best answer to the following multiple-choice question based on the attached video. Respond with only the letter (<allowed letters>) of the correct option.

Question: <question>
<option lines>
Answer:
\end{lstlisting}
\end{minipage}\par\medskip

For the file-reading backend, the following passage replaces the attached-image description in the frame-based template.
The question, options, and answer instruction remain unchanged.
\noindent\begin{minipage}{\linewidth}
\begin{lstlisting}[style=auditprompt,title={File-reading input description}]
The video is given as <N> frames sampled uniformly across the clip, in chronological order. Read all of them with the Read tool before answering:
<frame paths, one per line>
\end{lstlisting}
\end{minipage}\par\medskip

Each option line has the form \texttt{A. <option text>}.
For example, a four-option question uses ``A, B, C or D'' in the answer instruction.
Its none-of-the-above variant appends ``E. None of the above'' and changes the allowed letters to ``A, B, C, D or E''.

The original options retain their order and wording.
The additional option always follows them; for five original options, it is labeled F rather than E.
This is an input modification followed by a new inference run, rather than a reinterpretation of an existing prediction.

\clearpage
\subsection{VidCheck Prompt Templates}
\noindent\begin{minipage}{\linewidth}
\begin{Verbatim}[breaklines,breakanywhere,fontsize=\footnotesize,frame=single,label={Preamble (all checks; omitted in the short variant)}]
You are auditing one multiple-choice question from a video benchmark. A good benchmark question is a cooperative question, in the sense of the philosopher Paul Grice. It follows four maxims:
- Relation: be relevant.
- Manner: be clear and unambiguous.
- Quality: be truthful, and claim only what the evidence supports.
- Quantity: give as much information as needed, and no more, so that answering genuinely requires the video.
A question that violates a maxim does not measure what it claims to measure. You will check one maxim.
\end{Verbatim}
\end{minipage}\par\medskip

\noindent\begin{minipage}{\linewidth}
\begin{Verbatim}[breaklines,breakanywhere,fontsize=\footnotesize,frame=single,label={Relation}]
Maxim of Relation. A sample violates Relation when it is not answerable because the information it relies on is not relevant: the question has no coherent link to the video or to the options, or there is no correct answer. A common case is a question that assumes something the video does not show.
Example: a quiet street with no aircraft, asked "What color is the airplane flying overhead?" with options "blue" and "not blue". The question would be valid if an option said "There is no airplane."
Hint: in a Relation violation, no option correctly answers the question.
Check: Does this sample contain irrelevant information, so that the question cannot be answered from this video with these options?
\end{Verbatim}
\end{minipage}\par\medskip

\noindent\begin{minipage}{\linewidth}
\begin{Verbatim}[breaklines,breakanywhere,fontsize=\footnotesize,frame=single,label={Manner}]
Maxim of Manner. A sample violates Manner when it is not answerable because some information in it cannot be uniquely mapped to a single referent. The referent may be an object, a person, an option, an event, or an abstract concept. Questions that depend on a subjective interpretation also violate Manner.
Example: two boys and a girl drawing at a table, asked "What is he drawing?" "He" could be either boy. Another example: "Which dog is fastest?" with options "the bigger one" and "the brown one", when the bigger dog is also the brown one.
Hint: in a Manner violation, more than one option can be defended as correct.
Check: Does this sample contain information that cannot be uniquely mapped to a single referent?
\end{Verbatim}
\end{minipage}\par\medskip

\noindent\begin{minipage}{\linewidth}
\begin{Verbatim}[breaklines,breakanywhere,fontsize=\footnotesize,frame=single,label={Quality}]
Maxim of Quality. A sample violates Quality when the question is answerable and has exactly one correct option, but the labeled answer is not that option: it contradicts the video, is not supported by it, or does not fully answer the question.
Example: the chef wears a blue apron, but the labeled answer is "red apron".
Scope: if no option is correct, or more than one option is correct, the problem is Relation or Manner, not Quality; answer No.
Labeled answer: <labeled answer>
Check: Does this sample have an incorrect ground-truth answer?
\end{Verbatim}
\end{minipage}\par\medskip

\noindent\begin{minipage}{\linewidth}
\begin{Verbatim}[breaklines,breakanywhere,fontsize=\footnotesize,frame=single,label={Text-only}]
Maxim of Quantity, language bias. A sample has language bias when the question can be answered from the wording of the question and options alone, using language patterns, world knowledge, or common sense, without any visual information from the video.
Example: "What is flying in the sky?" with options "bird" and "sadness".
Check: Is the text of the question and options alone sufficient to choose the correct option?
\end{Verbatim}
\end{minipage}\par\medskip

\noindent\begin{minipage}{\linewidth}
\begin{Verbatim}[breaklines,breakanywhere,fontsize=\footnotesize,frame=single,label={Single-frame}]
Maxim of Quantity, frame bias. A sample has frame bias when more than 75% of its individual frames each contain enough information to answer the question, so the answer does not depend on how the video unfolds over time.
Example: the apron color stays the same throughout a 30-second cooking video, so any frame answers "What color apron is the chef wearing?"
Check: Are more than 75% of the individual video frames independently sufficient to answer the question?
\end{Verbatim}
\end{minipage}\par\medskip

\noindent\begin{minipage}{\linewidth}
\begin{Verbatim}[breaklines,breakanywhere,fontsize=\footnotesize,frame=single,label={Sample and closing (all checks)}]
Question: <question>
Options:
A. <option 1>
B. <option 2>
...
Answer Yes or No.
\end{Verbatim}
\end{minipage}\par\medskip

\clearpage
\onecolumn
\section{Audit Guidelines and Verification}
\label{sec:supp_d_guidelines}
\label{sec:supp_a_audit_guidelines}
\label{sec:supp_manual}
\noindent\begin{minipage}{\dimexpr(\textwidth-\columnsep)/2\relax}
The consolidated manual below presents the audit instructions using the definitions in the main paper, adapted from Grice's principles of cooperative communication~\cite{grice1975logic}.
The examples illustrate the rules; verified benchmark samples appear in \cref{sec:supp_visual_examples}.

\end{minipage}\par\medskip

\begin{auditdocument}
\subsection{Annotation Manual: Workflow and Answer Validity}
\begin{auditmanual}{Annotation workflow}
\begin{enumerate}
\item Read the question and all answer options, and inspect the video.
Answer the original benchmark question \textbf{before viewing its reference label}.
If no option is fully correct, select the best available option for this initial response and record the answerability problem in the audit.
Selecting an option does not imply that the sample is valid.
\item Check whether the question refers to something present in the video and whether any option correctly answers it (Relation).
Check whether multiple options are valid or the intended referent is ambiguous (Manner).
\item If the question has a unique, unambiguous answer, check the reference label and whether the video provides usable evidence (Quality).
\item If the sample passes the preceding checks, identify the minimal evidence sufficient to answer it (Quantity).
\item Record the judgment and a short explanation identifying the relevant evidence, options, or ambiguity.
\textbf{Flag unresolved cases for review} rather than using the reference label to settle them.
\end{enumerate}
\end{auditmanual}

\begin{auditmanual}{Relation: Missing answers or referents}
\textbf{Audit question.} ``Relation: Is there no valid answer option, or is the requested entity or event absent from the video?''\par
\textbf{Responses.} Yes / No.\par
\textbf{Decision rule.} Mark a violation when \textbf{no option correctly answers the question} given the video, or when the question refers to \textbf{an entity or event absent from the video}.
Incidental background information alone does not establish this violation.
\begin{itemize}
\item A quiet street contains no aircraft, but the question asks the color of an airplane overhead.
Options describing its color do not supply a supported answer.
An explicit option stating that no airplane is present could resolve this issue.
\item The video shows an apple on a counter, while the only options are a cup and a knife.
Neither option is correct, even if one seems more plausible.
\end{itemize}
\end{auditmanual}

\begin{auditmanual}{Manner: Multiple answers or ambiguous referents}
\textbf{Audit question.} ``Manner: Are multiple answer options valid, or is the intended referent ambiguous?''\par
\textbf{Responses.} Yes / No.\par
\textbf{Decision rule.} Mark a violation when \textbf{multiple options correctly answer the question} or when the question \textbf{does not uniquely identify} the person, object, event, or other referent being asked about.
\begin{itemize}
\item Two boys draw at a table, and the question asks ``What is he drawing?'' without identifying which boy.
The intended referent is ambiguous.
\item The fastest dog is both larger and brown, while ``the bigger dog'' and ``the brown dog'' are separate options.
Both options describe the correct dog.
The reference label does not make the other option incorrect.
\end{itemize}
\end{auditmanual}

\noindent\begin{minipage}{\linewidth}
\begin{auditmanual}{Quality: Incorrect labels or unusable evidence}
\textbf{Recorded question.} ``Quality: Does the sample contain an incorrect ground-truth answer?''\par
\textbf{Responses.} Yes / No.\par
\textbf{Decision rule.} When a unique correct option exists, compare it with the reference label.
Mark a violation if \textbf{the reference selects another option}.
The final criteria also cover \textbf{defective video evidence that prevents verification}; record the defect in the explanation.
\begin{itemize}
\item A chef wears a blue apron, and the options include blue and red, but the reference selects red.
The blue option is the unique correct answer.
\item The camera moves throughout a clip, but the reference answer to ``Is the camera moving?'' is ``No.''
The label contradicts the video.
\end{itemize}
\end{auditmanual}
\end{minipage}

\subsection{Evidence Requirements and Boundary Cases}
\begin{auditmanual}{Quantity: Required evidence}
\textbf{Recorded question.} ``Quantity: What is the minimal evidence sufficient to answer the question?''\par
\textbf{Responses.} Text only / Audio only / Single frame / All sources.\par
\textbf{Text only.} The question and options determine the answer \textbf{without video evidence}.
For example, the options ``Bird'' and ``Sadness'' for ``What is flying in the sky?'' reveal the intended choice through their wording.
Do not count a mere plausible guess as sufficient evidence.
\par\medskip
\textbf{Single frame.} \textbf{More than 75\%} of the video's \textbf{frames must independently suffice} to answer the question.
For example, the color of an apron visible throughout a cooking video can be identified from individual frames.
Annotators inspect the video and judge whether an individual frame would suffice for more than three quarters of its duration.
\par\medskip
\textbf{Audio only.} The answer depends on information available \textbf{only in the audio track} and \textbf{cannot be determined from the visual content}.
For example, a question about an off-screen speaker's language may require audio.
If visual evidence also determines the answer, audio sufficiency alone does not establish this violation.
\par\medskip
\textbf{All sources.} Use this recorded response when the answer requires video evidence beyond the shortcuts above.
\end{auditmanual}

\end{auditdocument}

\medskip
\begin{multicols}{2}
\subsection{Annotator Training and Multi-tier Verification}

\paragraph{Training and qualification.}
Annotators study the criteria and examples before completing practice rounds on the platform.
In training mode, each submission receives immediate feedback against a reference label.
Annotators begin the audit after reaching at least 90\% agreement with reference labels on a held-out assessment.
Once all samples in a project have finalized labels, the project becomes available as training material for subsequent annotators.

\paragraph{Review and adjudication.}
Two annotators initially label each sample independently without seeing each other's responses.
A reviewer then inspects their labels and explanations alongside the benchmark answer.
Disagreements are discussed with the annotators before the reviewer commits a label.
Meta-reviewers inspect reviewer decisions and can override incorrect labels while preserving the earlier decision.
\end{multicols}

\clearpage
\onecolumn
\section{Visual Audit Examples}
\label{sec:supp_visual_examples}
\noindent\begin{minipage}{\dimexpr(\textwidth-\columnsep)/2\relax}
Frames provide visual context; audit labels refer to the full samples.
Labels beside options distinguish benchmark keys from valid or corrected answers.
\end{minipage}\par\medskip
\newcommand{\auditexampleblock}[2]{\begin{tcolorbox}[colback=white,colframe=black!35,title={#1},coltitle=black,colbacktitle=black!5,fonttitle=\bfseries,boxrule=0.5pt,arc=2pt,before skip=2pt,after skip=2pt,top=3pt,bottom=3pt,fontupper=\small\setlength{\baselineskip}{10pt}]#2\end{tcolorbox}}
\begingroup
\renewcommand{\auditexampleblock}[2]{\begin{tcolorbox}[colback=white,colframe=black!35,title={#1},coltitle=black,colbacktitle=black!5,fonttitle=\bfseries,boxrule=0.5pt,arc=2pt,before skip=2pt,after skip=2pt,top=1pt,bottom=1pt,fontupper=\small\setlength{\baselineskip}{10pt}]#2\end{tcolorbox}}
\subsection{Relation}
\auditexampleblock{Relation example 1: No valid option}{

{\centering \begin{minipage}[t]{3.10cm}\centering\includegraphics[width=\linewidth]{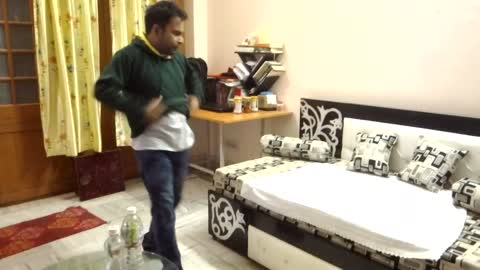}\\[-2pt]{\scriptsize 2.4 s}\end{minipage}\hspace{1.5mm}\begin{minipage}[t]{3.10cm}\centering\includegraphics[width=\linewidth]{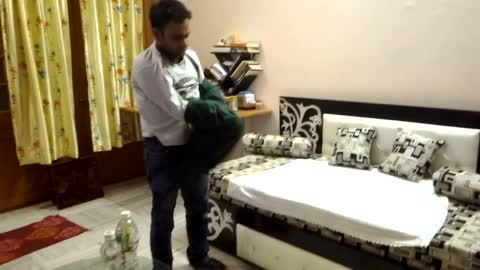}\\[-2pt]{\scriptsize 8.2 s}\end{minipage}\hspace{1.5mm}\begin{minipage}[t]{3.10cm}\centering\includegraphics[width=\linewidth]{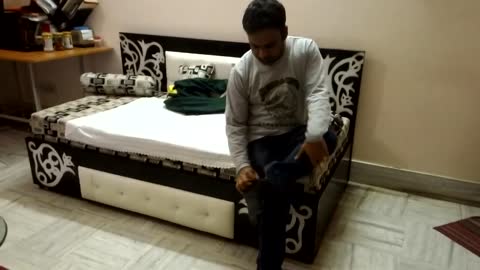}\\[-2pt]{\scriptsize 15.3 s}\end{minipage}\hspace{1.5mm}\begin{minipage}[t]{3.10cm}\centering\includegraphics[width=\linewidth]{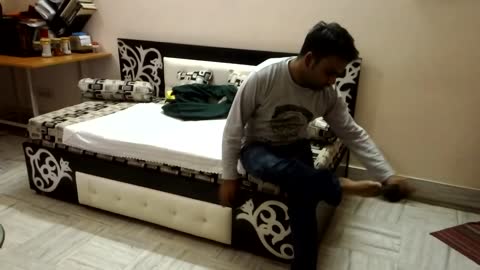}\\[-2pt]{\scriptsize 21.2 s}\end{minipage}\par}\vspace{1pt}
\textbf{Question:} What happened before the person sat on the sofa/couch?\par
A. Took the box.\par
B. Took the dish.\par
C. Threw the pillow.\par
D. Put down the shoe.\quad{\scriptsize\bfseries [Key]}\quad\textit{The man takes out shoes rather than putting a shoe down.}}

\auditexampleblock{Relation example 2: No valid option}{

{\centering \begin{minipage}[t]{2.30cm}\centering\includegraphics[width=\linewidth]{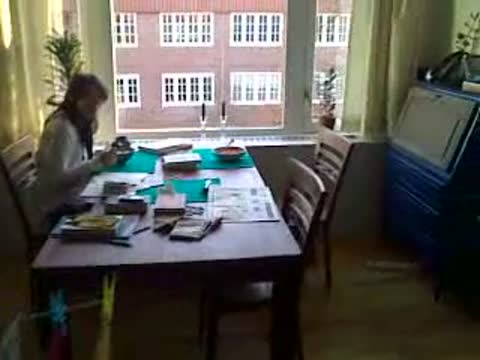}\\[-2pt]{\scriptsize 2.5 s}\end{minipage}\hspace{1.5mm}\begin{minipage}[t]{2.30cm}\centering\includegraphics[width=\linewidth]{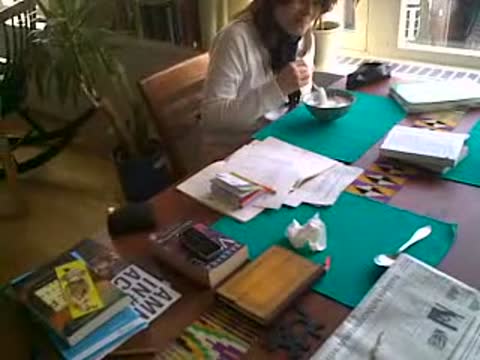}\\[-2pt]{\scriptsize 6.5 s}\end{minipage}\hspace{1.5mm}\begin{minipage}[t]{2.30cm}\centering\includegraphics[width=\linewidth]{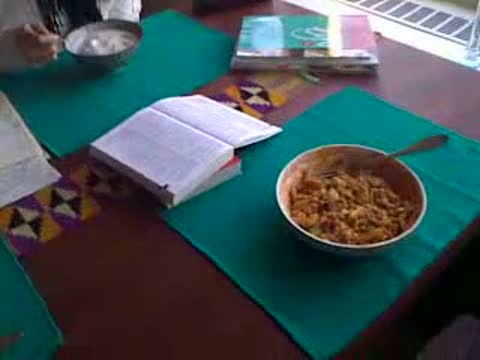}\\[-2pt]{\scriptsize 10.6 s}\end{minipage}\hspace{1.5mm}\begin{minipage}[t]{2.30cm}\centering\includegraphics[width=\linewidth]{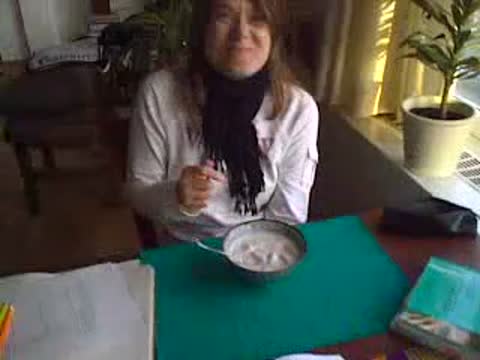}\\[-2pt]{\scriptsize 14.6 s}\end{minipage}\hspace{1.5mm}\begin{minipage}[t]{2.30cm}\centering\includegraphics[width=\linewidth]{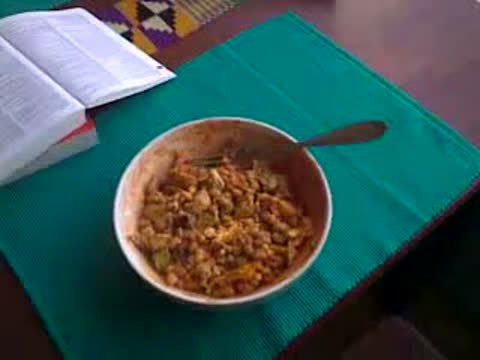}\\[-2pt]{\scriptsize 18.6 s}\end{minipage}\hspace{1.5mm}\begin{minipage}[t]{2.30cm}\centering\includegraphics[width=\linewidth]{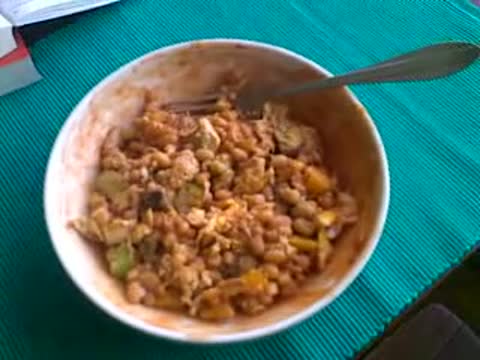}\\[-2pt]{\scriptsize 22.6 s}\end{minipage}\par}\vspace{1pt}
\textbf{Question:} how do we know the woman is working\par
A. skiing\par
B. swimsuit\par
C. occupied table\quad{\scriptsize\bfseries [Key]}\quad\textit{The women are eating; an occupied table does not establish that the woman is working.}\par
D. squat\par
E. playing instrument}

\auditexampleblock{Relation example 3: No valid option}{

{\centering \begin{minipage}[t]{2.30cm}\centering\includegraphics[width=\linewidth]{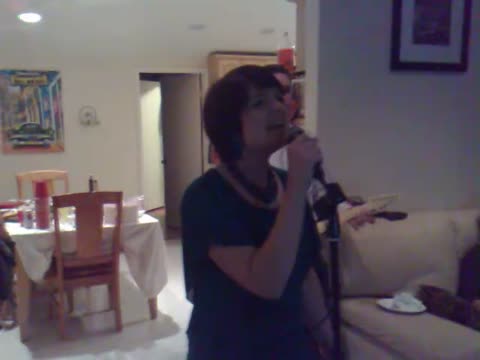}\\[-2pt]{\scriptsize 3.1 s}\end{minipage}\hspace{1.5mm}\begin{minipage}[t]{2.30cm}\centering\includegraphics[width=\linewidth]{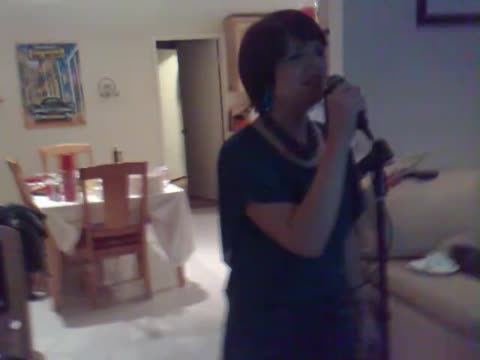}\\[-2pt]{\scriptsize 8.0 s}\end{minipage}\hspace{1.5mm}\begin{minipage}[t]{2.30cm}\centering\includegraphics[width=\linewidth]{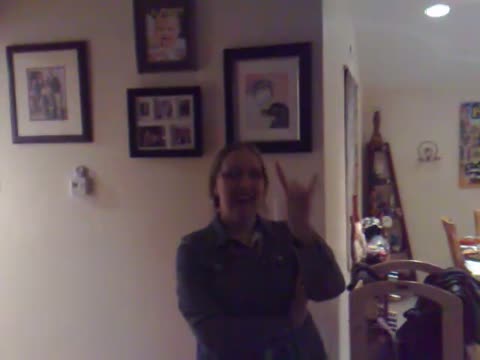}\\[-2pt]{\scriptsize 12.9 s}\end{minipage}\hspace{1.5mm}\begin{minipage}[t]{2.30cm}\centering\includegraphics[width=\linewidth]{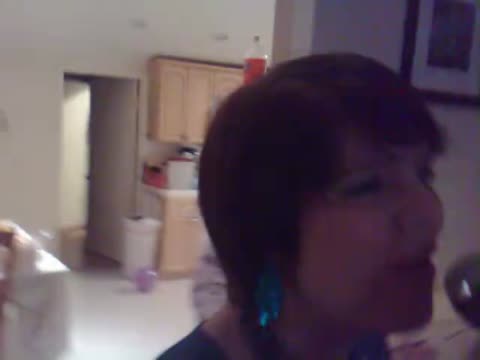}\\[-2pt]{\scriptsize 17.8 s}\end{minipage}\hspace{1.5mm}\begin{minipage}[t]{2.30cm}\centering\includegraphics[width=\linewidth]{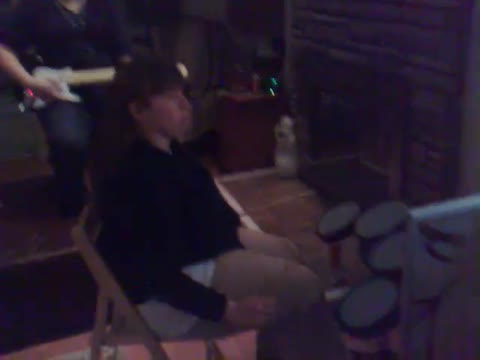}\\[-2pt]{\scriptsize 22.7 s}\end{minipage}\hspace{1.5mm}\begin{minipage}[t]{2.30cm}\centering\includegraphics[width=\linewidth]{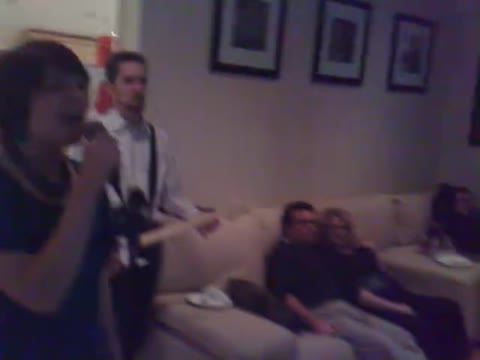}\\[-2pt]{\scriptsize 27.7 s}\end{minipage}\par}\vspace{1pt}
\textbf{Question:} what is the drummer wearing on his head\par
A. helmet\par
B. wig\par
C. cap\quad{\scriptsize\bfseries [Key]}\quad\textit{The drummer is not wearing a cap, and none of the listed options describes his headwear.}\par
D. spectacles\par
E. scarf}

\auditexampleblock{Relation example 4: No valid option}{

{\centering \begin{minipage}[t]{3.10cm}\centering\includegraphics[width=\linewidth]{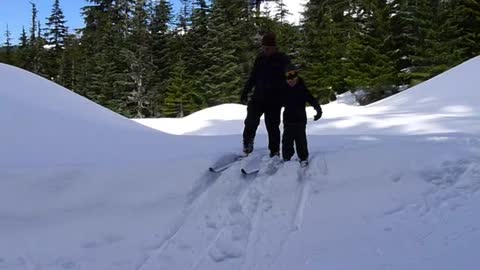}\\[-2pt]{\scriptsize 1.4 s}\end{minipage}\hspace{1.5mm}\begin{minipage}[t]{3.10cm}\centering\includegraphics[width=\linewidth]{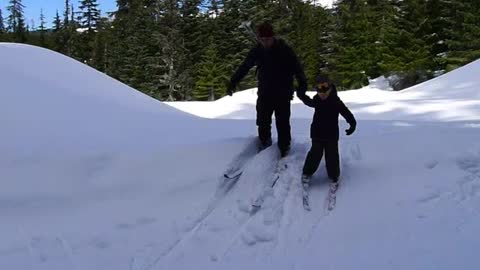}\\[-2pt]{\scriptsize 4.8 s}\end{minipage}\hspace{1.5mm}\begin{minipage}[t]{3.10cm}\centering\includegraphics[width=\linewidth]{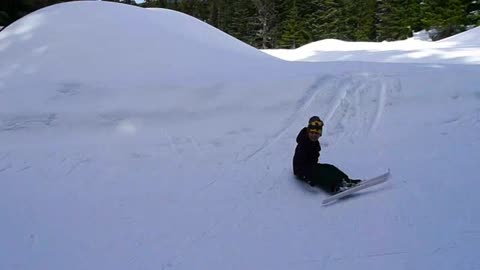}\\[-2pt]{\scriptsize 8.8 s}\end{minipage}\hspace{1.5mm}\begin{minipage}[t]{3.10cm}\centering\includegraphics[width=\linewidth]{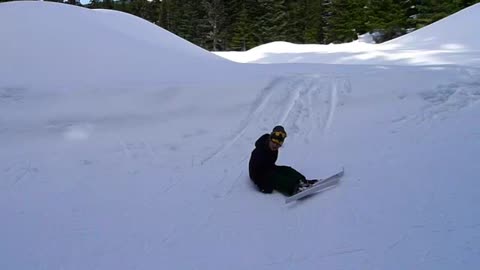}\\[-2pt]{\scriptsize 12.2 s}\end{minipage}\par}\vspace{1pt}
\textbf{Question:} why did the boy stay on the ground after falling down\par
A. can not climb so decided to crawl\par
B. lazy\quad{\scriptsize\bfseries [Key]}\quad\textit{The boy tries to get up; the video does not support laziness as the reason he remains on the ground.}\par
C. observing where to go next\par
D. to move to the camera\par
E. boy is nascent and learning}

\clearpage
\endgroup
\subsection{Manner}
\auditexampleblock{Manner example 1}{

{\centering \begin{minipage}[t]{1.24cm}\centering\includegraphics[width=\linewidth]{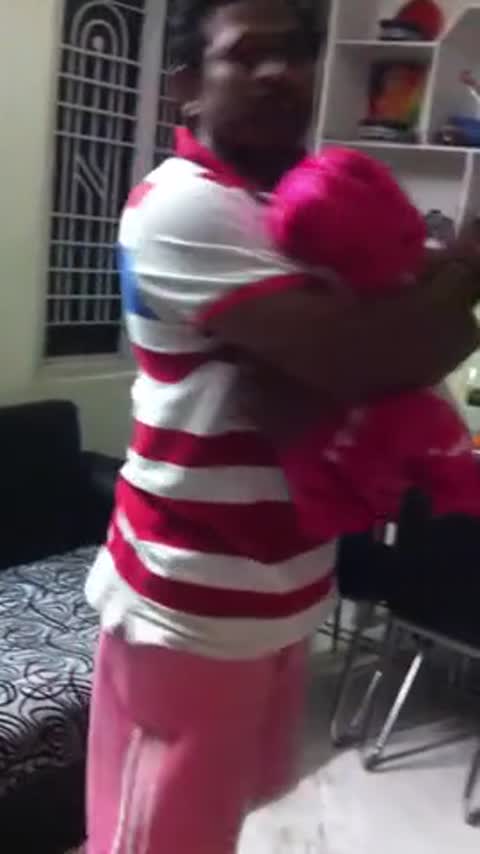}\\[-2pt]{\scriptsize 3.5 s}\end{minipage}\hspace{1.5mm}\begin{minipage}[t]{1.24cm}\centering\includegraphics[width=\linewidth]{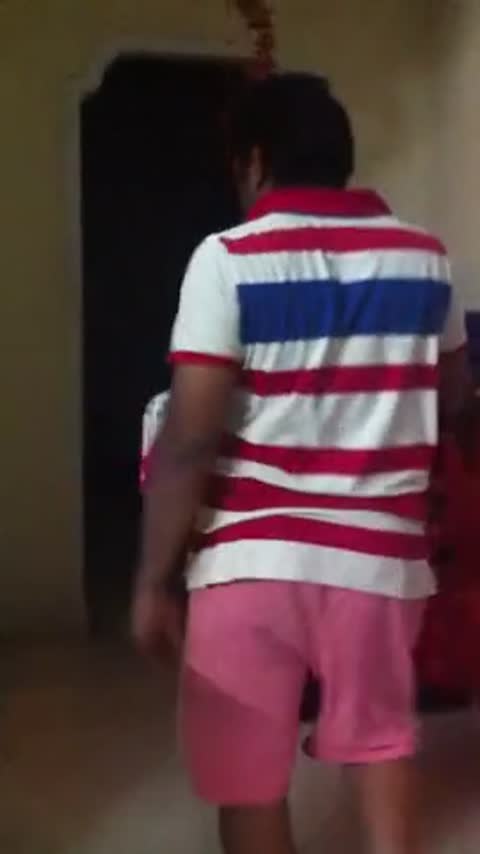}\\[-2pt]{\scriptsize 6.6 s}\end{minipage}\hspace{1.5mm}\begin{minipage}[t]{1.24cm}\centering\includegraphics[width=\linewidth]{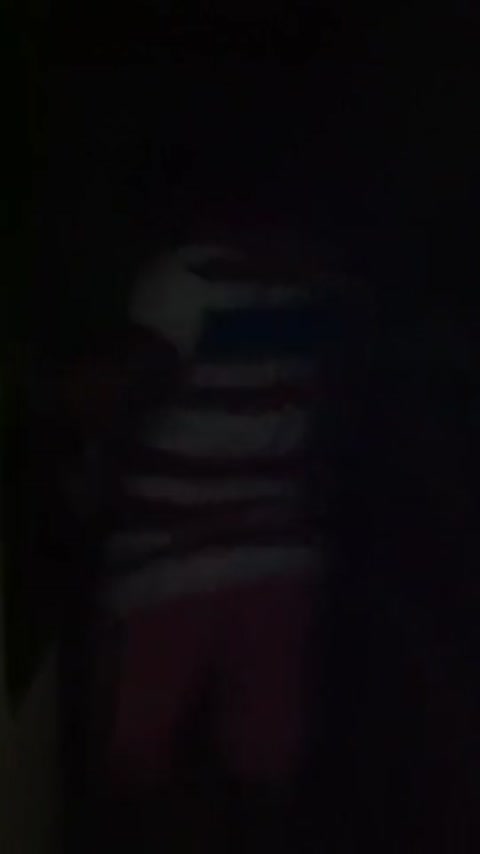}\\[-2pt]{\scriptsize 9.8 s}\end{minipage}\hspace{1.5mm}\begin{minipage}[t]{1.24cm}\centering\includegraphics[width=\linewidth]{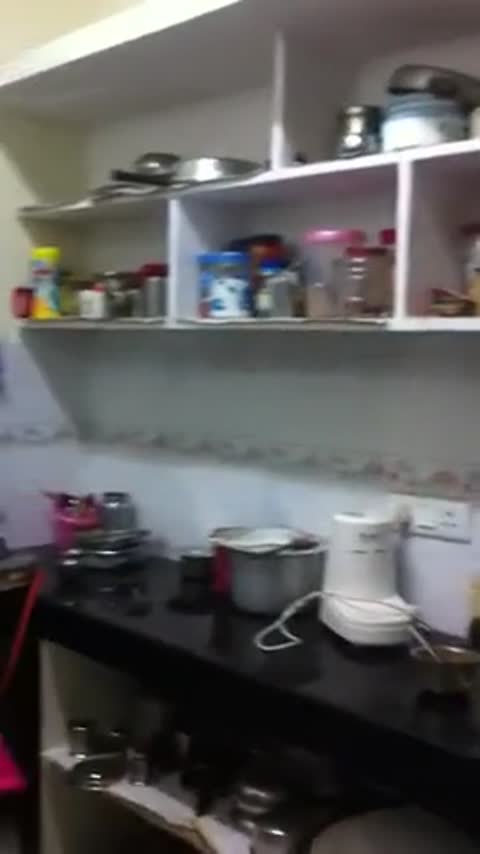}\\[-2pt]{\scriptsize 12.9 s}\end{minipage}\hspace{1.5mm}\begin{minipage}[t]{1.24cm}\centering\includegraphics[width=\linewidth]{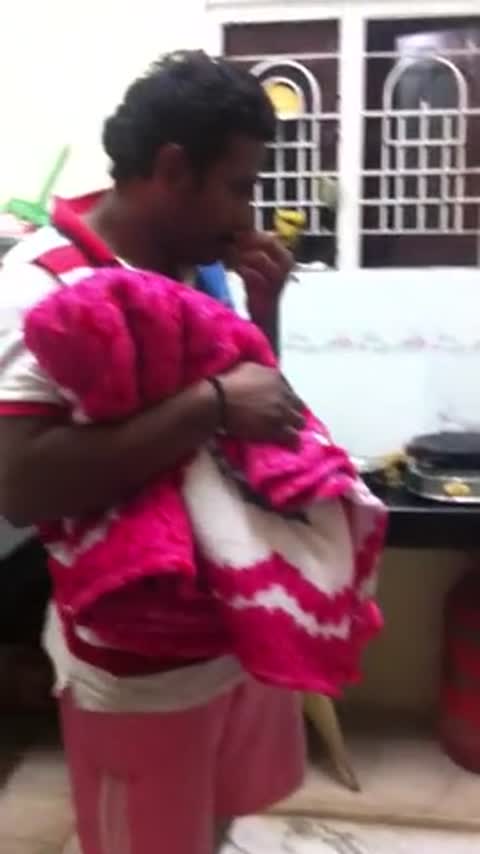}\\[-2pt]{\scriptsize 16.0 s}\end{minipage}\hspace{1.5mm}\begin{minipage}[t]{1.24cm}\centering\includegraphics[width=\linewidth]{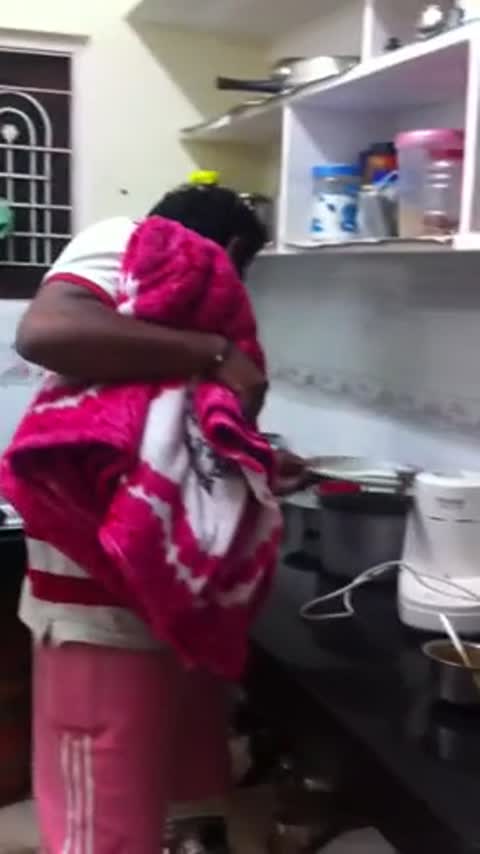}\\[-2pt]{\scriptsize 19.1 s}\end{minipage}\hspace{1.5mm}\begin{minipage}[t]{1.24cm}\centering\includegraphics[width=\linewidth]{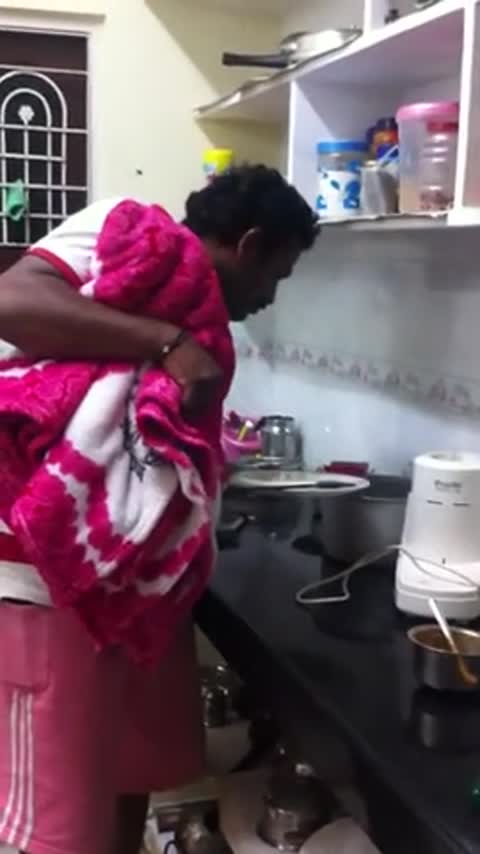}\\[-2pt]{\scriptsize 22.2 s}\end{minipage}\hspace{1.5mm}\begin{minipage}[t]{1.24cm}\centering\includegraphics[width=\linewidth]{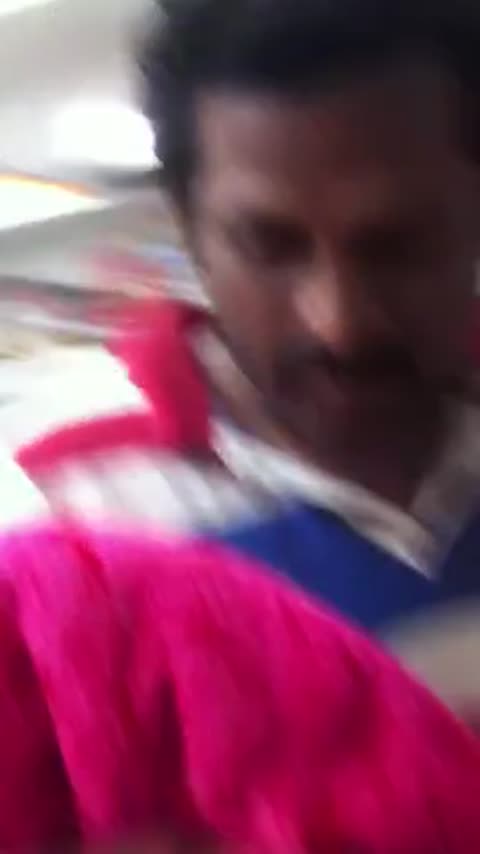}\\[-2pt]{\scriptsize 25.4 s}\end{minipage}\hspace{1.5mm}\begin{minipage}[t]{1.24cm}\centering\includegraphics[width=\linewidth]{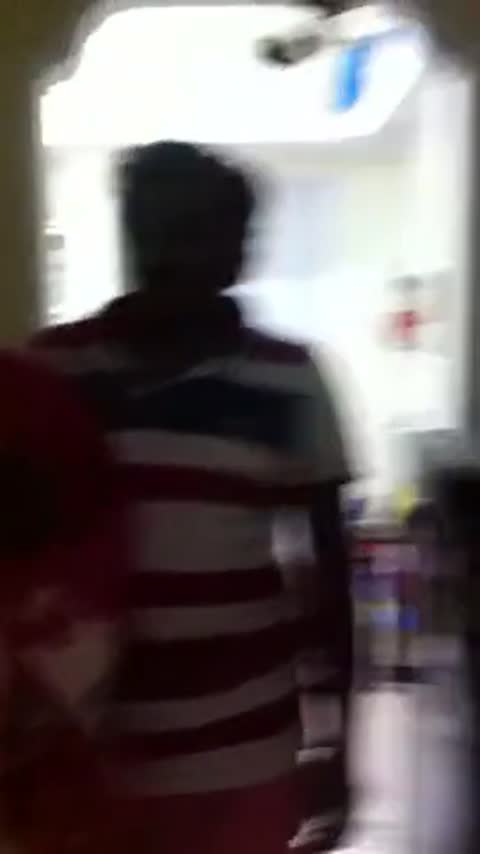}\\[-2pt]{\scriptsize 28.5 s}\end{minipage}\hspace{1.5mm}\begin{minipage}[t]{1.24cm}\centering\includegraphics[width=\linewidth]{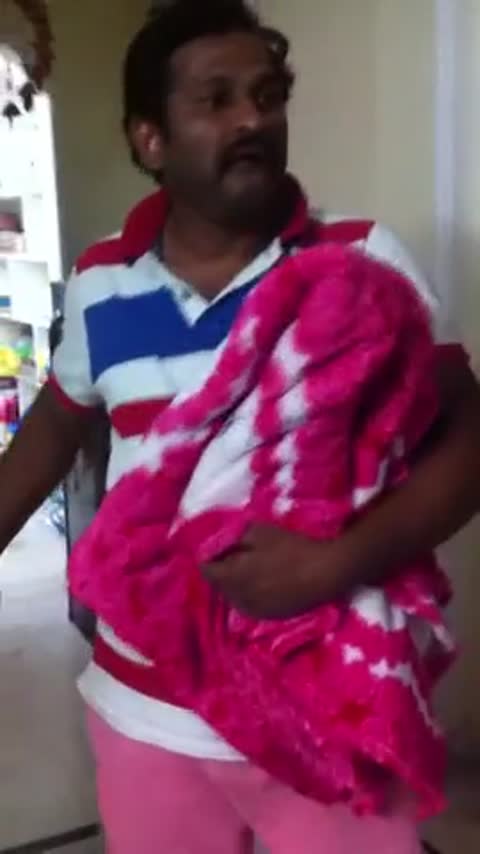}\\[-2pt]{\scriptsize 31.6 s}\end{minipage}\par}\vspace{1pt}
\textbf{Question:} Which object was taken by the person?\par
A. The food.\par
B. The dish.\quad{\scriptsize\bfseries [Key / Valid]}\quad\textit{The person takes both the dish and the blanket.}\par
C. The cup/glass/bottle.\par
D. The blanket.\quad{\scriptsize\bfseries [Valid]}}

\auditexampleblock{Manner example 2}{
{\centering \begin{minipage}[t]{3.641cm}\centering\includegraphics[width=\linewidth]{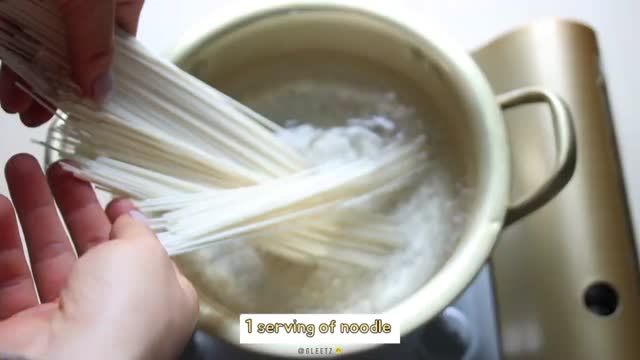}\\[-2pt]{\scriptsize 4.8 s}\end{minipage}\hspace{1.5mm}\begin{minipage}[t]{3.641cm}\centering\includegraphics[width=\linewidth]{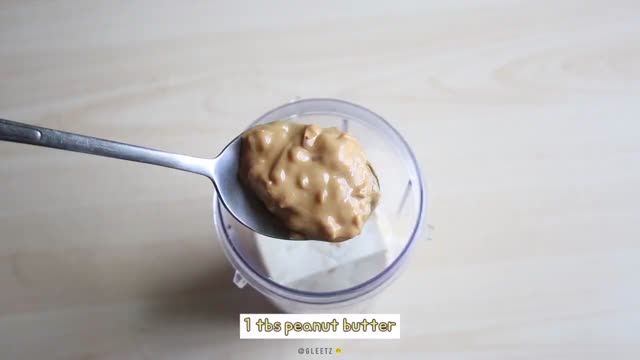}\\[-2pt]{\scriptsize 17.6 s}\end{minipage}\hspace{1.5mm}\begin{minipage}[t]{3.641cm}\centering\includegraphics[width=\linewidth]{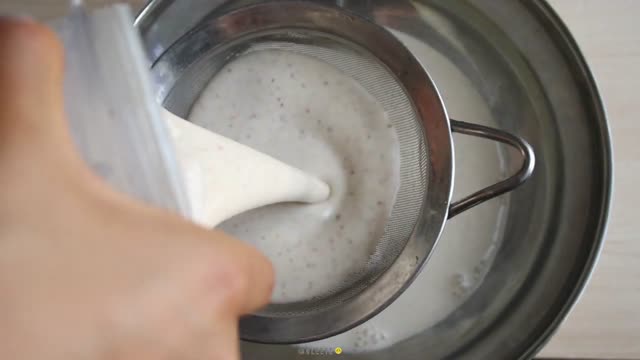}\\[-2pt]{\scriptsize 30.4 s}\end{minipage}\hspace{1.5mm}\begin{minipage}[t]{3.641cm}\centering\includegraphics[width=\linewidth]{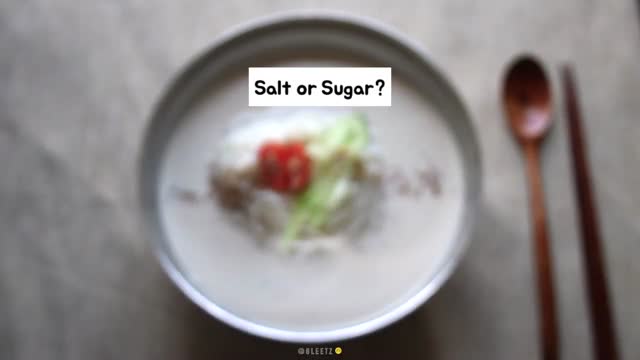}\\[-2pt]{\scriptsize 43.2 s}\end{minipage}\par}\vspace{1pt}
\textbf{Question:} What is the topic of this video?\par
A. Food introduction.\quad{\scriptsize\bfseries [Valid]}\par
B. Food advertising.\par
C. Food-making tutorial.\quad{\scriptsize\bfseries [Key / Valid]}\quad\textit{A food-making tutorial also introduces the food; the descriptions overlap.}\par
D. Handmade tutorial.}

\auditexampleblock{Manner example 3}{
{\centering \begin{minipage}[t]{3.641cm}\centering\includegraphics[width=\linewidth]{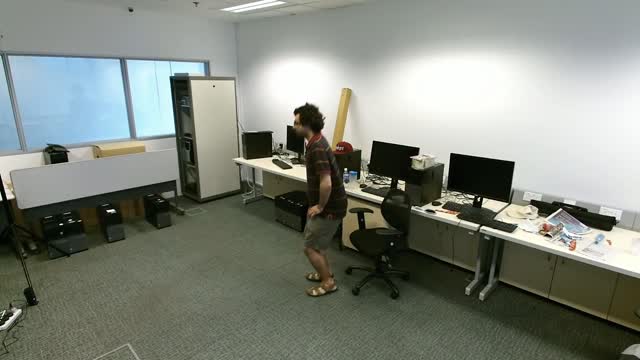}\\[-2pt]{\scriptsize 0.3 s}\end{minipage}\hspace{1.5mm}\begin{minipage}[t]{3.641cm}\centering\includegraphics[width=\linewidth]{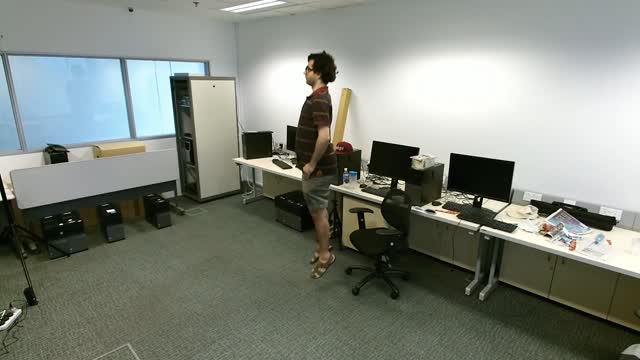}\\[-2pt]{\scriptsize 1.0 s}\end{minipage}\hspace{1.5mm}\begin{minipage}[t]{3.641cm}\centering\includegraphics[width=\linewidth]{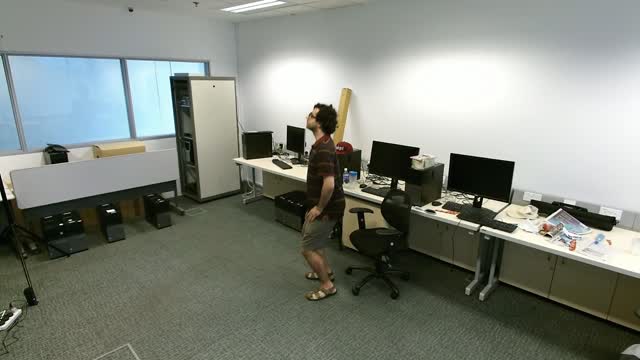}\\[-2pt]{\scriptsize 1.7 s}\end{minipage}\hspace{1.5mm}\begin{minipage}[t]{3.641cm}\centering\includegraphics[width=\linewidth]{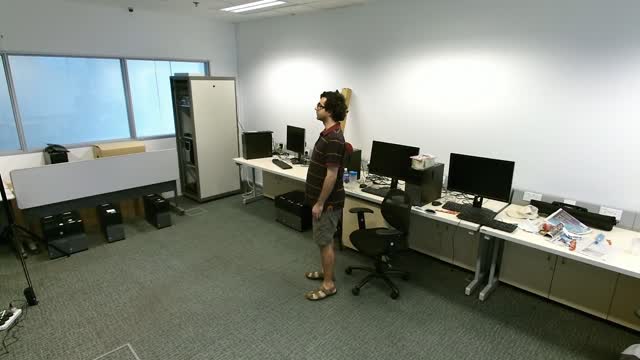}\\[-2pt]{\scriptsize 2.5 s}\end{minipage}\par}\vspace{1pt}
\textbf{Question:} Which one of these descriptions correctly matches the actions in the video?\par
A. jump up\quad{\scriptsize\bfseries [Key / Valid]}\quad\textit{The video contains all three actions marked as valid.}\par
B. squat down\quad{\scriptsize\bfseries [Valid]}\par
C. drop\par
D. hopping\quad{\scriptsize\bfseries [Valid]}}

\auditexampleblock{Manner example 4}{

{\centering \begin{minipage}[t]{3.641cm}\centering\includegraphics[width=\linewidth]{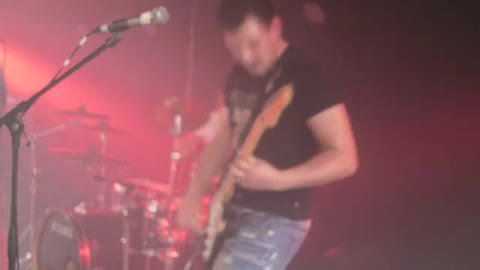}\\[-2pt]{\scriptsize 3.6 s}\end{minipage}\hspace{1.5mm}\begin{minipage}[t]{3.641cm}\centering\includegraphics[width=\linewidth]{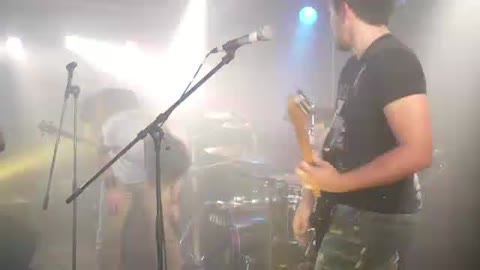}\\[-2pt]{\scriptsize 12.6 s}\end{minipage}\hspace{1.5mm}\begin{minipage}[t]{3.641cm}\centering\includegraphics[width=\linewidth]{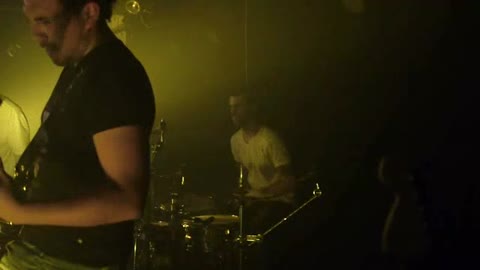}\\[-2pt]{\scriptsize 23.4 s}\end{minipage}\hspace{1.5mm}\begin{minipage}[t]{3.641cm}\centering\includegraphics[width=\linewidth]{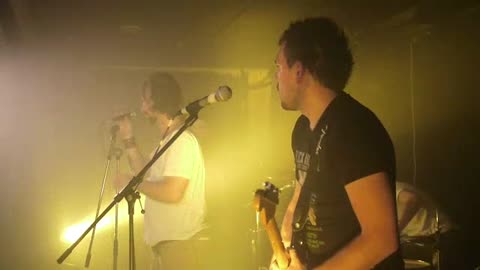}\\[-2pt]{\scriptsize 32.5 s}\end{minipage}\par}\vspace{1pt}
\textbf{Question:} what type of event is occuring\par
A. talent perfromance\quad{\scriptsize\bfseries [Valid]}\par
B. family gathering\par
C. concert\quad{\scriptsize\bfseries [Key / Valid]}\quad\textit{A concert is also a talent performance; both descriptions apply.}\par
D. camping\par
E. rowing competition}

\clearpage
\subsection{Quality}
\auditexampleblock{Quality example 1}{

{\centering \begin{minipage}[t]{3.618cm}\centering\includegraphics[width=\linewidth]{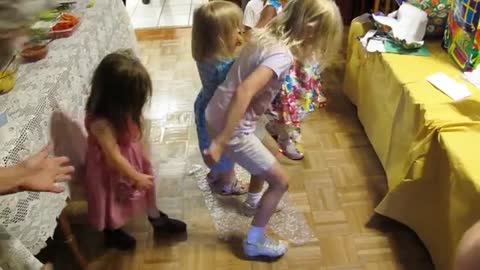}\\[-2pt]{\scriptsize 3.2 s}\end{minipage}\hspace{1.5mm}\begin{minipage}[t]{3.618cm}\centering\includegraphics[width=\linewidth]{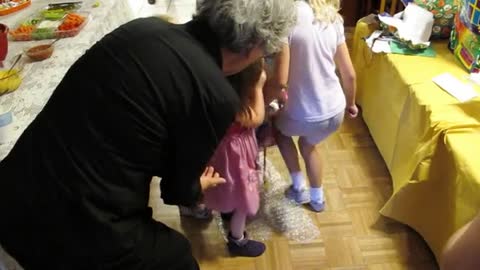}\\[-2pt]{\scriptsize 11.4 s}\end{minipage}\hspace{1.5mm}\begin{minipage}[t]{3.618cm}\centering\includegraphics[width=\linewidth]{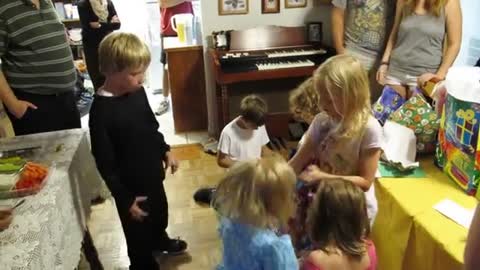}\\[-2pt]{\scriptsize 21.1 s}\end{minipage}\hspace{1.5mm}\begin{minipage}[t]{3.618cm}\centering\includegraphics[width=\linewidth]{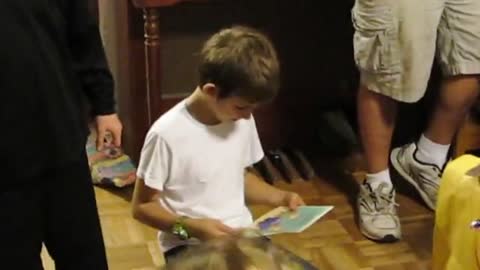}\\[-2pt]{\scriptsize 29.2 s}\end{minipage}\par}\vspace{1pt}
\textbf{Question:} how many children is involved in the video\par
A. seven\quad{\scriptsize\bfseries [Correct]}\par
B. six\quad{\scriptsize\bfseries [Original key]}\par
C. four\par
D. three\par
E. two\par}

\auditexampleblock{Quality example 2}{

{\centering \begin{minipage}[t]{3.876cm}\centering\includegraphics[width=\linewidth]{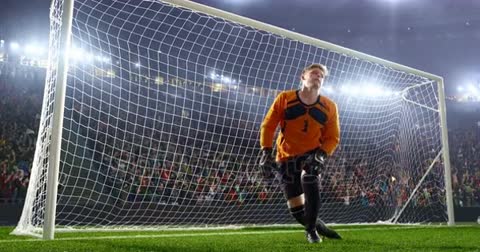}\\[-2pt]{\scriptsize 1.8 s}\end{minipage}\hspace{1.5mm}\begin{minipage}[t]{3.876cm}\centering\includegraphics[width=\linewidth]{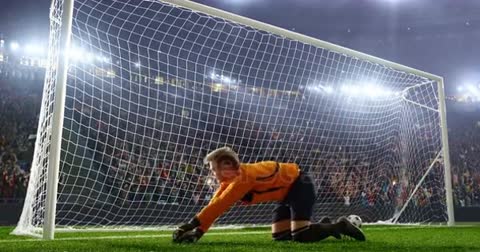}\\[-2pt]{\scriptsize 6.3 s}\end{minipage}\hspace{1.5mm}\begin{minipage}[t]{3.876cm}\centering\includegraphics[width=\linewidth]{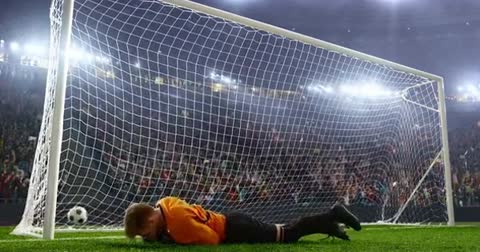}\\[-2pt]{\scriptsize 11.7 s}\end{minipage}\hspace{1.5mm}\begin{minipage}[t]{3.876cm}\centering\includegraphics[width=\linewidth]{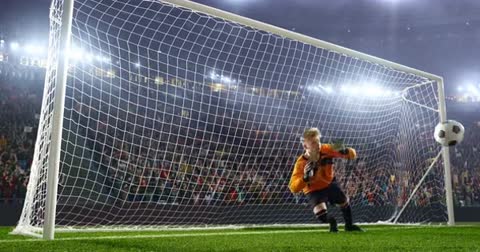}\\[-2pt]{\scriptsize 16.2 s}\end{minipage}\par}\vspace{1pt}
\textbf{Question:} Which caption matches the video better?\par
A. Caption A: The man is leaping to his left.\quad{\scriptsize\bfseries [Original key]}\par
B. Caption B: The man is leaping to his right.\quad{\scriptsize\bfseries [Correct]}\par}

\auditexampleblock{Quality example 3}{
{\centering \begin{minipage}[t]{3.65cm}\centering\includegraphics[width=\linewidth]{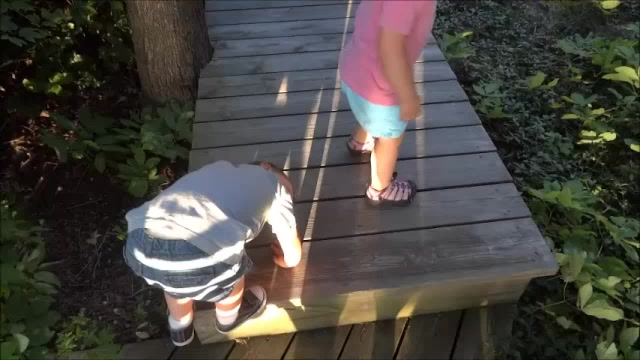}\\[-2pt]{\scriptsize 0.5 s}\end{minipage}\hspace{1.5mm}\begin{minipage}[t]{3.65cm}\centering\includegraphics[width=\linewidth]{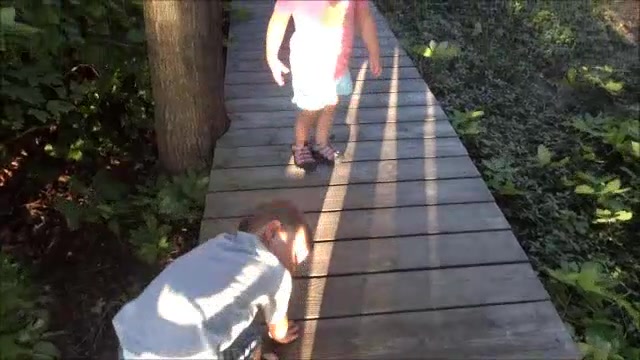}\\[-2pt]{\scriptsize 2.0 s}\end{minipage}\hspace{1.5mm}\begin{minipage}[t]{3.65cm}\centering\includegraphics[width=\linewidth]{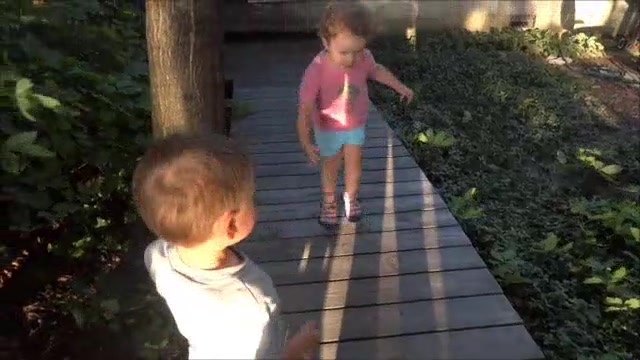}\\[-2pt]{\scriptsize 4.0 s}\end{minipage}\hspace{1.5mm}\begin{minipage}[t]{3.65cm}\centering\includegraphics[width=\linewidth]{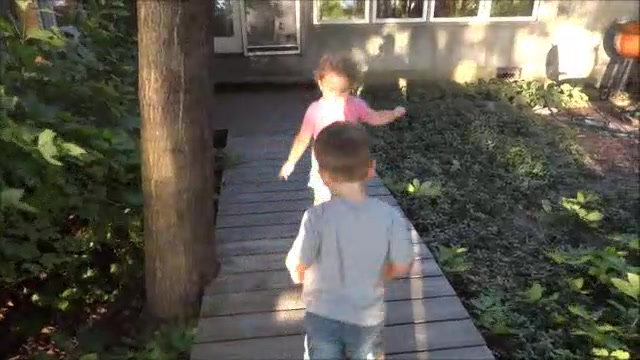}\\[-2pt]{\scriptsize 6.0 s}\end{minipage}\par}\vspace{1pt}
\textbf{Question:} what does the boy do after the girl starts dancing at the start\par
A. clapping hands\par
B. copy the man\par
C. start dancing too\quad{\scriptsize\bfseries [Original key]}\par
D. claps his hands\par
E. walk towards the camera\quad{\scriptsize\bfseries [Correct]}\par}

\auditexampleblock{Quality example 4}{
{\centering \begin{minipage}[t]{3.48cm}\centering\includegraphics[width=\linewidth]{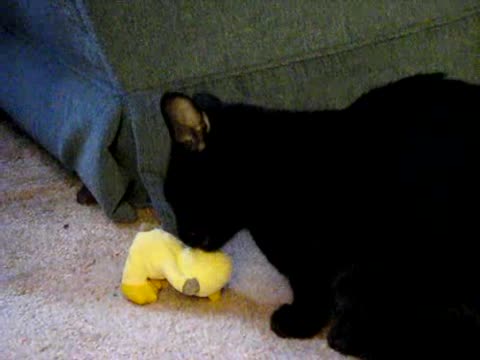}\\[-2pt]{\scriptsize 3.5 s}\end{minipage}\hspace{1.5mm}\begin{minipage}[t]{3.48cm}\centering\includegraphics[width=\linewidth]{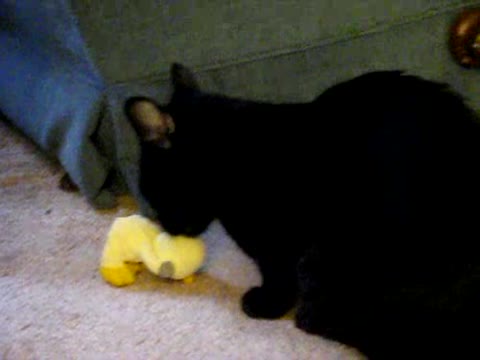}\\[-2pt]{\scriptsize 12.7 s}\end{minipage}\hspace{1.5mm}\begin{minipage}[t]{3.48cm}\centering\includegraphics[width=\linewidth]{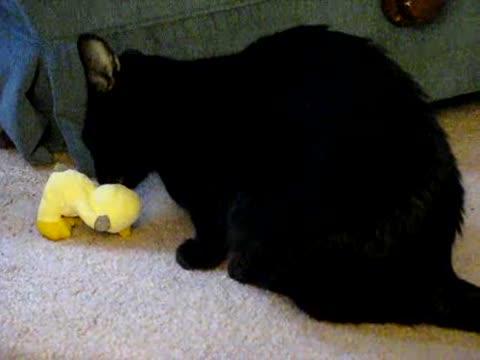}\\[-2pt]{\scriptsize 21.9 s}\end{minipage}\hspace{1.5mm}\begin{minipage}[t]{3.48cm}\centering\includegraphics[width=\linewidth]{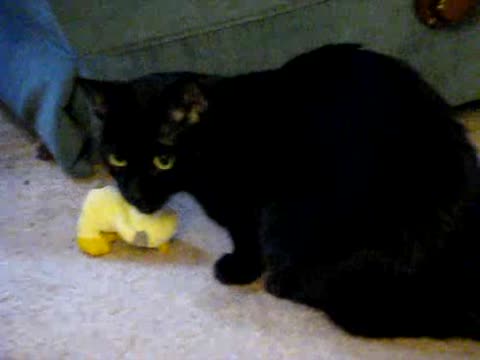}\\[-2pt]{\scriptsize 31.1 s}\end{minipage}\par}\vspace{1pt}
\textbf{Question:} why is the black cat licking on the yellow object\par
A. clean itself\par
B. playing with lady\par
C. play with toy\quad{\scriptsize\bfseries [Correct]}\par
D. taste good\quad{\scriptsize\bfseries [Original key]}\par
E. eating\par
}
\clearpage
\subsection{Quantity}
\auditexampleblock{Quantity example 1: Text-only}{

{\centering \begin{minipage}[t]{3.10cm}\centering\includegraphics[width=\linewidth]{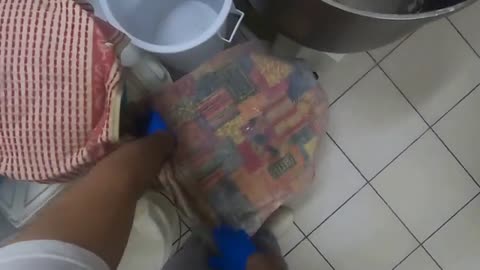}\\[-2pt]{\scriptsize 18.0 s}\end{minipage}\hspace{1.5mm}\begin{minipage}[t]{3.10cm}\centering\includegraphics[width=\linewidth]{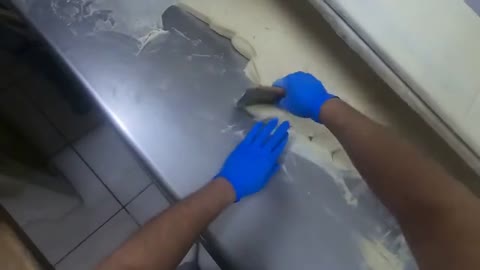}\\[-2pt]{\scriptsize 63.0 s}\end{minipage}\hspace{1.5mm}\begin{minipage}[t]{3.10cm}\centering\includegraphics[width=\linewidth]{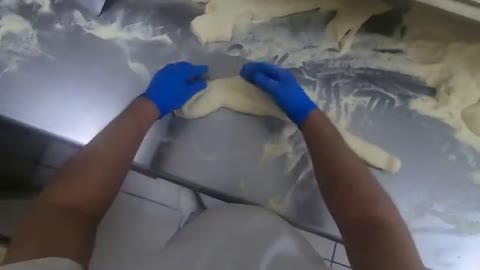}\\[-2pt]{\scriptsize 117.0 s}\end{minipage}\hspace{1.5mm}\begin{minipage}[t]{3.10cm}\centering\includegraphics[width=\linewidth]{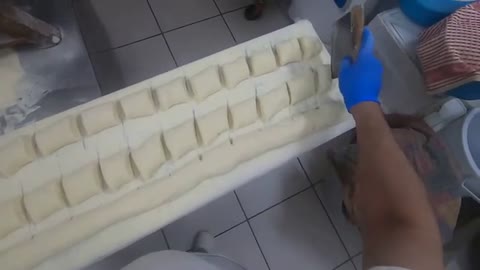}\\[-2pt]{\scriptsize 162.0 s}\end{minipage}\par}\vspace{1pt}
\fontsize{8}{9}\selectfont\textbf{Question:} In your own words, what was the primary function of the scrapper throughout the video? discuss how it contributed to the overall process without mentioning specific actions.\par
A. Inaccurately, the wrong response to question 2 states: $\ldots$ remove excess dough from the wooden plank.\par
B. Inaccurately, question 2's incorrect response states: $\ldots$ shape and form the dumplings.\par
C. Inaccurately, the wrong answer to question 2 states: $\ldots$ knead the dough.\par
D. The wrong answer to question 2 is: $\ldots$ roll out the dough.\par
E. The correct answer to question 2 is: $\ldots$ cut the dough into small pieces.\quad{\scriptsize\bfseries [Key]}\par
\textit{Options are excerpted. The options explicitly call E the correct answer and describe A--D as wrong.}}

\auditexampleblock{Quantity example 2: Single-frame}{

{\centering \begin{minipage}[t]{2.30cm}\centering\includegraphics[width=\linewidth]{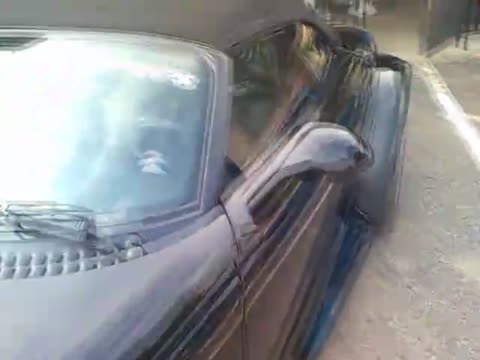}\\[-2pt]{\scriptsize 5.8 s}\end{minipage}\hspace{1.5mm}\begin{minipage}[t]{2.30cm}\centering\includegraphics[width=\linewidth]{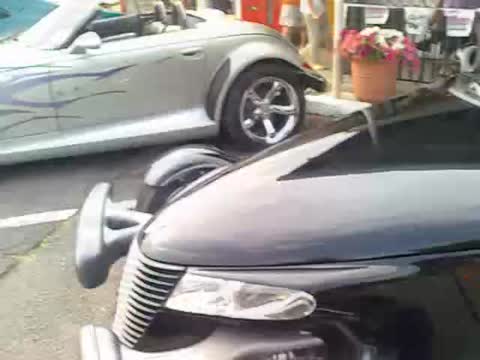}\\[-2pt]{\scriptsize 15.0 s}\end{minipage}\hspace{1.5mm}\begin{minipage}[t]{2.30cm}\centering\includegraphics[width=\linewidth]{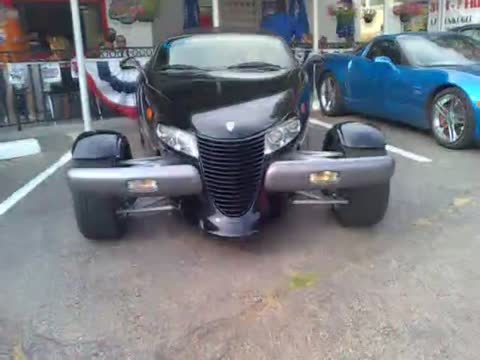}\\[-2pt]{\scriptsize 24.2 s}\end{minipage}\hspace{1.5mm}\begin{minipage}[t]{2.30cm}\centering\includegraphics[width=\linewidth]{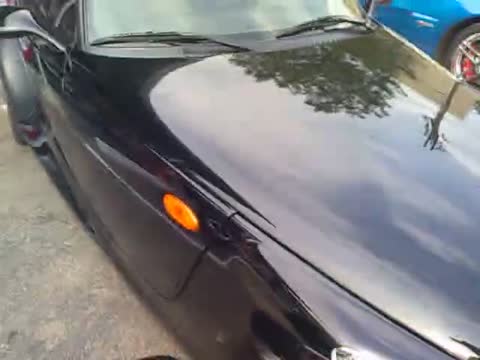}\\[-2pt]{\scriptsize 33.5 s}\end{minipage}\hspace{1.5mm}\begin{minipage}[t]{2.30cm}\centering\includegraphics[width=\linewidth]{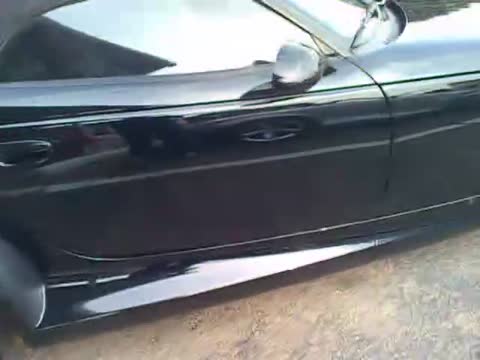}\\[-2pt]{\scriptsize 42.7 s}\end{minipage}\hspace{1.5mm}\begin{minipage}[t]{2.30cm}\centering\includegraphics[width=\linewidth]{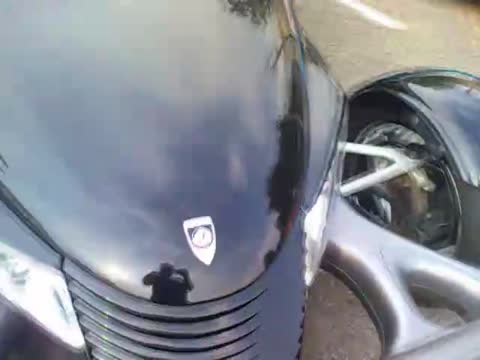}\\[-2pt]{\scriptsize 51.9 s}\end{minipage}\par}\vspace{1pt}
\fontsize{8}{9}\selectfont\textbf{Question:} where is this place\par
A. train station\par
B. dog event\par
C. mountain\par
D. road\quad{\scriptsize\bfseries [Key]}\par
E. studio\par
\textit{A single view of the road identifies the location without temporal information.}}

\auditexampleblock{Quantity example 3: Single-frame}{
{\centering \begin{minipage}[t]{3.323cm}\centering\includegraphics[width=\linewidth]{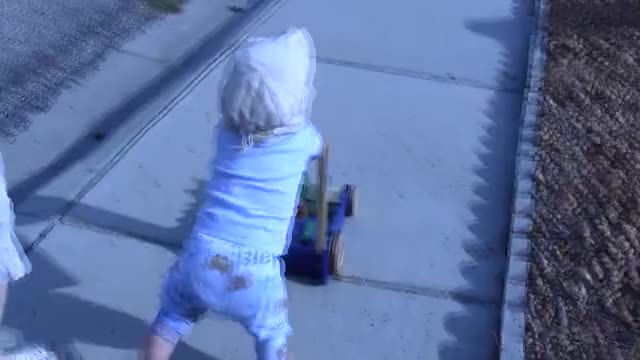}\\[-2pt]{\scriptsize 2.3 s}\end{minipage}\hspace{1.5mm}\begin{minipage}[t]{3.323cm}\centering\includegraphics[width=\linewidth]{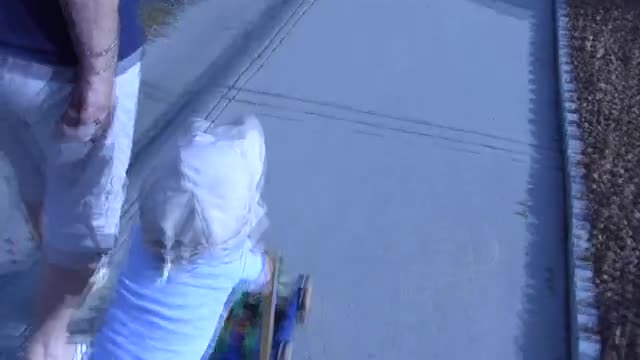}\\[-2pt]{\scriptsize 8.3 s}\end{minipage}\hspace{1.5mm}\begin{minipage}[t]{3.323cm}\centering\includegraphics[width=\linewidth]{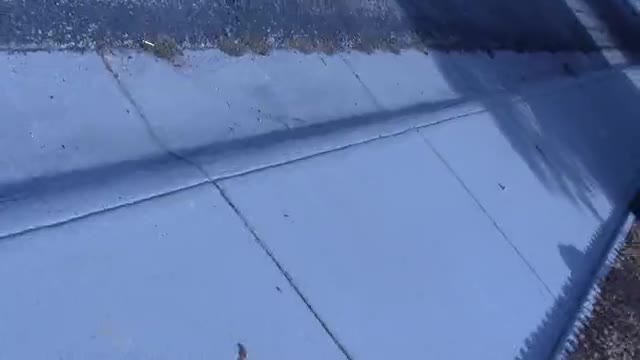}\\[-2pt]{\scriptsize 14.3 s}\end{minipage}\hspace{1.5mm}\begin{minipage}[t]{3.323cm}\centering\includegraphics[width=\linewidth]{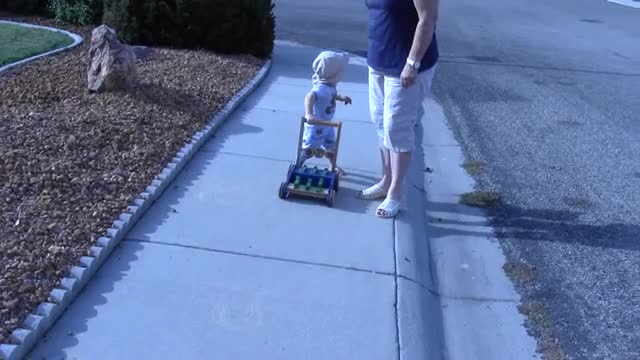}\\[-2pt]{\scriptsize 20.3 s}\end{minipage}\par}\vspace{1pt}
\fontsize{8}{9}\selectfont\textbf{Question:} why does the child extend her arm forward\par
A. celebrate\par
B. dancing\par
C. push cart\quad{\scriptsize\bfseries [Key]}\par
D. custom of trick or treating\par
E. catch a ball\par
\textit{A single view of the child pushing the cart reveals the reason for her arm position.}}

\auditexampleblock{Quantity example 4: Audio-only}{
{\centering \begin{minipage}[t]{2.493cm}\centering\includegraphics[width=\linewidth]{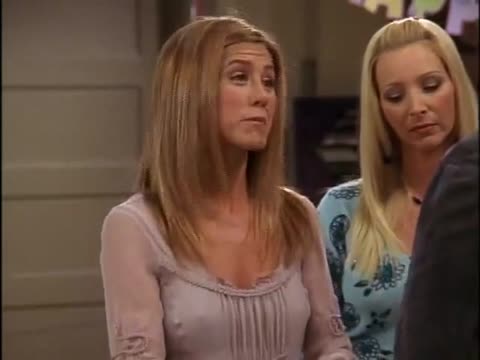}\\[-2pt]{\scriptsize 6.5 s}\end{minipage}\hspace{1.5mm}\begin{minipage}[t]{2.493cm}\centering\includegraphics[width=\linewidth]{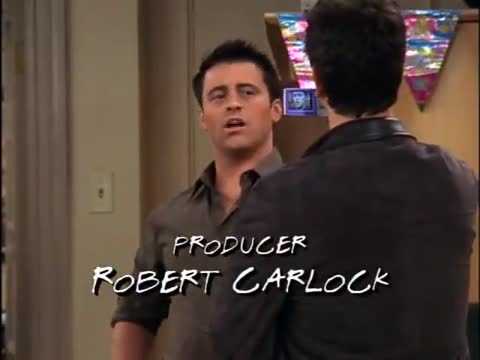}\\[-2pt]{\scriptsize 16.8 s}\end{minipage}\hspace{1.5mm}\begin{minipage}[t]{2.493cm}\centering\includegraphics[width=\linewidth]{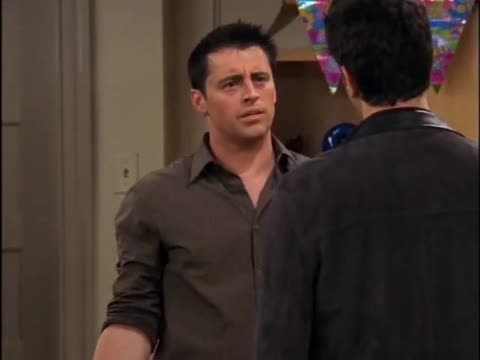}\\[-2pt]{\scriptsize 27.2 s}\end{minipage}\hspace{1.5mm}\begin{minipage}[t]{2.493cm}\centering\includegraphics[width=\linewidth]{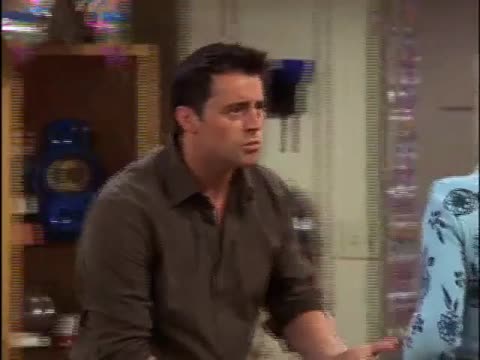}\\[-2pt]{\scriptsize 37.5 s}\end{minipage}\hspace{1.5mm}\begin{minipage}[t]{2.493cm}\centering\includegraphics[width=\linewidth]{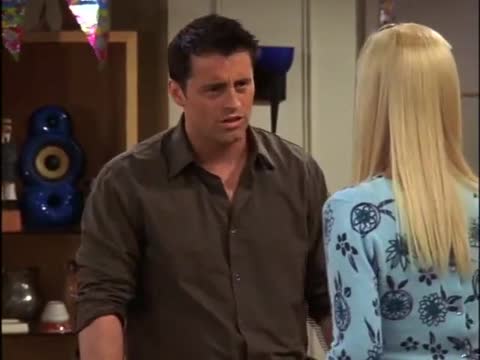}\\[-2pt]{\scriptsize 47.9 s}\end{minipage}\hspace{1.5mm}\begin{minipage}[t]{2.493cm}\centering\includegraphics[width=\linewidth]{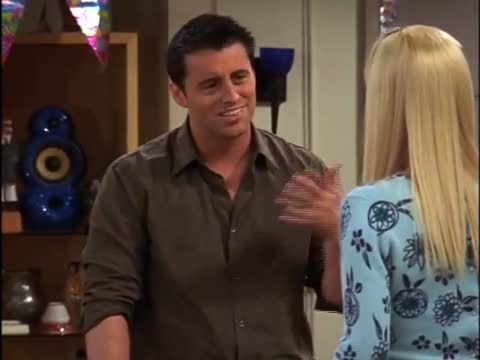}\\[-2pt]{\scriptsize 58.2 s}\end{minipage}\par}\vspace{1pt}
\fontsize{8}{9}\selectfont\textbf{Question:} Where and when did Ross say as a response to Joey?\par
A. He was sad about it.\par
B. He said nothing.\par
C. He was happy about it.\par
D. He thought it was gross because Joey would be 52.\quad{\scriptsize\bfseries [Key]}\par
E. He was angry at Joey.\par
\textit{Ross's spoken response supplies the answer; the images alone do not.}}

\clearpage
\onecolumn
\begin{multicols}{2}
\section{Annotation Platform}
\label{sec:supp_f_platform}
\label{sec:supp_b_platform}
The platform supports a complete annotation workflow, from task setup to verified labels and export.
Reusable task definitions allow the same interface to support different benchmarks and video annotation tasks.
This section describes the interface; the audit rules and verification procedure appear in \cref{sec:supp_d_guidelines}.

\subsection{Project and Task Setup}
\paragraph{Reusable task schemas.}
The platform applies a shared set of instructions and checks across benchmark samples.
A task schema specifies question groups, response options, validation rules, and a quick-reference guide.
Sample-specific videos, questions, and options are supplied separately.
For our audit, the question groups place original-question answering before the audit checks (\cref{fig:supp_platform_configuration}).

\paragraph{Projects and assignments.}
Administrators organize samples into projects and assign participants annotation or review roles (\cref{fig:supp_platform_assignments}).
The dashboard groups projects by task and displays their completion status (\cref{fig:supp_platform_dashboard}).
Projects can reuse a task schema while maintaining separate sample collections and assignments.

\subsection{Annotation and Verification}
\paragraph{Answering and auditing.}
Annotators answer the original VideoQA question before seeing its benchmark label (\cref{fig:supp_platform_original}).
The audit tab then presents the label and the audit checks (\cref{fig:supp_platform_review}).
Annotators record judgments and explanations, with required fields checked before submission.
Playback-speed controls and segment looping support close inspection of the video.

\paragraph{Reviewing judgments.}
The review interface displays earlier judgments alongside the video and question (\cref{fig:supp_platform_review_detail}).
Reviewers inspect annotator responses and explanations, while meta-reviewers inspect reviewed decisions.
These roles share the sample layout, with access to earlier judgments determined by their permissions.

\subsection{Training and Data Management}
\paragraph{Reference feedback.}
Training mode compares submitted responses with the reference labels for each task question.
\Cref{fig:supp_platform_training} shows feedback on the original VideoQA answer; \cref{fig:supp_platform_review} shows feedback on an audit check.
Completed projects with finalized labels can serve as training material for subsequent annotators.

\paragraph{Records and export.}
The platform preserves annotator responses and reviewer decisions separately so that verification remains traceable.
Records link each response to its video, question, project, and annotator, and retain the reviewed answer and subsequent overrides.
The Streamlit interface stores these records in Supabase.
Structured exports link the final labels to benchmark samples (\cref{fig:supp_platform_export}).

\end{multicols}
\clearpage
\onecolumn
\begin{minipage}{\linewidth}
\par\medskip\noindent\textbf{Project Dashboard}\par\smallskip
\label{sec:supp_platform_views}
\centering
\captionsetup{type=figure}
\includegraphics[width=\linewidth,height=9.4cm,keepaspectratio]{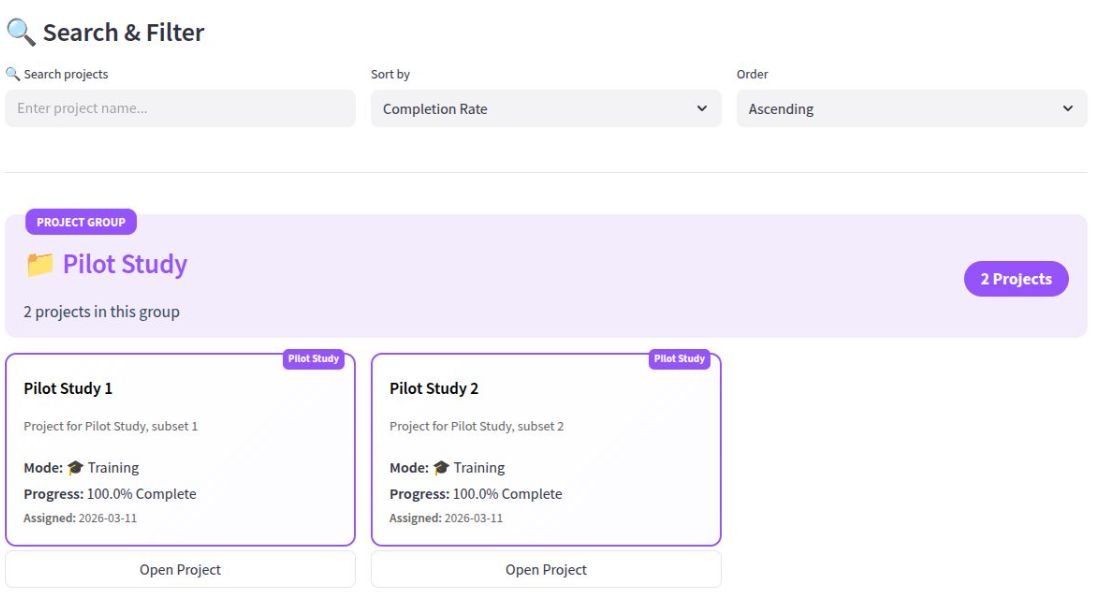}
\caption{Projects are grouped by task, with completion status and search controls.}
\label{fig:supp_platform_dashboard}
\end{minipage}\par\bigskip
\begin{minipage}{\linewidth}
\par\medskip\noindent\textbf{Question Group Ordering}\par\smallskip
\centering
\captionsetup{type=figure}
\includegraphics[width=\linewidth,height=9.4cm,keepaspectratio]{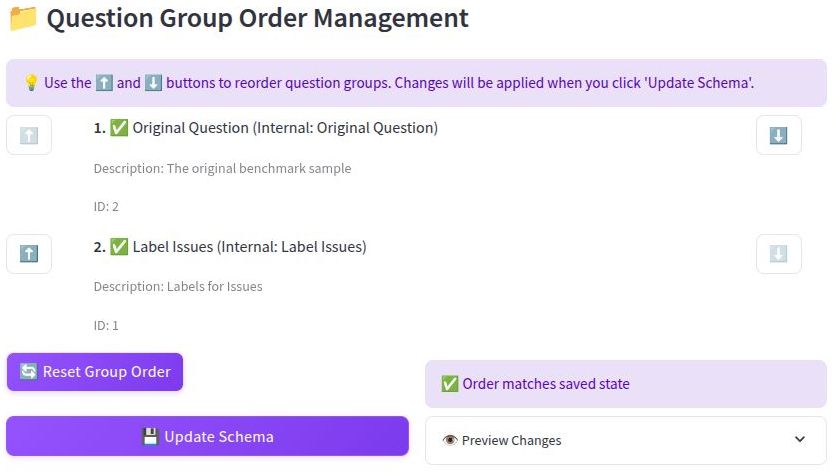}
\caption{Question groups place original-question answering before the audit checks.}
\label{fig:supp_platform_configuration}
\end{minipage}\par
\clearpage
\begin{minipage}{\linewidth}
\par\medskip\noindent\textbf{Original Question}\par\smallskip
\centering
\captionsetup{type=figure}
\includegraphics[width=\linewidth,height=9.4cm,keepaspectratio]{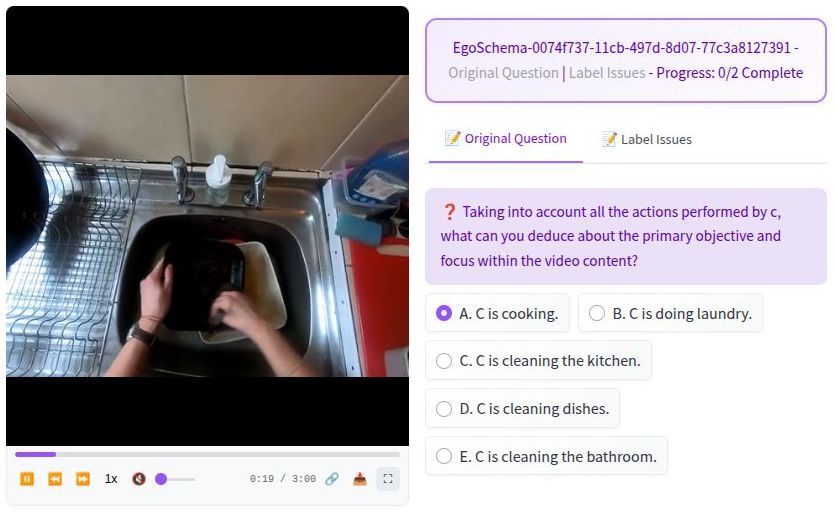}
\caption{Annotators answer the original question before seeing the reference label.}
\label{fig:supp_platform_original}
\end{minipage}\par\bigskip
\begin{minipage}{\linewidth}
\par\medskip\noindent\textbf{Audit Interface}\par\smallskip
\centering
\captionsetup{type=figure}
\includegraphics[width=\linewidth,height=9.4cm,keepaspectratio]{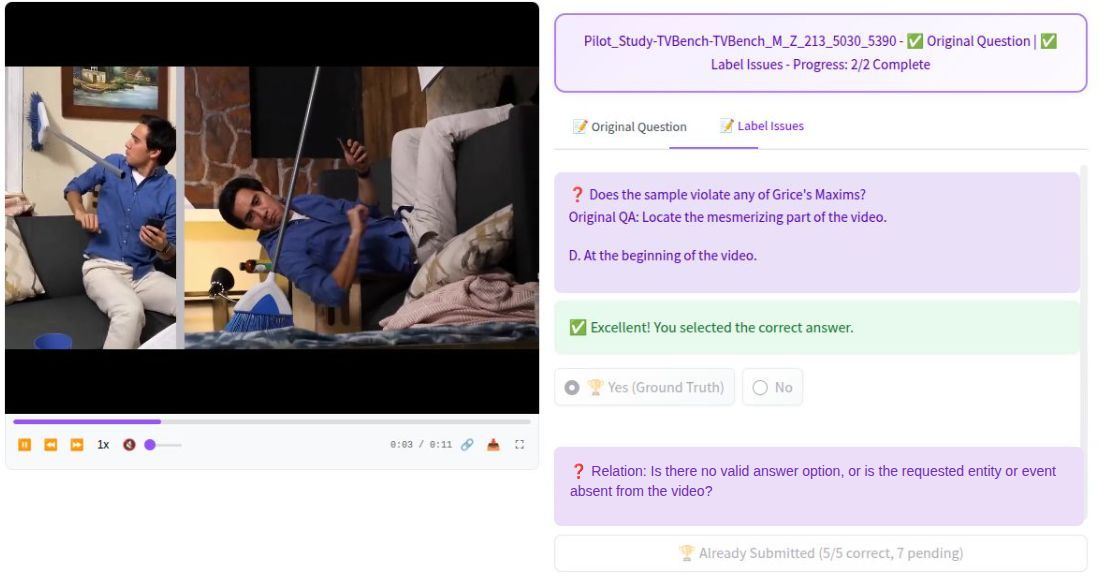}
\caption{Training-mode audit view, with question wording updated to match the audit criteria.}
\label{fig:supp_platform_review}
\end{minipage}\par
\clearpage
\begin{minipage}{\linewidth}
\par\medskip\noindent\textbf{Feedback on Original Answers}\par\smallskip
\centering
\captionsetup{type=figure}
\includegraphics[width=\linewidth,height=9.4cm,keepaspectratio]{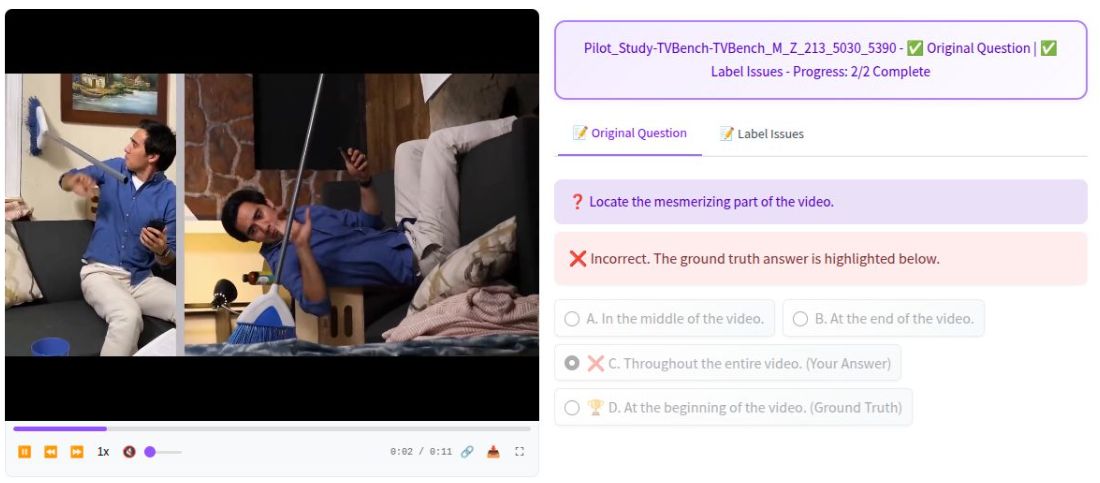}
\caption{Training mode highlights the reference answer after an original-question response.}
\label{fig:supp_platform_training}
\end{minipage}\par\bigskip
\begin{minipage}{\linewidth}
\par\medskip\noindent\textbf{Reviewing Annotations}\par\smallskip
\centering
\captionsetup{type=figure}
\includegraphics[width=\linewidth,height=9.4cm,keepaspectratio]{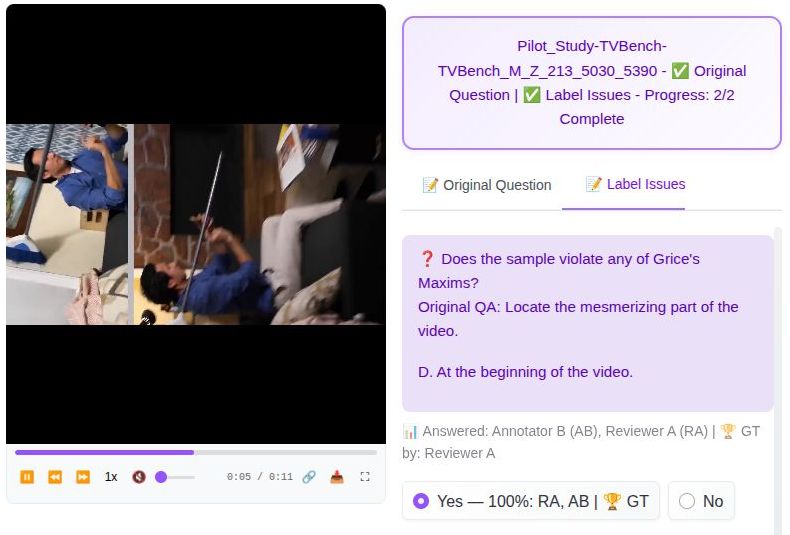}
\caption{The review view displays earlier responses and the reviewer-selected reference label.}
\label{fig:supp_platform_review_detail}
\end{minipage}\par
\clearpage
\begin{minipage}{\linewidth}
\par\medskip\noindent\textbf{Project Assignments}\par\smallskip
\centering
\captionsetup{type=figure}
\includegraphics[width=\linewidth,height=9.4cm,keepaspectratio]{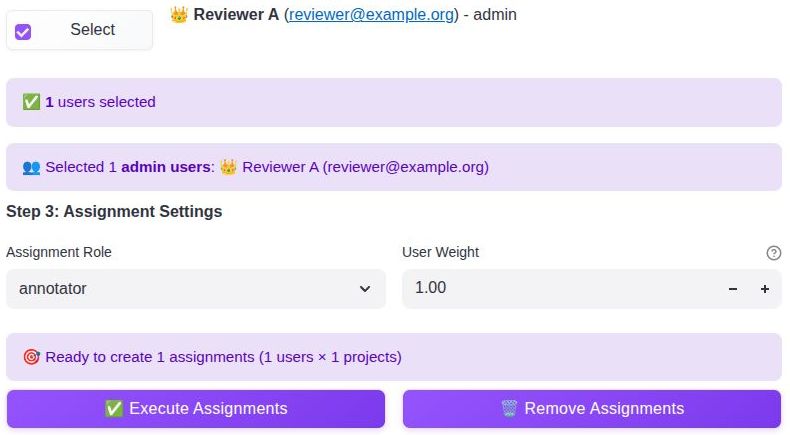}
\caption{Administrators assign participants to projects with annotation or review roles.}
\label{fig:supp_platform_assignments}
\end{minipage}\par\bigskip
\begin{minipage}{\linewidth}
\par\medskip\noindent\textbf{Export Configuration}\par\smallskip
\centering
\captionsetup{type=figure}
\includegraphics[width=\linewidth,height=9.4cm,keepaspectratio]{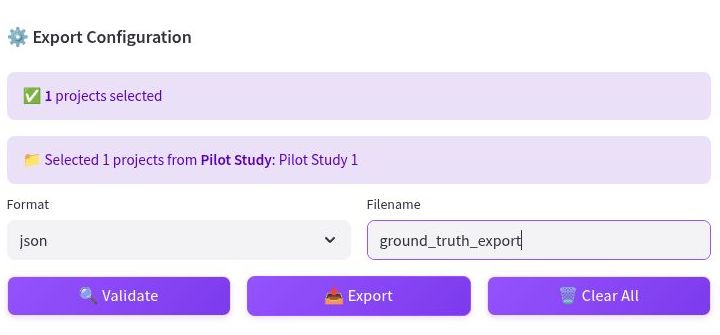}
\caption{Selected projects can be validated and exported in a chosen format.}
\label{fig:supp_platform_export}
\end{minipage}\par

\end{document}